\documentclass[11pt, a4paper, logo, copyright, nonumbering]{facephys-mimo}
\usepackage[numbers, sort&compress]{natbib}
\usepackage{etoolbox}
\usepackage{dblfloatfix}
\usepackage{placeins}
\usepackage{multirow}
\usepackage{makecell}
\usepackage{adjustbox}
\usepackage{setspace}
\usepackage{subcaption}
\usepackage{booktabs}
\usepackage{xspace}
\setlist{}  
\providecommand{\maketitlesupplementary}{%
  \clearpage\appendix
  \section*{Supplementary Material}\addcontentsline{toc}{section}{Supplementary Material}}
\providecommand{\putbib}[1][]{}
\usepackage{wrapfig}
\usepackage{multicol}
\newsavebox{\fptabbox}
\newenvironment{fptab}[1][n]{\def\fptabmode{#1}\begin{lrbox}{\fptabbox}}{%
  \end{lrbox}\typeout{FPTAB \thetable\space\the\wd\fptabbox}%
  \if w\fptabmode\resizebox{\textwidth}{!}{\usebox{\fptabbox}}\else\usebox{\fptabbox}\fi}

\hypersetup{colorlinks=true, allcolors=facephysteal}

\usepackage{xspace}
\usepackage{multirow}
\usepackage{makecell}
\usepackage{colortbl}
\definecolor{tabface}{HTML}{EDF2F8}\definecolor{tabfaceh}{HTML}{DCE6F1}   
\definecolor{tabphys}{HTML}{FBF5EC}\definecolor{tabphysh}{HTML}{F3E6D0}   
\definecolor{tabstate}{HTML}{F3EFF8}\definecolor{tabstateh}{HTML}{E4DCEF} 
\definecolor{tabgroup}{HTML}{EFEFEF}                                      
\definecolor{tabref}{HTML}{E6E6E6}                                        
\definecolor{tabours}{HTML}{D5E1F0}\definecolor{tabdelta}{HTML}{E8EEF7}   
\usepackage{pifont}
\usepackage{bm}
\newcommand{\bench}{PsyPhys-Bench\xspace}
\newcommand{\method}{PsyPhys-VLM\xspace}   
\newcommand{\cmark}{\ding{51}}
\newcommand{\xmark}{\ding{55}}
\newcommand{\figref}[1]{Fig.~\ref{#1}}
\newcommand{\tabref}[1]{Tab.~\ref{#1}}
\newcommand{\secref}[1]{Sec.~\ref{#1}}
\newcommand{\bpm}{\,bpm\xspace}
\newcommand{\brpm}{\,brpm\xspace}  

\renewcommand{\orgname}{FacePhys}
\renewcommand{\productname}{PsyPhys-Bench}
\renewcommand{\runningtitle}{\bench: Technical Report}

\title{\centering \bench: Can Vision-Language Models Perceive\\ Psychological and Physiological States from Faces?}
\newcommand{\projectpage}{https://facephys.github.io/PsyPhys-Bench}
\author{\orgname{} Team\\
  {\fontsize{10}{13}\selectfont Project Page: \href{\projectpage}{\nolinkurl{\projectpage}}}}

\begin{abstract}
Vision-language models (VLMs) are increasingly used to infer human states from video.
These states show through different cues, from facial expressions of emotion to changes in pulse and breathing after physical exertion.
Yet existing human-centric benchmarks focus on facial cues, leaving VLMs' ability to perceive the full range of human states untested.
We introduce \bench, a systematic evaluation of both kinds of cues: 10,110 test items from 21 public datasets that cover six facial and physiological signals, with physiological labels from contact sensors, and three states that depend on these signals.
Across 31 VLMs, emotion and eye state are recognized well above chance and gaze partly, but physiological estimates do not follow the contact sensors ($r\le0.17$), regardless of model size or thinking mode.
States follow the same split: driver attention, which depends on gaze, is judged above chance in nearly every run, while recent exercise, which depends on heart rate, is recognized in almost none.
Given the measured heart rate as text, three large VLMs do recognize recent exercise, so the failure lies in perception.
The pulse and breathing are present in the input frames but are lost in the visual encoder, whose early layers suppress the small color change of the pulse, and no component before the language model compares neighboring frames.
\method adds skin-color averaging and frame comparison alongside the encoder of a 2B VLM.
On held-out datasets, it outperforms every evaluated VLM on heart rate (4.9\bpm mean error) and respiration, and it recognizes recent exercise from its own readings at 60.9\% balanced accuracy, compared with at most 52.7\% for the VLMs.
\end{abstract}

\begin{document}

\begingroup
\patchcmd{\maketitle}{\vskip20pt}{\vskip10pt}{}{}
\patchcmd{\maketitle}{\vskip30pt}{\vskip12pt}{}{}
\patchcmd{\abscontent}{\vspace{5ex}}{\vspace{2ex}}{}{}
\maketitle
\endgroup

\par\vspace{0.5em}
\noindent
\begin{minipage}{\linewidth}
  \centering
  \captionsetup{skip=4pt, font=small}
  \includegraphics[width=0.96\linewidth]{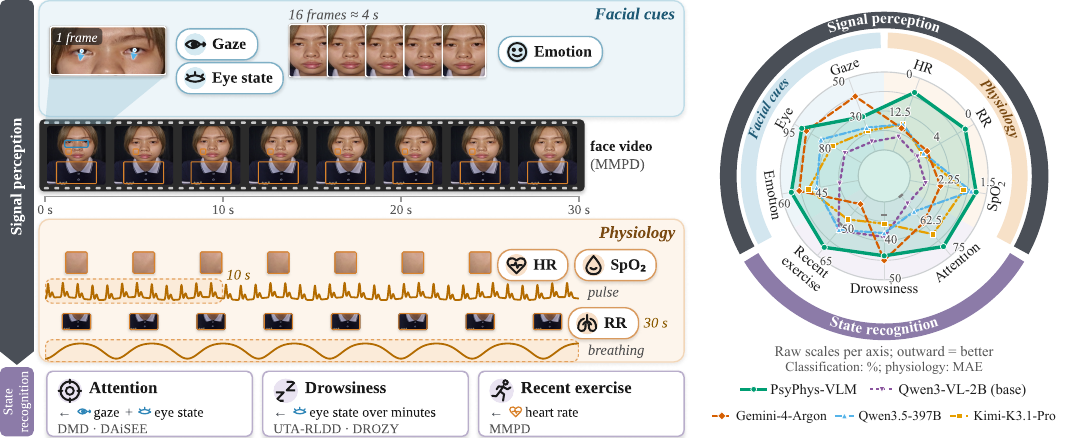}
  \captionof{figure}{%
    \textbf{\bench evaluates signal perception and state recognition from faces and upper-body video.}
    \emph{Left:} each signal's input: one frame for gaze and eye state, 16 frames for emotion, 10\,s for HR and SpO$_2$, 30\,s for RR; three states draw on these cues.
    \emph{Right:} scores on the nine tasks. VLMs read emotion and eye state but not physiology; \method recovers HR and RR.}
  \label{fig:teaser}
\end{minipage}
\par

\newpage
\begin{spacing}{0.85}
\tableofcontents
\end{spacing}
\newpage

\section{Introduction}
\label{sec:intro}

Camera-based assistants increasingly use vision-language models (VLMs) to answer questions about the state of the people they observe, from driver monitoring to in-home assistance~\cite{qin2025facehuman,canas2025exploration,zhao2025smarthome}.
Some of these states are hard to see in appearance; a person who has just exercised, for example, may look calm while their heart rate and breathing are still elevated.
Perceiving a person therefore requires two kinds of cues.
Psychological states such as emotion and attention show in the face, while physiological states leave traces that a camera records but the eye barely notices: each heartbeat shifts skin color by less than one intensity level of the image, and each breath slightly moves the head and chest~\cite{verkruysse2008remote,wang2017algorithmic,mcduff2023camera}.

Existing human-centric benchmarks cover only the cues that show in the face.
Human-centric benchmarks evaluate attributes, expressions and emotions that annotators label by watching the video~\cite{narayan2025facexbench,qin2025facehuman,zhou2026humanvbench,zhang2026mmeemotion,hu2025emobenchm}.
Camera physiology has developed specialized models for heart rate and respiration~\cite{liu2023rppg,wang2017algorithmic,yu2019remote,joshi2024factorizephys} and language models fine-tuned to output vital signs~\cite{zhang2025periodllm,xie2026physllm,yang2026vital}; Period-LLM and VL-phys test general VLMs on heart rate and find them inaccurate, without examining where the signal is lost~\cite{zhang2025periodllm,yue2025bootstrapping}.
No benchmark evaluates both sides on the same models, so three questions remain open: (1) Can off-the-shelf VLMs read physiological signals from video? (2) Does this ability limit their judgments of states that depend on these signals? (3) If the signals are lost, where in the model does this happen?

To answer these questions, we introduce \bench (\figref{fig:teaser}), a benchmark of 10,110 test items built from 21 public datasets and organized in two tiers.
The signal-perception tier asks models to read six signals: heart rate (HR), respiration rate (RR) and blood-oxygen saturation (SpO$_2$), scored against contact sensors recorded with the video, and facial emotion, gaze direction and eye state.
The state-recognition tier asks models to recognize attention, drowsiness and recent exercise, which depend on gaze, eye behavior and heart rate, respectively.
Each signal is given the input its measurement requires, the splits are audited for identity shortcuts, and every numeric score is read against a constant predictor that always outputs the typical value, because such a predictor can reach a low error without reading the signal at all~\cite{moon2026rgb}.

Across 31 VLMs, performance drops as the signal becomes harder to see.
All models recognize emotion and eye state well above chance, and gaze only partly.
Their physiological estimates, however, do not follow the sensor readings, with a best correlation of $r=0.17$ regardless of model size or thinking mode.
The state-recognition tier follows the same order: whether a driver is looking at the road is judged above chance in 42 of 45 model runs, but recent exercise in only 3.
For recent exercise, the bottleneck is perception, since adding the sensor-measured heart rate to the prompt as text raises InternVL3-78B, Qwen3.8-27B and Qwen3.5-397B from 51--53\% to 64--72\% balanced accuracy.
For attention and drowsiness, we find a second gap, as models that read gaze or eye state more accurately do not judge these states more accurately (\secref{sec:eval:state}).

\begin{table*}[t]
  \caption{%
    \textbf{\bench against human-centric benchmarks and large-model work on physiology.}
    \cmark\ yes, \xmark\ no, $\circ$ partly (only as model input, in an appendix, or as closed-class questions), ``--'' not stated.
    \emph{Numeric}: a continuous value scored by error. \emph{State recognition}: states such as recent exercise or drowsiness.
    $^{a}$Text, image, audio and video.
  }
  \vspace{-12pt}
  \label{tab:compare}
  \centering
  \scriptsize
  \setlength{\tabcolsep}{3pt}
  \begin{fptab}[w]
  \begin{tabular}{l l l rrr cc >{\columncolor{tabphys}}c>{\columncolor{tabphys}}c>{\columncolor{tabphys}}c >{\columncolor{tabface}}c>{\columncolor{tabface}}c>{\columncolor{tabface}}c >{\columncolor{tabstate}}c}
    \toprule
    & & & \multicolumn{3}{c}{Scale} & & & \multicolumn{3}{>{\columncolor{tabphysh}}c}{Physiological} & \multicolumn{3}{>{\columncolor{tabfaceh}}c}{Facial cues} & \cellcolor{white} \\
    \cmidrule(lr){4-6} \cmidrule(lr){9-11} \cmidrule(lr){12-14}
    Benchmark & Venue & Input & \#Items & \#Sources & \#Models
      & \makecell{Sensor\\GT} & Numeric
      & HR & RR & SpO$_2$ & Emotion & Gaze & Eye
      & \cellcolor{tabstateh}\makecell{State\\recognition} \\
    \midrule
    \rowcolor{tabgroup}\multicolumn{15}{l}{\emph{Human-centric benchmarks}} \\
    Face-Human-Bench~\cite{qin2025facehuman}  & NeurIPS'25 & Image & 1,800 & 16 & 25 & \xmark & $\circ$ & \xmark & \xmark & \xmark & \cmark & \xmark & \xmark & \xmark \\
    EmotionHallucer~\cite{xing2026emotionhallucer} & ICLR'26 & Mixed$^{a}$ & 2,742 & 7 & 38 & \xmark & \xmark & \xmark & \xmark & \xmark & \cmark & \xmark & \xmark & \xmark \\
    MME-Emotion~\cite{zhang2026mmeemotion}    & ICLR'26    & Video & 6,500 & 12 & 20 & \xmark & \xmark & \xmark & \xmark & \xmark & \cmark & \xmark & \xmark & \xmark \\
    HumanPCR~\cite{li2026humanpcr}            & ICLR'26    & Image, video & 6,000+ & -- & 39 & \xmark & \xmark & \xmark & \xmark & \xmark & \cmark & \cmark & \xmark & \xmark \\
    FaceXBench~\cite{narayan2025facexbench}   & T-BIOM'26  & Image & 5,000 & 25 & 28 & \xmark & \xmark & \xmark & \xmark & \xmark & \cmark & \xmark & \xmark & \xmark \\
    HumanVBench~\cite{zhou2026humanvbench}    & CVPR'26    & Video & 2,475 & 2 & 30 & \xmark & \xmark & \xmark & \xmark & \xmark & \cmark & \xmark & \xmark & \xmark \\
    \addlinespace[2pt]
    \rowcolor{tabgroup}\multicolumn{15}{l}{\emph{Physiology with large models}} \\
    Health-LLM~\cite{kim2024health}           & CHIL'24    & Wearable & -- & -- & 12 & \cmark & \cmark & $\circ$ & \xmark & \xmark & \xmark & \xmark & \xmark & $\circ$ \\
    Period-LLM~\cite{zhang2025periodllm}      & CVPR'25    & Video & -- & 5 & 7 & \cmark & \cmark & \cmark & \xmark & \xmark & \xmark & \xmark & \xmark & \xmark \\
    PH-LLM~\cite{khasentino2025personal}      & Nat.\,Med.'25 & Wearable & 3,271 & -- & 1 & \cmark & $\circ$ & $\circ$ & $\circ$ & \xmark & \xmark & \xmark & \xmark & $\circ$ \\
    PhysLLM~\cite{xie2026physllm}             & ICLR'26    & Video & -- & 4 & 0 & \cmark & \cmark & \cmark & $\circ$ & \xmark & \xmark & \xmark & \xmark & \xmark \\
    VITAL~\cite{yang2026vital}                & arXiv'26   & Video & -- & 6 & 1 & \cmark & \cmark & \cmark & \xmark & \xmark & \xmark & \xmark & \xmark & $\circ$ \\
    \midrule
    \rowcolor{tabours}\textbf{\bench} (ours) & --- & Image, video & 10,110 & 21 & 31 & \cmark & \cmark & \cmark & \cmark & \cmark & \cmark & \cmark & \cmark & \cmark \\
    \bottomrule
  \end{tabular}
  \end{fptab}
\end{table*}
To find where the physiological signals are lost, we trace them through five VLMs and five specialized remote photoplethysmography (rPPG) models, which estimate heart rate from skin color in video.
The pulse is present in the input, since a training-free rPPG method recovers HR from the same frames the VLMs receive ($r=0.85$).
It is lost inside the visual encoders, whose early layers suppress the uniform color change that carries the pulse; after the projector, a linear probe can no longer read HR.
Breathing is lost differently: the encoders keep the position of the chest in each frame but weaken its change between frames, and no component before the language model compares neighboring frames.
VLMs therefore lack two operations that camera-based physiology relies on: averaging skin color before the image is re-quantized, and comparing neighboring frames.
SpO$_2$ is a negative control, because a one-point change in oxygen saturation barely changes the ratios between broadband RGB channels~\cite{vangastel2016new,moon2026rgb}.

To test this diagnosis, we build \method (\figref{fig:method}), which keeps the frozen encoder of Qwen3-VL-2B~\cite{bai2025qwen3vl} for semantic tasks.
Beside it, established specialist components supply the two missing operations from the source video: skin color averaged before resizing, a pixel pathway that differences neighboring face frames, and optical flow over the upper body.
On datasets held out from training, \method outperforms every evaluated VLM on both rates, with mean errors of 4.9\bpm for HR and 1.1 breaths per minute (brpm) for RR.
Removing the pixel pathway breaks HR and removing the optical flow breaks RR, so each rate depends on the operation our analysis assigns to it.
From its own readings, \method recognizes recent exercise at 60.9\% balanced accuracy, compared with at most 52.7\% for the VLMs.

Our contributions are:
\begin{itemize}[leftmargin=*,itemsep=1pt,topsep=2pt]
\item \bench, a systematic evaluation of psychological and physiological perception in VLMs, with contact-sensor labels, signal-matched inputs and audited splits.
\item An evaluation of 31 VLMs that locates the failure of physiology-dependent states in perception, and an analysis that traces it to two operations missing from the visual encoder.
\item \method, which adds these operations beside a frozen encoder and recovers HR and RR on unseen data.
\end{itemize}

\section{Related Work}
\label{sec:related}

\paragraph{Human-centric benchmarks.}
Human-centric benchmarks evaluate face and video understanding~\cite{qin2025facehuman,narayan2025facexbench,zhou2026humanvbench,li2026humanpcr}, emotion understanding and hallucination~\cite{zhang2026mmeemotion,xing2026emotionhallucer}, and contextual understanding and response selection~\cite{qin2025humansense}. EgoIntrospect uses egocentric video and physiological measurements for some judgments of self-reported internal states~\cite{wang2026egointrospect}, and HumanPhys evaluates physical quantities derived from source metadata, calibration and rendering~\cite{zhang2026humanphys}. \bench adds contact-sensor heart rate, respiration and oxygen saturation, and the states that depend on them, to facial cues, and reads every score against a constant or chance baseline.

\paragraph{Fine-grained and temporal perception in VLMs.}
Studies of VLM errors find visual-encoder blind spots~\cite{tong2024eyes} and information that internal features retain but generated answers fail to use~\cite{zhang2024why,fu2025hidden}. Video studies test single-frame shortcuts, sensitivity to frame order and content revealed only by temporal change~\cite{shangguan2025tomato,agarwal2026why,upadhyay2026time}, and probes recover repetition counts and ego-vehicle speed more accurately than the models' answers~\cite{khoshnoodi2026repprobe,winter2026speed}. We combine layerwise probes with frame shuffling and injected color or motion oscillations to locate where the pulse and breath are lost and whether answers follow the temporal evidence.

\paragraph{Camera physiology with large models.}
Remote photoplethysmography (rPPG) estimates the pulse from skin-color changes, and respiration from body motion~\cite{mcduff2023camera,narayanswamy2024bigsmall}. Frame-difference pathways also support general video reasoning~\cite{zhu2026comet}. Large-model methods learn frequency-oriented representations~\cite{yue2025bootstrapping}, generate heart-rate text~\cite{zhang2025periodllm} or predict waveforms~\cite{xie2026physllm}; others verify candidates, refine temporal features or select training videos~\cite{yang2026physagent,li2026physvr,dai2026rppgvqa}. The concurrent VITAL adds FactorizePhys-based physiological tokens beside semantic tokens for heart-rate prediction, tests recovery after exercise in stationary videos, and compares encoders and numerical prediction under distribution shift~\cite{yang2026vital}. \method differs in purpose: it tests the diagnosis of our analysis, adding frozen rPPG features, upper-body optical flow from 30\,fps video and skin-color averages at source resolution, and removing each at inference shows which operation each rate depends on.


\section{\bench}
\label{sec:bench}

\begin{figure*}[t]
  \centering
  \includegraphics[width=\textwidth]{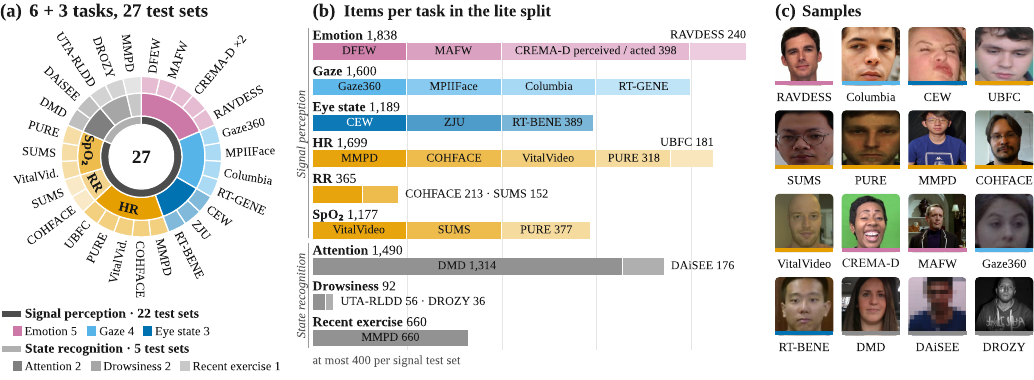}
  \vspace{-12pt}
  \caption{\textbf{Tasks, test sets and samples of \bench.}
  (a)~Six signal and three state tasks over 27 test sets, 22 for signals and five for states. (b)~Items per task in the lite split, at most 400 per signal test set; DAiSEE counts the 176 identity-balanced clips. (c)~Test-set samples; DAiSEE faces are pixelated.%
  }
  \label{fig:pipeline}
\end{figure*}

\bench builds its nine task categories (\secref{sec:bench:tasks}) from existing face and upper-body corpora in camera physiology, affective computing, gaze estimation, and attention and drowsiness research (\figref{fig:pipeline}).
These corpora carry labels that cannot be added later by watching the video, such as contact-sensor waveforms, self-reported drowsiness and whether a recording followed exercise.
We cut them into test items with re-derived labels and audited splits (\secref{sec:bench:data}) and fix the inputs and scoring of every task (\secref{sec:bench:protocol}).

\subsection{Tasks and labels}
\label{sec:bench:tasks}

\paragraph{Signal perception.}
Signal perception tests whether a model can read a facial cue or a vital sign from a single image, clip or window.
Facial cues are answered as categories: the emotion of a clip among the six to eleven classes of its dataset, the gaze direction in an image as one of nine regions mapped from the measured gaze angle, and whether the eyes are open or closed.
Regions test gaze direction without asking for calibrated degrees.
Vital signs are answered as numbers for a fixed window, HR and RR per minute and SpO$_2$ in percent, and are scored against contact sensors recorded with the video.
SpO$_2$ serves as a negative control, since broadband RGB channels blend the two narrow wavelengths at which oximeters measure it (\secref{sec:analysis}).

\paragraph{State recognition.}
State recognition tests whether a model can judge a person's attention, drowsiness or recent exercise from a recording of 3\,s to 20\,min.
Attention covers whether a driver looks at the road over a 3\,s window, labeled from per-frame gaze annotation (DMD~\cite{ortega2020dmd}), and whether a learner watching online lectures is engaged or distracted, from observers' four-level ratings with the lower two levels counted as distracted (DAiSEE~\cite{gupta2016daisee}).
Drowsiness has three levels, alert, low vigilance and drowsy, which participants report themselves (UTA-RLDD~\cite{ghoddoosian2019realistic}) or which we map from the Karolinska Sleepiness Scale (DROZY~\cite{massoz2016ulg}).
Recent exercise asks whether a recording was taken before or after exercise (MMPD~\cite{tang2023mmpd}).
A category's score is the equal-weight mean over its datasets.

\subsection{From recordings to items}
\label{sec:bench:data}

\paragraph{Test sets and splits.}
The signal tasks draw on 17 public corpora, which form 22 task--dataset test sets~\cite{bobbia2019unsupervised,stricker2014noncontact,tang2023mmpd,heusch2017reproducible,toye2023vitalvideos,liu2024summit,jiang2020dfew,liu2022mafw,cao2014cremad,livingstone2018ryerson,kellnhofer2019gaze360,zhang2017written,smith2013gaze,fischer2018rtgene,song2014eyes,cortacero2019rtbene,pan2007eyeblink} (\figref{fig:pipeline}a; per-dataset statistics and subject skin types in the supplement).
Each split follows its field's convention: physiological corpora are held out whole, as in cross-dataset rPPG evaluation~\cite{liu2023rppg}, and the other corpora use their official test fold or designated test subjects where these exist and are otherwise held out whole.
Signal perception is scored on a lite split of 7{,}868 items drawn from a pool of 120{,}430, with at most 400 items per test set, balanced classes and subjects spread evenly (\figref{fig:pipeline}b).
State recognition uses 2{,}242 test clips or windows from its five datasets, four of which appear only in this tier, with DAiSEE reduced to 176 identity-balanced clips (see below), for 10{,}110 test items from 21 public datasets in total.
We also release the full pool, on which scores and rankings closely match the lite split's.

\paragraph{Physiological labels and quality control.}
Physiological items are non-overlapping windows, 10\,s for HR and SpO$_2$ and 30\,s for RR, whose labels we recompute from the raw contact signals: HR and RR from the spectral peak of the pulse and respiration-belt waveforms, and SpO$_2$ as the oximeter mean.
Quality control removes 2{,}007 of 13{,}454 windows whose contact signal is unreliable, whose HR disagrees with the device or beat-to-beat rate by more than 5\bpm, or whose face appears in too few frames.

\paragraph{Leakage and identity audits.}
In the state tier, a class can coincide with a person: on the official DAiSEE test set, the 88 distracted clips come from 16 of 21 subjects, 25 of them from one person.
We pair each distracted clip with the nearest engaged clip of the same subject and recording, and Attention scores these 176 clips; the official split is kept as a shortcut audit (\secref{sec:eval:state}).
\begin{table*}[t]
  \caption{%
    \textbf{Main results.} Emotion: UAR; eye state and states: balanced accuracy; gaze: region recall; physiology: subject-level MAE (bpm, brpm, \%) and Pearson $r$ (c: the same answer for every item, so $r$ is undefined); all averaged over test sets. Attention averages DMD and identity-balanced DAiSEE, Drowsiness UTA-RLDD and DROZY. Params: total, A: activated. \textbf{Bold}: best; \underline{underline}: second best. Think \checkmark: thinking on. $\Delta$: \method minus its base, including the effect of training on the facial-cue tasks.%
  }
  \vspace{-10pt}
  \label{tab:main}
  \centering
  \scriptsize
  \setlength{\tabcolsep}{3pt}
  \begin{fptab}[w]
  \begin{tabular}{l c c >{\columncolor{tabface}}c>{\columncolor{tabface}}c>{\columncolor{tabface}}c >{\columncolor{tabphys}}c>{\columncolor{tabphys}}c>{\columncolor{tabphys}}c>{\columncolor{tabphys}}c>{\columncolor{tabphys}}c>{\columncolor{tabphys}}c >{\columncolor{tabstate}}c>{\columncolor{tabstate}}c>{\columncolor{tabstate}}c}
    \toprule
    & & & \multicolumn{9}{c}{Signal perception} & \multicolumn{3}{>{\columncolor{tabstateh}}c}{State recognition} \\
    \cmidrule(lr){4-12}\cmidrule(l){13-15}
    & & & \multicolumn{3}{>{\columncolor{tabfaceh}}c}{Facial cues} & \multicolumn{2}{>{\columncolor{tabphysh}}c}{HR} & \multicolumn{2}{>{\columncolor{tabphysh}}c}{RR} & \multicolumn{2}{>{\columncolor{tabphysh}}c}{SpO$_2$ (control)} & \cellcolor{tabstateh} & \cellcolor{tabstateh} & \cellcolor{tabstateh} \\
    \cmidrule(lr){4-6}\cmidrule(lr){7-8}\cmidrule(lr){9-10}\cmidrule(lr){11-12}
    Model & Params & Think & Emotion$\uparrow$ & Eye$\uparrow$ & Gaze$\uparrow$ & MAE$\downarrow$ & $r\uparrow$ & MAE$\downarrow$ & $r\uparrow$ & MAE$\downarrow$ & $r\uparrow$ & Attention$\uparrow$ & Drowsiness$\uparrow$ & \makecell{Recent\\exercise$\uparrow$} \\
    \midrule
    \rowcolor{tabref}Constant / chance &  &  & 0.138 & 0.500 & 0.125 & 16.2 &  & 5.7 &  & 1.93 &  & 0.500 & 0.333 & 0.500 \\
    \midrule
    \rowcolor{tabgroup}\multicolumn{15}{l}{\emph{Proprietary}} \\
    Seed-2.1-Pro & -- &  & 0.469 & 0.741 & 0.186 & 16.8 & +.04 & 5.7 & +.10 & 2.18 & +.06 & 0.612 & 0.420 & 0.517 \\
    Qwen3.8-Max & -- &  & 0.488 & 0.838 & 0.319 & 15.9 & +.05 & 5.9 & +.06 & 2.09 & +.05 & 0.586 & \underline{0.458} & 0.505 \\
    Gemini-3.8-Flash & -- &  & 0.518 & 0.882 & \underline{0.321} & \underline{15.0} & \underline{+.17} & 5.7 & \underline{+.17} & 2.12 & \textbf{+.14} & 0.530 & 0.387 & 0.453 \\
    Gemini-4-Argon & -- &  & \underline{0.532} & \underline{0.896} & \textbf{0.401} & 17.1 & \underline{+.17} & 5.6 & +.12 & 2.21 & +.05 & 0.613 & 0.450 & 0.392 \\
    Kimi-K3.1-Pro & -- & \checkmark & 0.496 & 0.781 & 0.212 & 15.7 & +.09 & 6.1 & +.04 & 2.09 & +.02 & \underline{0.661} & 0.356 & 0.468 \\
    \rowcolor{tabgroup}\multicolumn{15}{l}{\emph{Open-weight}} \\
    InternVL3 & 78B &  & 0.415 & 0.844 & 0.232 & 18.4 & +.02 & 6.6 & +.05 & 2.39 & -.01 & 0.570 & 0.391 & \underline{0.527} \\
    InternVL3.5 & 38B &  & 0.411 & 0.776 & 0.189 & 16.5 & +.05 & 5.7 & -.06 & 2.26 & +.01 & 0.552 & 0.426 & 0.490 \\
     &  & \checkmark & 0.418 & 0.814 & 0.194 & 16.9 & +.05 & 6.1 & -.00 & 2.19 & -.01 & 0.575 & 0.370 & 0.512 \\
    InternVL3.5 & 241B-A28B &  & 0.429 & 0.856 & 0.209 & 16.5 & +.03 & 5.9 & -.08 & 2.07 & +.08 & 0.564 & 0.420 & 0.506 \\
     &  & \checkmark & 0.429 & 0.861 & 0.206 & 16.2 & +.01 & 6.4 & -.04 & 2.13 & +.06 & 0.571 & 0.427 & 0.506 \\
    Qwen3-VL & 8B &  & 0.387 & 0.802 & 0.177 & 18.5 & +.09 & 6.8 & c & 2.28 & -.05 & 0.546 & 0.413 & 0.506 \\
    Qwen3-VL & 2B &  & 0.374 & 0.725 & 0.153 & 20.0 & -.03 & 6.7 & +.02 & 2.36 & -.03 & 0.533 & 0.390 & 0.525 \\
    Molmo2 & 8B &  & 0.361 & 0.803 & 0.227 & 15.9 & c & 6.9 & -.02 & 2.10 & +.03 & 0.501 & 0.379 & 0.514 \\
    Qwen3.5 & 397B-A17B &  & 0.464 & 0.831 & 0.230 & 15.7 & +.10 & 6.0 & +.05 & \underline{1.97} & \underline{+.11} & 0.566 & 0.380 & 0.521 \\
     &  & \checkmark & 0.478 & 0.824 & 0.240 & 15.6 & +.10 & 6.4 & +.01 & 2.16 & +.02 & 0.570 & 0.448 & 0.498 \\
    Qwen3.5 & 2B &  & 0.385 & 0.713 & 0.091 & 15.7 & +.02 & 6.4 & -.02 & 3.89 & -.04 & 0.439 & 0.214 & 0.261 \\
    LLaVA-OneVision-2 & 8B &  & 0.380 & 0.806 & 0.177 & 20.1 & +.04 & 10.1 & +.04 & 2.19 & c & 0.542 & 0.387 & 0.478 \\
    Qwen3.8 & 27B &  & 0.437 & 0.817 & 0.223 & 15.9 & +.05 & 5.6 & +.13 & 2.04 & \underline{+.11} & 0.569 & 0.374 & 0.514 \\
     &  & \checkmark & 0.443 & 0.808 & 0.220 & 16.5 & +.07 & 6.1 & +.01 & 2.16 & -.00 & 0.532 & \textbf{0.495} & 0.506 \\
    DeepSeek-V4.1-Flash & 552B &  & 0.418 & 0.798 & 0.217 & 16.1 & +.00 & 6.5 & +.03 & 2.07 & +.06 & 0.568 & 0.378 & 0.465 \\
     &  & \checkmark & 0.438 & 0.821 & 0.190 & 15.9 & +.06 & 6.2 & +.00 & 2.16 & +.05 & 0.578 & 0.432 & 0.490 \\
    MiniCPM-V-4.7 & 35B-A3B &  & 0.416 & 0.781 & 0.211 & 15.7 & +.11 & \underline{5.2} & +.15 & 2.15 & -.01 & 0.548 & 0.455 & 0.502 \\
     &  & \checkmark & 0.399 & 0.776 & 0.225 & 15.7 & +.09 & 5.9 & +.05 & 2.13 & -.06 & 0.557 & 0.392 & 0.507 \\
    Skywork-R1V2 & 38B & \checkmark & 0.316 & 0.760 & 0.168 & 15.9 & +.08 & 6.1 & +.02 & 2.25 & -.09 & 0.541 & 0.402 & 0.465 \\
    \midrule
    \rowcolor{tabgroup}\multicolumn{15}{l}{\emph{Trained model with additional physiological input}} \\
    \rowcolor{tabours}\method & 2B &  & \textbf{0.563} & \textbf{0.916} & 0.290 & \textbf{4.9} & \textbf{+.74} & \textbf{1.1} & \textbf{+.79} & \textbf{1.71} & -.01 & \textbf{0.713} & 0.438 & \textbf{0.609} \\
    \rowcolor{tabdelta}$\Delta$ vs.\ Qwen3-VL-2B &  &  & +0.188 & +0.191 & +0.137 & -15.1 & +.77 & -5.7 & +.77 & -0.65 & +.02 & +0.179 & +0.048 & +0.084 \\
    \bottomrule
  \end{tabular}
  \end{fptab}
\end{table*}

\subsection{Evaluation protocol}
\label{sec:bench:protocol}

\paragraph{Signal-matched inputs.}
Frames are sent as a timestamped image list, because some video interfaces merge neighboring frames into one token and would halve the sampling rate~\cite{wang2024qwen2vl,bai2025qwen3vl}.
HR and SpO$_2$ get a fixed face crop at 6\,fps, fast enough for pulse rates up to 3\,Hz~\cite{liu2023rppg}, and RR gets the head and upper chest at 2\,fps, since breathing stays below 0.7\,Hz.
These frames are lossless PNG, because chroma subsampling removes the color change of the pulse.
Emotion gets 16 frames of the clip, and gaze and eye state a single image.
State items use the upper-body region at 4\,fps, with long recordings sampled in short bursts, from 12 frames over 3\,s for DMD to 64 frames over up to 20\,min.

\paragraph{Answer parsing and failures.}
The prompt gives the number of frames and their time span, lists the options or the unit, and asks for a JSON answer.
State items are asked in three phrasings that vary the option order and answer format, each with a short rationale before the JSON, and their scores are averaged.
Answers that fail strict parsing go to a text-only judge, gpt-oss-20b~\cite{openai2025gptoss}, and unusable answers count as wrong or take the constant predictor's value.

\paragraph{Metrics and references.}
Physiological estimates are scored by subject-macro MAE together with Pearson $r$, which is computed within each test set and averaged over the test sets whose answers vary (\secref{sec:eval:perception}).
Emotion is scored by unweighted average recall (UAR), gaze by mean recall over the nine regions, and eye state and the state tasks by balanced accuracy.
Scores are read against a constant predictor that answers the training-set median and, for recall metrics, against chance averaged over a task's test sets.

\section{Evaluating VLMs on \bench}
\label{sec:eval}

\subsection{Setup}
\label{sec:eval:setup}

We evaluate 31 general VLMs: five proprietary models through their APIs and 26 open-weight models from 2B to 552B parameters.
Each model answers once with the sampling settings recommended on its model card and with thinking off where the model allows it; 14 models are also run with thinking on, for 45 runs per tier.
\tabref{tab:main} lists 18 of them; the supplement gives all 31 with intervals.


\subsection{Signal perception}
\label{sec:eval:perception}

\paragraph{Facial cues above chance, physiology at the constant predictor.}
Scores fall as the signal becomes harder to see in the frames (\tabref{tab:main}).
All evaluated VLMs read emotion and eye state well above chance, the best at 0.532 UAR and 0.896 balanced accuracy.
Gaze is read only partly, with the best model at 0.401 mean recall and the open-weight median at 0.203 against chance at 0.125.
Physiological estimates stay near the constant predictor: the best errors are 15.0\bpm for HR, 5.2\brpm for RR and 1.97\% for SpO$_2$, against 16.2, 5.7 and 1.93, and the best correlation with the sensor is $r=0.17$.

\begin{wrapfigure}{r}{0.5\textwidth}
  \centering
  \includegraphics[width=\linewidth]{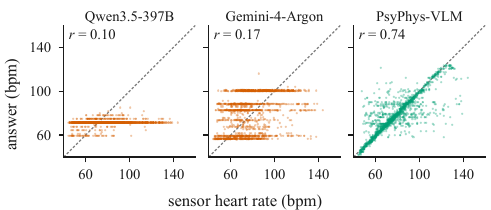}
  \vspace{-12pt}
  \caption{\textbf{VLMs answer heart rate from a prior.} Answer against the contact-sensor heart rate on the 1,699 lite clips; dashed: identity; $r$: mean within-corpus correlation. The two VLMs stay on a few typical values; \method follows the sensor.}
  \label{fig:prior}
\end{wrapfigure}

\paragraph{Answers from a prior.}
VLMs answer physiological questions with a few habitual values that do not follow the sensor (\figref{fig:prior}).
Qwen3.5-397B answers 72\bpm for 86\% of the heart-rate clips, Gemini-4-Argon one of four values in 65\% of its answers, and Qwen3-VL-8B 12\brpm for all 365 respiration clips, whereas \method follows the sensor on the same clips ($r=0.74$).
Their error therefore tracks how far the habitual value lies from each corpus mean, so nearly every VLM trails the constant predictor on UBFC-rPPG, whose subjects average 98\bpm, and every VLM beats it on PURE (69\bpm). Rewording the question, stating that each heartbeat slightly changes skin color, or adding labeled examples to the prompt spreads the answers, but their correlation with the sensor stays weak ($|r|\leq0.33$).

\paragraph{Proprietary models, scale and thinking.}
Proprietary and larger models score higher on facial cues, thinking does not, and none of the three improves physiology.
The proprietary models lead open-weight ones on emotion (mean 0.501 against 0.409) and gaze (0.288 against 0.194), and within a family, scale raises gaze and eye state (InternVL3-8B to 78B).
HR error stays near the constant's in both families.
Thinking lowers emotion and eye state in 8 of 14 models.

\subsection{State recognition}
\label{sec:eval:state}

\paragraph{Attention above chance, recent exercise at chance.}
State recognition follows the same order as the signals it draws on (\tabref{tab:main}, right).
Attention, cued mainly by gaze, is above chance in 41 of the 45 runs and on DMD in 42, the best at 0.810.
Drowsiness, cued by eye behavior over minutes, is above chance in 32 runs, 31 on UTA-RLDD but only 12 on DROZY.
Recent exercise, which raises the heart rate, is above chance in only 3 runs, none by more than 0.03.

\paragraph{Reading versus using.}
State scores do not follow the models' signal readings.
Across the 31 models with both tiers, gaze recall correlates with DMD accuracy at $\rho=0.30$ and eye state with UTA-RLDD at 0.06, whereas emotion, which the road question does not involve, correlates with DMD at 0.59.
Thinking lifts no run above chance on recent exercise, although it raises drowsiness in 11 of the 14 pairs.
\paragraph{Given the heart rate.} Given the sensor heart rate of each 10\,s segment as text before the unchanged question, InternVL3-78B rises from 0.527 to 0.715, Qwen3.8-27B from 0.514 to 0.683 and Qwen3.5-397B from 0.521 to 0.636.
With the same text and no frames, they score 0.712, 0.716 and 0.723.
Qwen3-VL-2B, the base of \method, does not use the text: it answers ``before exercise'' to nearly every window and falls to 0.471.

\paragraph{An identity shortcut in engagement.}
On DAiSEE, where the distracted clips concentrate on a few students (\secref{sec:bench:data}), 41 of 45 runs are above chance on the official split and 4 on the split balanced within each subject and recording, and no run scores higher after balancing.
Since both splits score the same predictions, the drop in mean balanced accuracy from 0.599 to 0.514 indicates that part of the score comes from recognizing the person and the session.
\section{Why Do VLMs Miss the Pulse and the Breath?}
\label{sec:analysis}
\label{sec:analysis:req}

We follow both rates from the input frames to the answer and ask at each stage whether the signal is still there; the supplement shows every probed model.

\begin{wrapfigure}{r}{0.5\textwidth}
  \centering
  \includegraphics[width=\linewidth]{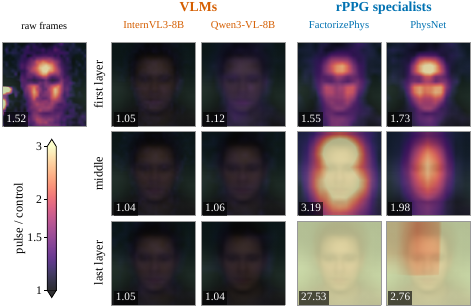}
  \vspace{-12pt}
\caption{\textbf{Pulse-power maps across facial regions.}
Values are relative to frequency-matched controls; badges show median ratios across 499 clips (1: no pulse).}
  \label{fig:pulsecam}
\end{wrapfigure}

\paragraph{The input carries both rates; SpO$_2$ barely changes it.}
On the same 60 frames the VLMs receive, the training-free POS estimator~\cite{wang2017algorithmic} recovers HR at $r=0.85$ and the brightness of the chest band recovers RR at $r=0.56$, both far above every VLM.
The pulse changes skin color by less than one quantization level, so it survives only if skin pixels are averaged before the image is re-quantized~\cite{verkruysse2008remote,rapczynski2019effects}; dropping frames or JPEG compression removes most of it.
SpO$_2$ instead needs two separate wavelengths~\cite{vangastel2016new}, and a one-point change moves the ratio of ratios more than ten times as much at an oximeter's wavelengths as for the best RGB band pair, which makes it the negative control.
The two rates are therefore lost inside the model.

\subsection{Where the pulse disappears}
\label{sec:analysis:where}

To locate the loss, we map pulse power through the visual encoders of five open VLMs and five rPPG specialists on 499 HR clips from UBFC-rPPG and PURE, scoring each patch against frequency-matched controls so that 1 means no pulse-specific signal (\figref{fig:pulsecam}).

\paragraph{The encoders lose the pulse in their early layers.}
In the raw frames, the pulse concentrates on the forehead and cheeks (median ratio 1.52).
The specialists keep this pattern and strengthen it with depth, FactorizePhys up to 27.5 at its last layer, whereas every VLM encoder flattens it to about 1 from its first layers on.
The flattening is active: when we inject a uniform color oscillation into the frames, the early attention and MLP branches of InternVL3-8B and Qwen3-VL-8B partly subtract it, while natural variation in the same frequency band grows 1,000- to 5,000-fold and buries what remains.
A linear decoder, which can pick out the few directions that still carry the pulse, reads HR from the patch embedding of every VLM before its first block ($r=0.83$--$0.86$), less well with depth, and not after the projector ($r\le0.11$), so no pulse reaches the language model.
\subsection{Where the breath disappears}
\label{sec:analysis:breath}

\begin{wrapfigure}{r}{0.5\textwidth}
  \centering
  \includegraphics[width=\linewidth]{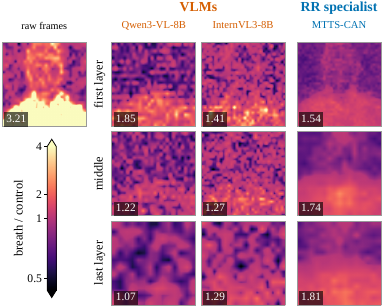}
  \vspace{-12pt}
  \caption{\textbf{Breathing-power localization across depth.}
Badges: lower-to-upper power ratio (1: no torso localization).}
  \label{fig:breathcam}
\end{wrapfigure}

\paragraph{The encoders keep the chest position but lose its motion.}
Breathing shows as periodic motion of the torso, so we track breathing power through the encoders by the ratio of power in the torso region to the region above it (\figref{fig:breathcam}).
In the raw frames, breathing power concentrates on the torso (ratio 3.21).
The VLM encoders lose this contrast with depth, whereas the RR specialist MTTS-CAN keeps it and slightly raises it across its frame-difference layers.
Linear probes on the projector output still read the position of the chest in each frame ($r=0.73$--$0.87$) but hardly its change between frames ($r=0.10$--$0.37$), which carries the breathing rate; MTTS-CAN keeps the change at $r=0.62$.

\subsection{Changing the visual input}
\label{sec:analysis:time}

\begin{wrapfigure}[11]{r}{0.5\textwidth}  
  \centering
  \includegraphics[width=\linewidth]{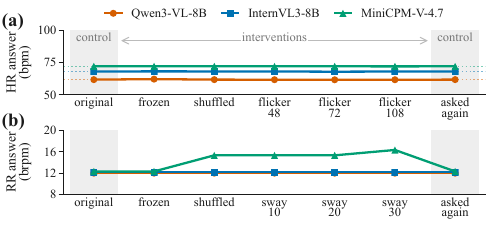}
  \vspace{-12pt}
\caption{\textbf{Predicted rates under visual-input interventions.}
(a) Heart rate (499 clips). (b) Respiration rate (365 clips).
Shading: untouched-frame controls; dotted lines: baselines.}
  \label{fig:inputs}
\end{wrapfigure}

\paragraph{The answers do not follow the temporal evidence.}
If the answers used the temporal evidence, changing the frames should change the predicted rates.
We apply four changes to the input of five VLMs from four encoder families, freezing the sequence, shuffling the frame order, and imposing a facial flicker or a torso sway at a set rate, with the untouched frames, asked twice, as controls (\figref{fig:inputs} for three of them).
The heart-rate answers stay flat under every change: as the flicker sweeps from 48 to 108\,bpm, no model's mean answer moves by more than 0.2\,bpm.
The respiration answers move by at most 1\,brpm as the sway goes from 10 to 30\,brpm; the only shift, MiniCPM-V-4.7 rising to about 15\,brpm, appears as soon as the frames are shuffled and does not follow the imposed rate.

\paragraph{What a model that reads both needs.}
Every specialist relates neighboring frames at or just after its input, whereas a VLM relates frames only in the language model, after the pulse is gone, so training the language model alone has little to work with~\cite{zhang2024why}; \secref{sec:method} adds both operations beside the semantic encoder.

\section{The Construction of \method}
\label{sec:method}

We build \method to test the diagnosis of \secref{sec:analysis}: supplying color averaging and frame comparison beside the encoder of Qwen3-VL-2B~\cite{bai2025qwen3vl} should recover both rates (\secref{sec:method:rates}) and the state that depends on them (\secref{sec:method:states}).
If the diagnosis holds, removing an input should break the rate that depends on it, while SpO$_2$, which receives the same inputs but barely changes the RGB ratios, should still not follow the sensor (\secref{sec:analysis:req}).

\subsection{Inputs and training}
\label{sec:method:inputs}

\begin{wrapfigure}{r}{0.5\textwidth}
  \centering
  \includegraphics[width=\linewidth]{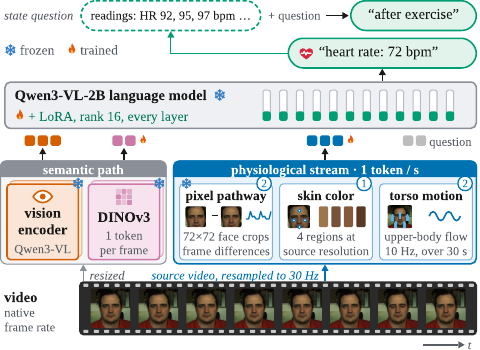}
  \vspace{-12pt}
  \caption{%
    \textbf{\method.} Three inputs bypass the frozen vision encoder, each serving an operation the VLMs lack (i--iii, \secref{sec:method}); an input without a physiological window gets one no-signal token.
  }
  \label{fig:method}
\end{wrapfigure}

\paragraph{Streams beside the encoder.}
\method freezes Qwen3-VL-2B, whose encoder still handles the facial cues, trains rank-16 LoRA~\cite{hu2022lora} in its language model and adds one DINOv3 token per frame~\cite{simeoni2025dinov3} (\figref{fig:method}).
A physiological stream adds one token per second, built from three inputs that read the source video at a resolution and frame rate the VLMs do not receive: skin color averaged over four face regions at source resolution, which performs the averaging before re-quantization~\cite{rapczynski2019effects}; a frozen FactorizePhys pathway~\cite{joshi2024factorizephys}, trained on eight public rPPG corpora, which differences $72\!\times\!72$ face crops at 30\,fps for the pulse; and grid optical flow over the upper body across 30\,s for breathing.
Each input is dropped with probability 0.1 during training, so removing one at inference gives the model an input it has seen.
Because the stream depends only on the input type, one model answers all tasks.

\paragraph{Reading, then judging.}
For a state question, \method first reads the signals the state draws on across the recording, writes the readings as a short paragraph before the question and answers from the same frames and prompt phrasings as the VLMs.
Its state training windows carry the model's own readings, never sensor values, share no subject with the test sets and exclude MMPD and DROZY.

\paragraph{Training data.}
\method is trained in one stage on 525{,}038 items from 19 public datasets; the supplement gives the data and training details.
The six physiological test corpora are absent from training, and contact-BVP fingerprints rule out shared recordings.

\subsection{Recovering the rates}
\label{sec:method:rates}

\paragraph{Readings recovered.}
On the five held-out HR corpora, \method reaches 4.9\bpm mean MAE at $r=0.74$, and on the two RR corpora 1.1\brpm at $r=0.79$ (\tabref{tab:main}), against 20.0\bpm and 6.7\brpm for its base Qwen3-VL-2B, whose correlations stay near zero.
On the same windows, its HR error falls within the range of rPPG specialists trained on other corpora and is below all of them on VitalVideo and MMPD (VitalVideo 2.3 against 3.2\bpm for the best specialist).
Combining the frozen pathway with skin color, motion and the frames gives a lower mean error than the pathway read on its own (4.9 against 5.8\bpm).
SpO$_2$ does not follow the sensor ($r=-0.01$), as the control predicts.

\begin{wraptable}{r}{272pt}
  \caption{%
    \textbf{Removing one input at inference.} Top: subject-macro MAE on the lite split; \textbf{bold}: the MAE at least doubles. col.: skin color; mot.: upper-body flow; path.: pixel pathway; phys: all three; const.: constant predictor.
    Bottom: balanced accuracy of the same model with and without its own readings in the prompt (same frames, three phrasings); sensor HR: its heart-rate readings replaced by the contact sensor's.
  }
  \label{tab:intervention}
  \centering
  \scriptsize
  \setlength{\tabcolsep}{1.8pt}
  \begin{fptab}[n]
  \begin{tabular}{l >{\columncolor{tabdelta}}r r r r r r >{\columncolor{tabgroup}}r}
    \toprule
    & \cellcolor{white} & \multicolumn{5}{c}{input removed at inference} & \cellcolor{white} \\
    \cmidrule(lr){3-7}
    Test set & ctrl. & $-$col. & $-$mot. & $-$path. & $-$phys & $-$DINO & const. \\
    \midrule
    \rowcolor{tabgroup}\multicolumn{8}{l}{\emph{HR, subject-macro MAE (\bpm)}} \\
    UBFC-rPPG & 1.88 & 2.14 & 1.38 & \textbf{20.74} & \textbf{14.48} & 1.39 & 19.72 \\
    PURE & 2.45 & 3.29 & 3.49 & \textbf{11.60} & \textbf{25.98} & 3.10 & 22.37 \\
    VitalVideo & 2.27 & 2.76 & 2.41 & \textbf{9.86} & \textbf{16.42} & 2.87 & 12.50 \\
    COHFACE & 7.70 & 7.88 & 8.02 & 10.35 & \textbf{17.61} & 10.32 & 14.02 \\
    MMPD & 10.02 & 9.62 & 9.77 & 12.78 & 13.13 & 9.20 & 12.56 \\
    \addlinespace[2pt]
    \rowcolor{tabgroup}\multicolumn{8}{l}{\emph{RR, subject-macro MAE (\brpm)}} \\
    COHFACE & 1.34 & 1.30 & \textbf{3.88} & 1.23 & \textbf{7.87} & 1.31 & 7.18 \\
    SUMS & 0.77 & 0.90 & \textbf{4.54} & 0.94 & \textbf{4.06} & 1.05 & 4.21 \\
    \addlinespace[2pt]
    \multicolumn{8}{l}{\emph{SpO$_2$, 3 test sets}: control 1.43--2.13, constant 1.38--3.03;} \\
    \multicolumn{8}{l}{one physiological part moves it by $\le$0.06, $-$DINO by $\le$0.87.} \\
    \bottomrule
  \end{tabular}
  \end{fptab}

  \vspace{4pt}
  \begin{fptab}[n]
  \begin{tabular}{l l >{\columncolor{tabdelta}}r r r >{\columncolor{tabgroup}}r}
    \toprule
    State & Test set & readings & no readings & sensor HR & chance \\
    \midrule
    Recent exercise & MMPD & 0.609 & 0.484 & 0.728 & 0.500 \\
    Attention & DMD & 0.883 & 0.663 & -- & 0.500 \\
     & DAiSEE, balanced & 0.542 & 0.515 & -- & 0.500 \\
    Drowsiness & UTA-RLDD & 0.520 & 0.420 & -- & 0.333 \\
     & DROZY & 0.356 & 0.284 & -- & 0.333 \\
    \bottomrule
  \end{tabular}
  \end{fptab}
\end{wraptable}

\paragraph{Removing an input.}
Removing the pathway or the flow breaks the rate that depends on it, while removing skin color costs little (\tabref{tab:intervention}).
Without the pixel pathway, HR on UBFC-rPPG rises from 1.9 to 20.7\bpm, past the constant predictor, and at least quadruples on PURE and VitalVideo, while RR holds.
Without the upper-body flow, RR loses its correlation (COHFACE $r$ from 0.71 to 0.12, SUMS from 0.88 to 0.08), while HR moves by at most 1.0\bpm.
Retrained without the physiological stream, the model answers HR and RR near the constant predictor (UBFC-rPPG 22.7 against 19.7\bpm) while its facial cues stay nearly unchanged; adding rank-16 LoRA to its vision encoder improves gaze but leaves HR and RR there (22.2\bpm).

\subsection{States from the readings}
\label{sec:method:states}

With its own readings in the prompt, \method recognizes recent exercise at 0.609 balanced accuracy, where the VLMs reach at most 0.527 and its base 0.525 (\tabref{tab:main}).
With the same weights and frames but no readings, it falls to 0.484 on recent exercise and from 0.883 to 0.663 on DMD (\tabref{tab:intervention}, bottom), and readings shuffled across windows or set to the training median leave it at chance.
Given the sensor heart rate in place of its own HR readings, the same model reaches 0.728, above a threshold on the sensor rate alone (0.673), so it uses the readings and the remaining gap lies in its HR estimates.
A pipeline that writes the frozen pathway's HR readings into the prompt of Qwen3.8-27B reaches 0.561, whereas \method\ given the same pathway readings in place of its own reaches 0.667.

\section{Conclusion}
\label{sec:conclusion}

We introduce \bench, a systematic evaluation of psychological and physiological perception in VLMs, and find across 31 VLMs that facial cues are read well above chance and gaze only partly, while physiological estimates do not follow the contact sensors regardless of scale, proprietary training or thinking.
The pulse and the breath reach these models but are lost in their visual encoders, which neither average skin color before re-quantization nor compare neighboring frames before the language model.
Supplying these two operations beside the encoder lets a 2B model read heart rate and respiration on held-out corpora and judge recent exercise from its own readings.
This motivates VLMs that place measurement front-ends beside their semantic encoders when a question concerns physiology.

\section*{Authors}
\addcontentsline{toc}{section}{Authors}
Yifei Li$^{*}$,
Juncheng Yan$^{*}$,
Naichuan Zheng$^{*}$,
Jack Tang$^{*}$,
Peiyu Wang$^{*}$,
Mingyu Zhang,
Yiru Zhang,
Wenrui Liang,
Sicheng Dai,
Yuntao Wang,
Yuanchun Shi

\smallskip
\noindent{\small $^{*}$Equal contribution.}

\bibliography{main}

\clearpage
\maketitlesupplementary
\setcounter{section}{0}
\raggedbottom
\setcounter{topnumber}{4}\setcounter{dbltopnumber}{4}\setcounter{totalnumber}{6}
\renewcommand{\topfraction}{0.95}\renewcommand{\dbltopfraction}{0.95}
\renewcommand{\textfraction}{0.05}\renewcommand{\floatpagefraction}{0.85}\renewcommand{\dblfloatpagefraction}{0.85}
\renewcommand{\thesection}{\Alph{section}}
\renewcommand{\theHsection}{supp.\Alph{section}}
\renewcommand{\theHsubsection}{\theHsection.\arabic{subsection}}

This supplement provides details for each paper section.

\medskip
\noindent\textbf{Contents}\par\smallskip
\begin{multicols}{2}  
\noindent\textbf{Section~\ref{sec:suppl:bench}.} Benchmark.
\begin{itemize}[leftmargin=1.5em,itemsep=0pt,topsep=1pt]
  \item \S\,\ref{sec:suppl:bench:sets}. Test sets and labels.
  \item \S\,\ref{sec:suppl:bench:qc}. Physiological labels and quality control.
  \item \S\,\ref{sec:suppl:bench:subjects}. Test subjects.
  \item \S\,\ref{sec:suppl:bench:audits}. Audits.
  \item \S\,\ref{sec:suppl:bench:pool}. Lite split and released pool.
\end{itemize}
\noindent\textbf{Section~\ref{sec:suppl:protocol}.} Evaluation protocol.
\begin{itemize}[leftmargin=1.5em,itemsep=0pt,topsep=1pt]
  \item \S\,\ref{sec:suppl:protocol:models}. Models.
  \item \S\,\ref{sec:suppl:protocol:prompts}. Prompts.
  \item \S\,\ref{sec:suppl:protocol:parsing}. Parsing and unusable answers.
  \item \S\,\ref{sec:suppl:protocol:stats}. Statistics.
\end{itemize}
\noindent\textbf{Section~\ref{sec:suppl:full}.} Results of all VLMs.
\begin{itemize}[leftmargin=1.5em,itemsep=0pt,topsep=1pt]
  \item \S\,\ref{sec:suppl:full:runs}. All runs with intervals.
  \item \S\,\ref{sec:suppl:full:prompts}. Prompt controls.
\end{itemize}
\noindent\textbf{Section~\ref{sec:suppl:probe}.} Following the pulse through the model.\par
\noindent\textbf{Section~\ref{sec:suppl:gaze}.} Gaze: asking for angles.\par
\noindent\textbf{Section~\ref{sec:suppl:model}.} \method.
\begin{itemize}[leftmargin=1.5em,itemsep=0pt,topsep=1pt]
  \item \S\,\ref{sec:suppl:model:data}. Training data.
  \item \S\,\ref{sec:suppl:model:inputs}. Inputs.
  \item \S\,\ref{sec:suppl:model:pathway}. Pixel pathway.
  \item \S\,\ref{sec:suppl:model:opt}. Optimization, decoding and state items.
\end{itemize}
\noindent\textbf{Section~\ref{sec:suppl:ablation}.} Ablations and controls.
\begin{itemize}[leftmargin=1.5em,itemsep=0pt,topsep=1pt]
  \item \S\,\ref{sec:suppl:ablation:remove}. Removing an input.
  \item \S\,\ref{sec:suppl:ablation:retrain}. Retraining.
  \item \S\,\ref{sec:suppl:ablation:frames}. Reading the same frames.
  \item \S\,\ref{sec:suppl:ablation:states}. Readings and states.
\end{itemize}
\noindent\textbf{Section~\ref{sec:suppl:release}.} Limitations, release and ethics.\par
\end{multicols}

\section{Benchmark}
\label{sec:suppl:bench}

\subsection{Test sets and labels}
\label{sec:suppl:bench:sets}
\begin{table*}[t]
  \caption{\textbf{\bench test sets.} \emph{Subj.}: test subjects (``---'' where the source has no subject IDs). \emph{Videos}: source videos, clips or images covered by the test items. \emph{Items}: windows, clips or images; \emph{lite} is the subset of at most 400 per test set on which all VLMs run. \emph{cross-dataset}: held out from all training data. $^{\ast}$Tracks. $^{\dagger}$Trained models regress a 3-D gaze angle. $^{\ddagger}$At most 1{,}000 frames per subject. $^{\S}$Includes 22{,}498 horizontally flipped copies.}
  \label{tab:datasets}
  \centering
  \scriptsize
  \setlength{\tabcolsep}{2.4pt}
  \renewcommand{\arraystretch}{1.08}
  \begin{fptab}[w]
  \begin{tabular}{@{}
      >{\raggedright\arraybackslash}p{1.25cm}  
      l                                          
      r r r r                                    
      l                                          
      >{\raggedright\arraybackslash}p{2.95cm}  
      >{\raggedright\arraybackslash}p{1.55cm}  
      l l @{}}                                   
    \toprule
    & & & & \multicolumn{2}{c}{Items} & \multicolumn{2}{c}{Input} & & & \\
    \cmidrule(lr){5-6}\cmidrule(lr){7-8}
    Task & Dataset & Subj. & Videos & full & lite & length & frames, region, format & Output & Ground truth & Split \\
    \midrule
    \multicolumn{11}{@{}l}{\textbf{Signal perception}} \\
    \addlinespace[1pt]
    \multirow{5}{=}{Heart rate}
      & UBFC-rPPG~\cite{bobbia2019unsupervised} & 42  & 42 & 181    & 181 & \multirow{5}{*}{10\,s}
      & \multirow[t]{10}{=}{\emph{HR, SpO$_2$}: 60 frames at 6\,fps; $1.5\times$ face box (rPPG-Toolbox), $224^2$.\\ \emph{RR}: 60 frames at 2\,fps; head to upper chest, long side 448.\\ \emph{All}: crop fixed over the window; lossless PNG; per-frame timestamps}
      & \multirow{5}{=}{number, bpm}
      & \multirow{5}{*}{contact PPG (BVP)} & \multirow{5}{*}{cross-dataset} \\
      & PURE~\cite{stricker2014noncontact}        & 10  & 58   & 318    & 318 & & & & & \\
      & MMPD~\cite{tang2023mmpd}                  & 33  & 635  & 2{,}720 & 400 & & & & & \\
      & COHFACE~\cite{heusch2017reproducible}     & 40  & 160  & 847    & 400 & & & & & \\
      & VitalVideo~\cite{toye2023vitalvideos}     & 819 & 1{,}512 & 2{,}654 & 400 & & & & & \\
    \addlinespace[1.5pt]
    \multirow{3}{=}{SpO$_2$}
      & PURE~\cite{stricker2014noncontact}        & 10  & 59   & 377    & 377 & \multirow{3}{*}{10\,s} &
      & \multirow{3}{=}{number, \%}
      & finger oximeter & \multirow{3}{*}{cross-dataset} \\
      & VitalVideo~\cite{toye2023vitalvideos}     & 878 & 1{,}757 & 3{,}502 & 400 & & & & oximeter & \\
      & SUMS~\cite{liu2024summit}                 & 10  & 36 & 483    & 400 & & & & contact sensor & \\
    \addlinespace[1.5pt]
    \multirow{2}{=}{Resp.\ rate}
      & COHFACE~\cite{heusch2017reproducible}     & 40  & 134  & 213    & 213 & \multirow{2}{*}{30\,s}
      &
      & \multirow{2}{=}{number, breaths/min}
      & resp.\ belt & \multirow{2}{*}{cross-dataset} \\
      & SUMS~\cite{liu2024summit}                 & 10  & 34 & 152    & 152 & & & & contact sensor & \\
    \addlinespace[1.5pt]
    \multirow{5}{=}{Facial emotion}
      & DFEW~\cite{jiang2020dfew}                 & --- & 2{,}341 & 2{,}341 & 400 & \multirow{5}{*}{clip}
      & \multirow[t]{5}{=}{16 frames uniformly over the clip; long side ${\leq}448$, JPEG; no timestamps}
      & \multirow[t]{5}{=}{1 of $K$ classes; $K$ = 7, 11, 6, 6, 8 (row order)}
      & official label & official fold 1 \\
      & MAFW~\cite{liu2022mafw}                   & --- & 1{,}839 & 1{,}839 & 400 & & & & official label & official fold 1 \\
      & CREMA-D, perceived~\cite{cao2014cremad}   & 18  & 1{,}376 & 1{,}376 & 400 & & & & viewer vote, muted & public fold 1 \\
      & CREMA-D, acted~\cite{cao2014cremad}       & 18  & 1{,}463 & 1{,}463 & 398 & & & & actor intent & public fold 1 \\
      & RAVDESS~\cite{livingstone2018ryerson}     & 4   & 240     & 240    & 240 & & & & actor intent & public fold 1 \\
    \addlinespace[1.5pt]
    \multirow{4}{=}{Gaze direction}
      & Gaze360~\cite{kellnhofer2019gaze360}      & 68$^{\ast}$ & 16{,}031 imgs & 16{,}031 & 400 & \multirow{4}{*}{image}
      & \multirow[t]{4}{=}{1 image: $224^2$ normalized face; no timestamp}
      & \multirow{4}{=}{1 of 9 regions$^{\dagger}$}
      & official 3D gaze & official test \\
      & MPIIFaceGaze~\cite{zhang2017written}      & 15  & 37{,}667 imgs$^{\S}$ & 44{,}996 & 400 & & & & official 3D gaze & official list \\
      & ColumbiaGaze~\cite{smith2013gaze}         & 56  & 5{,}880 imgs  & 5{,}880  & 400 & & & & fixed targets & cross-dataset \\
      & RT-GENE~\cite{fischer2018rtgene}          & 15  & 15{,}000 imgs$^{\ddagger}$ & 15{,}000 & 400 & & & & eye-tracking glasses & cross-dataset \\
    \addlinespace[1.5pt]
    \multirow{3}{=}{Eye state}
      & CEW~\cite{song2014eyes}                   & --- & 2{,}423 imgs  & 2{,}423  & 400 & \multirow{3}{*}{image}
      & \multirow[t]{3}{=}{1 image: face (ZJU: $24^2$ grey single-eye patch); no timestamp}
      & \multirow{3}{=}{open / closed}
      & official label & cross-dataset \\
      & RT-BENE~\cite{cortacero2019rtbene}        & 16  & 15{,}754 imgs$^{\ddagger}$ & 15{,}754 & 389 & & & & blink annotation & cross-dataset \\
      & ZJU-Eyeblink~\cite{pan2007eyeblink}       & --- & 1{,}640 imgs  & 1{,}640  & 400 & & & & official label & official test \\
    \midrule
    \multicolumn{11}{@{}l}{\textbf{State recognition: three categories} (one item = one clip or window; no lite split; 2{,}242 scored items, the official DAiSEE set is an audit)} \\
    \addlinespace[1pt]
    \multirow{3}{=}{Attention}
      & DMD~\cite{ortega2020dmd}                  & 3   & 8    & 1{,}314 & all & 3\,s
      & \multirow[t]{6}{=}{4\,fps; clips over 16\,s: 8 bursts $\times$ 2\,s = 64 frames (DAiSEE 40, DMD 12 over 3\,s); upper-body box fixed over the clip; long side 448, lossless PNG; timestamps}
      & on / away from road
      & per-frame gaze annot. & test subjects \\
      & DAiSEE~\cite{gupta2016daisee}             & 21  & 1{,}784 & 1{,}784 & all & 10\,s &
      & \multirow{2}{=}{distracted / engaged}
      & annotated level & official Test \\
      & DAiSEE, balanced                          & 16  & 176     & 176     & all & 10\,s & & & annotated level & paired subset \\
    \multirow{2}{=}{Drowsiness}
      & UTA-RLDD~\cite{ghoddoosian2019realistic}  & 18  & 56      & 56      & all & 3--20\,min &
      & \multirow{2}{=}{alert / low vig.\ / drowsy}
      & self-reported state & official test \\
      & DROZY~\cite{massoz2016ulg}                & 14  & 36      & 36      & all & ${\approx}10$\,min & & & KSS self-report & cross-dataset \\
    Recent exercise
      & MMPD~\cite{tang2023mmpd}                  & 33  & 660     & 660     & all & 60\,s &
      & pre / post
      & recording condition & all recordings \\
    \addlinespace[2pt]
    \midrule
    \multicolumn{11}{@{}l}{\textbf{Signal perception:} full split 120{,}430 items (physiology 11{,}447, emotion 7{,}259, gaze 81{,}907, eye state 19{,}817); lite split 7{,}868 items.} \\
    \multicolumn{11}{@{}l}{\textbf{Total:} 10{,}110 test items from 21 public datasets.} \\
    \bottomrule
  \end{tabular}
  \end{fptab}
\end{table*}

\tabref{tab:datasets} lists the 27 test sets.
Signal perception has 22 of them and state recognition has 5.
For each test set, the table gives the subjects, items, inputs, labels and split.

Emotion is answered as one of the $K$ classes of its dataset, with $K$ between 6 and 11.
Gaze is answered as one of nine regions, which we map from the measured gaze angle: pitch of at least $10^\circ$ up or down and yaw of at least $15^\circ$ left or right as seen in the image, combined into the center, four sides and four corners.
Eye state is answered as open or closed.
HR, RR and SpO$_2$ are answered as numbers.

Each state label comes from the source recording.
DMD labels whether a driver's gaze is on the road in a 3\,s window, based on per-frame gaze annotation.
Its designated test side has 3 subjects and 1{,}314 windows, and Attention pairs it with the 176 identity-balanced DAiSEE clips.
DAiSEE labels engagement with four levels rated by observers, and we count the lower two levels as distracted.
In UTA-RLDD, participants report whether they are alert, in low vigilance or drowsy.
For DROZY, we map Karolinska Sleepiness Scale scores of 1--3, 4--6 and 7--9 to the same three levels.
MMPD records whether a video was taken before or after exercise.

Chance for a recall-based metric is $1/K$ for each test set.
We average it over the test sets of a task.
This gives 0.138 for emotion and 0.333 for drowsiness.
Gaze is at 0.125 because MPIIFaceGaze covers only six of the nine regions.
Eye state and the binary states are at 0.500.

\subsection{Physiological labels and quality control}
\label{sec:suppl:bench:qc}

\begin{table}[t]
  \caption{\textbf{Quality control of the physiological windows.} Top: windows removed by each rule. Bottom: windows kept per test set.}
  \label{tab:qc}
  \centering
  \scriptsize
  \setlength{\tabcolsep}{4pt}
  \begin{fptab}[n]
  \begin{tabular}{@{}p{0.72\linewidth} r@{}}
    \toprule
    Rule & Windows removed \\
    \midrule
    \multicolumn{2}{@{}l}{\emph{Unreliable contact signal} (1{,}209)} \\
    Pulse signal-quality index below 0.5 & 944 \\ 
    Respiration-belt signal-quality index below 0.5 & 130 \\ 
    Oximeter artifacts: no reading in the window, clip medians at rest differing by more than 4 points, sentinel values, readings below 70\% or jumps above 4 points & 114 \\ 
    Missing sensor channel or flat waveform & 21 \\ 
    \addlinespace[2pt]
    \multicolumn{2}{@{}l}{\emph{HR disagrees with an independent rate} (794)} \\
    Differs from the device HR by more than 5\bpm & 587 \\ 
    Differs from the beat-to-beat HR by more than 5\bpm & 207 \\ 
    \addlinespace[2pt]
    \multicolumn{2}{@{}l}{\emph{Too few usable frames} (4)} \\
    Face detected in fewer than 90\% of frames & 2 \\ 
    Gap in the frame timestamps & 2 \\ 
    \midrule
    Total, of 13{,}454 candidate windows & 2{,}007 \\
    \bottomrule
  \end{tabular}
  \end{fptab}

  \vspace{4pt}
  \begin{fptab}[n]
  \begin{tabular}{@{}l l r r r@{}}
    \toprule
    Signal & Test set & candidates & removed & kept \\
    \midrule
    HR & UBFC-rPPG & 248 & 67 & 181 \\
    HR & PURE & 378 & 60 & 318 \\
    HR & VitalVideo & 3{,}582 & 928 & 2{,}654 \\
    HR & COHFACE & 964 & 117 & 847 \\
    HR & MMPD & 3{,}300 & 580 & 2{,}720 \\
    RR & COHFACE & 320 & 107 & 213 \\
    RR & SUMS & 175 & 23 & 152 \\
    SpO$_2$ & PURE & 378 & 1 & 377 \\
    SpO$_2$ & VitalVideo & 3{,}582 & 80 & 3{,}502 \\
    SpO$_2$ & SUMS & 527 & 44 & 483 \\
    \bottomrule
  \end{tabular}
  \end{fptab}
\end{table}

We recompute every label from the raw contact signal.
Windows do not overlap and are cut by the real frame times.
HR is the spectral peak of the blood-volume pulse between 0.7 and 3.5\,Hz, with a check for harmonics.
RR is the spectral peak of the respiration belt between 0.1 and 0.7\,Hz.
Both peaks are read on a 1/60\,Hz grid, which equals 1\bpm or 1\brpm.
SpO$_2$ is the mean oximeter reading after we remove invalid values, values below 70\% and sudden jumps.

A window is kept only if its contact signal reaches a signal-quality index of 0.5.
An HR window must also agree within 5\bpm with the device rate and the beat-to-beat rate.
Quality control removes 2{,}007 of 13{,}454 candidate windows (\tabref{tab:qc}).
It keeps 79\% of the HR windows, 74\% of the RR windows and 97\% of the SpO$_2$ windows.
The kept HR labels lie between 43 and 150\bpm.
This is below 3\,Hz, the highest rate that the 6\,fps input can represent.

\subsection{Test subjects}
\label{sec:suppl:bench:subjects}

Skin type is the only demographic field that the physiological test sets provide (\tabref{tab:demographics}).
Of the 1{,}022 subjects with a recorded skin type, 141 have types IV to VI.
VitalVideo alone contributes 887 subjects.
The emotion, gaze, eye-state and state test sets have no subject metadata.

\begin{table*}[t]
  \caption{\textbf{Lite split against the released pool.} Each column pair scores the same predictions on the lite items and on all pool items. \emph{Re-draw band}: half-width of the central 95\% of 300 lite redraws, averaged over six VLMs. ``='': the whole test set is in the lite split. $^{*}$Lite value outside the band.}
  \label{tab:pool}
  \centering
  \scriptsize
  \setlength{\tabcolsep}{3pt}
  \begin{fptab}[w]
  \begin{tabular}{@{}l rrr rr rr rr rr rr@{}}
    \toprule
    & \multicolumn{2}{c}{Items} & Re-draw & \multicolumn{2}{c}{Qwen3.5-27B} & \multicolumn{2}{c}{InternVL3.5-38B} & \multicolumn{2}{c}{MiniCPM-V-4.7} & \multicolumn{2}{c}{LLaVA-OV-2-8B} & \multicolumn{2}{c}{\method} \\
    \cmidrule(lr){2-3}\cmidrule(lr){5-6}\cmidrule(lr){7-8}\cmidrule(lr){9-10}\cmidrule(lr){11-12}\cmidrule(lr){13-14}
    Test set & pool & lite & band & pool & lite & pool & lite & pool & lite & pool & lite & pool & lite \\
    \midrule
    \multicolumn{14}{@{}l}{\emph{Emotion UAR}} \\
    DFEW & 2{,}341 & 400 & $\pm$0.034 & 0.486 & 0.464 & 0.437 & 0.411 & 0.490 & 0.459 & 0.477 & 0.473 & 0.583 & 0.581 \\
    MAFW & 1{,}839 & 400 & $\pm$0.031 & 0.341 & 0.334 & 0.332 & 0.326 & 0.350 & 0.345 & 0.327 & 0.335 & 0.358 & 0.359 \\
    CREMA-D (visual) & 1{,}376 & 400 & $\pm$0.024 & 0.488 & 0.478 & 0.438 & 0.420 & 0.423 & 0.399 & 0.358 & 0.346 & 0.627 & 0.600 \\
    CREMA-D (acted) & 1{,}463 & 398 & $\pm$0.021 & 0.455 & 0.458 & 0.409 & 0.407 & 0.388 & 0.394 & 0.336 & 0.333 & 0.622 & 0.639 \\
    RAVDESS & 240 & 240 & = & 0.531 & = & 0.488 & = & 0.484 & = & 0.410 & = & 0.637 & = \\
    \quad mean &  &  &  & 0.460 & 0.453 & 0.421 & 0.411 & 0.427 & 0.416 & 0.382 & 0.380 & 0.565 & 0.563 \\
    \addlinespace[2pt]
    \multicolumn{14}{@{}l}{\emph{Eye state BA}} \\
    CEW & 2{,}423 & 400 & $\pm$0.019 & 0.977 & 0.973 & 0.939 & 0.921 & 0.972 & 0.960 & 0.950 & 0.947 & 0.957 & 0.968 \\
    RT-BENE & 15{,}754 & 389 & $\pm$0.024 & 0.895 & 0.909 & 0.805 & 0.800 & 0.856 & 0.865 & 0.883 & 0.881 & 0.907 & 0.925 \\
    ZJU-Eyeblink & 1{,}640 & 400 & $\pm$0.021 & 0.556 & 0.548 & 0.634 & 0.607$^{*}$ & 0.514 & 0.517 & 0.544 & 0.590$^{*}$ & 0.869 & 0.857 \\
    \quad mean &  &  &  & 0.809 & 0.810 & 0.793 & 0.776 & 0.780 & 0.781 & 0.792 & 0.806 & 0.911 & 0.916 \\
    \addlinespace[2pt]
    \multicolumn{14}{@{}l}{\emph{Gaze recall}} \\
    Gaze360 & 16{,}031 & 400 & $\pm$0.026 & 0.275 & 0.279 & 0.198 & 0.217 & 0.248 & 0.262 & 0.226 & 0.216 & 0.447 & 0.444 \\
    MPIIFaceGaze & 44{,}996 & 400 & $\pm$0.023 & 0.251 & 0.247 & 0.197 & 0.200 & 0.207 & 0.217 & 0.168 & 0.170 & 0.275 & 0.283 \\
    ColumbiaGaze & 5{,}880 & 400 & $\pm$0.025 & 0.188 & 0.220 & 0.132 & 0.136 & 0.164 & 0.170 & 0.135 & 0.133 & 0.166 & 0.151 \\
    RT-GENE & 15{,}000 & 400 & $\pm$0.025 & 0.203 & 0.187$^{*}$ & 0.169 & 0.204 & 0.189 & 0.194 & 0.184 & 0.188 & 0.206 & 0.281 \\
    \quad mean &  &  &  & 0.229 & 0.233 & 0.174 & 0.189 & 0.202 & 0.211 & 0.178 & 0.177 & 0.273 & 0.290 \\
    \addlinespace[2pt]
    \multicolumn{14}{@{}l}{\emph{HR MAE (bpm)}} \\
    UBFC-rPPG & 181 & 181 & = & 29.32 & = & 28.86 & = & 26.50 & = & 37.15 & = & 1.88 & = \\
    PURE & 318 & 318 & = & 15.65 & = & 16.34 & = & 16.32 & = & 16.29 & = & 2.45 & = \\
    MMPD & 2{,}720 & 400 & $\pm$1.03 & 16.21 & 16.36 & 16.42 & 16.09 & 15.03 & 15.00 & 21.05 & 20.89 & 9.80 & 10.02 \\
    COHFACE & 847 & 400 & $\pm$0.30 & 10.34 & 10.25 & 10.76 & 10.50 & 10.45 & 10.36 & 12.11 & 11.82$^{*}$ & 8.18 & 7.70 \\
    VitalVideo & 2{,}654 & 400 & $\pm$0.72 & 10.64 & 10.69 & 11.01 & 10.82 & 10.23 & 10.17 & 13.81 & 14.30 & 2.74 & 2.27 \\
    \quad mean &  &  &  & 16.43 & 16.45 & 16.68 & 16.52 & 15.71 & 15.67 & 20.08 & 20.09 & 5.01 & 4.86 \\
    \addlinespace[2pt]
    \multicolumn{14}{@{}l}{\emph{RR MAE (br/min)}} \\
    COHFACE & 213 & 213 & = & 3.16 & = & 4.23 & = & 3.57 & = & 6.36 & = & 1.34 & = \\
    SUMS & 152 & 152 & = & 10.12 & = & 7.09 & = & 6.84 & = & 13.76 & = & 0.77 & = \\
    \quad mean &  &  &  & 6.64 & 6.64 & 5.66 & 5.66 & 5.20 & 5.20 & 10.06 & 10.06 & 1.06 & 1.06 \\
    \addlinespace[2pt]
    \multicolumn{14}{@{}l}{\emph{SpO$_2$ MAE (\%)}} \\
    PURE & 377 & 377 & = & 1.38 & = & 2.19 & = & 1.41 & = & 1.37 & = & 1.43 & = \\
    VitalVideo & 3{,}502 & 400 & $\pm$0.12 & 1.26 & 1.31 & 2.14 & 2.08 & 1.32 & 1.34 & 1.27 & 1.31 & 1.51 & 1.57 \\
    SUMS & 483 & 400 & $\pm$0.08 & 3.90 & 3.86 & 2.50 & 2.52 & 3.72 & 3.69 & 3.92 & 3.87 & 2.17 & 2.13 \\
    \quad mean &  &  &  & 2.18 & 2.18 & 2.28 & 2.26 & 2.15 & 2.15 & 2.19 & 2.19 & 1.70 & 1.71 \\
    \bottomrule
  \end{tabular}
  \end{fptab}
\end{table*}

\subsection{Audits}
\label{sec:suppl:bench:audits}

We audited the physiological index before running any model.
We removed 11{,}471 of its 26{,}458 rows because of identity, duplication or label errors.
One example is a person filed under two IDs on different recording days.
Another is a sentinel value written by a device.

\begin{wraptable}{r}{190pt}
  \caption{\textbf{Skin types of the subjects in the physiological test sets.}}
  \label{tab:demographics}
  \centering
  \scriptsize
  \setlength{\tabcolsep}{4pt}
  \begin{fptab}[n]
  \begin{tabular}{@{}l rrrrrr r@{}}
    \toprule
    & \multicolumn{6}{c}{Fitzpatrick skin type} & \\
    \cmidrule(lr){2-7}
    Test set & I & II & III & IV & V & VI & subjects \\
    \midrule
    UBFC-rPPG & 0 & 36 & 3 & 2 & 1 & 0 & 42 \\
    PURE & 0 & 7 & 3 & 0 & 0 & 0 & 10 \\
    COHFACE & 0 & 14 & 18 & 7 & 1 & 0 & 40 \\
    MMPD & 0 & 0 & 17 & 4 & 6 & 6 & 33 \\
    VitalVideo & 13 & 629 & 131 & 48 & 39 & 27 & 887 \\
    SUMS & 0 & 0 & 10 & 0 & 0 & 0 & 10 \\
    \midrule
    total & 13 & 686 & 182 & 61 & 47 & 33 & 1{,}022 \\
    \bottomrule
  \end{tabular}
  \end{fptab}
\end{wraptable}

The official test folds of DFEW and MAFW contain 18 and 9 clips with a near-duplicate in the training fold.
We keep the official split.
The training set of \method leaves out the 38 training clips involved.

\secref{sec:bench:data} pairs each distracted DAiSEE clip with an engaged clip of the same subject.
The median run labels both clips identically in 70\% of these 88 pairs.
Only 6 of 45 runs get both clips right more often than independent guesses at their answer rates would, by at most 3.6 points.

\subsection{Lite split and released pool}
\label{sec:suppl:bench:pool}

The lite split takes at most 400 items from each test set of the full pool.
It balances these items across classes.
It also takes subjects in turn, so that no subject dominates a test set.
Each lite item sends the same request as its pool item, so one set of predictions can be scored on both.

We test whether the lite split represents the pool.

\paragraph{Lite against pool.}
We scored the same predictions of four general VLMs and \method on the lite split and on all 120{,}430 items of the pool (\tabref{tab:pool}).
Their task means differ by at most 0.017 on the classification metrics and 0.16\bpm on HR.
Two models swap places within a task only when their pool means are within 0.02 of each other.
\method, which is not among the models that set the re-draw bands, differs most on RT-GENE gaze (0.206 on the pool against 0.281 on the lite split).

\paragraph{Lite against other draws.}
We redrew the lite split 300 times with the same rule and scored six VLMs on each draw: Qwen3.5-27B, InternVL3.5-38B, MiniCPM-V-4.7, LLaVA-OV-2-8B, VideoChat-Flash-7B, run only for this check, and Seed-2.1-Pro.
The released split lies within the central 95\% of the redraws for 91 of the 96 test-set scores.
The five scores outside these intervals are close to the 4.8 expected at 95\% coverage.

\section{Evaluation protocol}
\label{sec:suppl:protocol}

\subsection{Models}
\label{sec:suppl:protocol:models}

\tabref{tab:models} lists the 31 general VLMs.
We run the 26 open-weight models locally with vLLM and the five proprietary models through their APIs.
Each model answers every item once, with the sampling settings recommended on its model card and with thinking off wherever the model allows it.
Fourteen models are also run with thinking on and three always think, which gives 45 runs per tier.
The diagnostic analyses of \secref{sec:analysis} use open-weight models only.

\subsection{Prompts}
\label{sec:suppl:protocol:prompts}

Every request uses the same system prompt.
Physiological and state questions precede each frame with its time in seconds.
Emotion, gaze and eye-state frames carry no timestamps.
Each signal question specifies one JSON field and lists excluded outputs.
The state questions come in three phrasings.
Two request one or two sentences of visible evidence before JSON, with opposite option orders.
The third asks for the JSON alone.
\figref{fig:prompts} gives the templates.

\subsection{Parsing and unusable answers}
\label{sec:suppl:protocol:parsing}

We first parse each answer strictly as JSON.
An answer that fails goes to a text-only judge, gpt-oss-20b~\cite{openai2025gptoss} at temperature 0.
The judge sees only the answer text and either the offered options or the name and plausible range of the number.
It replies with one option or number, or with NONE.
Answers it cannot map count as wrong for categories and take the constant predictor's value for numbers.
The judge maps at most 37 answers per signal-tier run (0.5\%).

Unusable answers are rare.
The median run has none on the state tier and 0.03\% on the signal tier, and \method has none.
Four runs are exceptions.
Qwen3.5-2B runs out of output tokens before its JSON on 14.9\% of the signal items and 24.0\% of the state items, which explains its state scores below chance.
InternVL3-78B leaves 6.3\% of the signal items unusable.
Gemini-3.8-Flash and Gemini-4-Argon leave 27.3\% and 14.7\% of the DMD items unusable.
All other runs lose at most 3.2\% of their signal items, 1.8\% of their DMD items and 5.7\% of their other state items.
The providers' content filters blocked 10 of 39{,}340 signal requests, and no returned answer is a refusal.

\subsection{Statistics}
\label{sec:suppl:protocol:stats}

Intervals are 95\% bootstraps over 1{,}000 draws.
For physiology and states, a draw resamples whole subjects.
For other tasks it resamples items, grouping recordings of the same emotion performance.
A category's interval resamples subjects within each of its datasets.
One draw scores all three phrasings of a state item.
A run is above chance when its interval's lower bound exceeds chance.

Pearson $r$ is computed within each test set.
We then average it over the test sets on which a run's answers vary.
When a run gives the same answer for a whole test set, $r$ is undefined and \tabref{tab:main} marks the cell with ``c''.
The constant predictor uses the training-split median for numeric tasks (HR 81.9\bpm, RR 20.0\brpm, SpO$_2$ 97.0\%) and the mean direction for gaze angles.

\section{Results of all VLMs}
\label{sec:suppl:full}

\subsection{All runs with intervals}
\label{sec:suppl:full:runs}
\begin{table*}[t]
  \caption{\textbf{Signal perception with thinking off $\to$ on} for the 14 models that offer both modes. Metrics as in \tabref{tab:main}. Thinking on uses the sampling settings that each model card recommends for it, plus the official reasoning prompt for InternVL3.5. \textbf{Bold}: change beyond the combined half-widths of the two 95\% intervals. c: constant answers.}
  \label{tab:thinking}
  \centering
  \scriptsize
  \setlength{\tabcolsep}{3pt}
  \begin{fptab}[w]
  \begin{tabular}{@{}l ccc cccccc@{}}
    \toprule
    & \multicolumn{3}{c}{Facial cues} & \multicolumn{2}{c}{HR} & \multicolumn{2}{c}{RR} & \multicolumn{2}{c}{SpO$_2$} \\
    \cmidrule(lr){2-4}\cmidrule(lr){5-6}\cmidrule(lr){7-8}\cmidrule(l){9-10}
    Model & Emotion$\uparrow$ & Eye$\uparrow$ & Gaze$\uparrow$ & MAE$\downarrow$ & $r\uparrow$ & MAE$\downarrow$ & $r\uparrow$ & MAE$\downarrow$ & $r\uparrow$ \\
    \midrule
    Qwen3.5-9B & 0.402$\to$0.425 & 0.802$\to$\textbf{0.740} & 0.209$\to$0.193 & 16.1$\to$16.1 & +.01$\to$+.05 & 6.1$\to$6.2 & +.07$\to$+.05 & 2.30$\to$2.23 & +.00$\to$+.01 \\
    Qwen3.5-27B & 0.453$\to$0.448 & 0.810$\to$0.798 & 0.233$\to$0.246 & 16.5$\to$15.9 & +.08$\to$+.08 & 6.6$\to$6.6 & +.10$\to$-.01 & 2.18$\to$2.15 & -.02$\to$-.02 \\
    Qwen3.5-122B-A10B & 0.447$\to$0.430 & 0.827$\to$\textbf{0.797} & 0.214$\to$0.206 & 16.3$\to$16.1 & +.07$\to$+.04 & 6.8$\to$6.7 & +.03$\to$-.07 & 2.10$\to$2.12 & +.05$\to$+.03 \\
    Qwen3.5-397B-A17B & 0.464$\to$0.478 & 0.831$\to$0.824 & 0.230$\to$0.240 & 15.7$\to$15.6 & +.10$\to$+.10 & 6.0$\to$6.4 & +.05$\to$+.01 & 1.97$\to$2.16 & +.11$\to$+.02 \\
    Qwen3.6-27B & 0.452$\to$0.447 & 0.829$\to$0.812 & 0.236$\to$0.221 & 17.2$\to$16.8 & +.03$\to$+.03 & 6.0$\to$6.7 & +.02$\to$+.01 & 2.12$\to$2.09 & +.04$\to$-.03 \\
    Qwen3.6-35B-A3B & 0.413$\to$0.428 & 0.794$\to$0.774 & 0.197$\to$\textbf{0.245} & 18.5$\to$17.4 & +.04$\to$-.03 & 5.8$\to$7.3 & +.08$\to$-.03 & 2.16$\to$2.09 & +.02$\to$+.00 \\
    Qwen3.8-27B & 0.437$\to$0.443 & 0.817$\to$0.808 & 0.223$\to$0.220 & 15.9$\to$16.5 & +.05$\to$+.07 & 5.6$\to$6.1 & +.13$\to$+.01 & 2.04$\to$2.16 & +.11$\to$-.00 \\
    InternVL3.5-8B & 0.379$\to$\textbf{0.352} & 0.791$\to$0.791 & 0.156$\to$\textbf{0.188} & 17.8$\to$16.3 & +.03$\to$+.00 & 6.9$\to$7.0 & +.08$\to$+.00 & 2.48$\to$2.24 & +.01$\to$-.03 \\
    InternVL3.5-14B & 0.434$\to$0.424 & 0.754$\to$0.772 & 0.186$\to$0.191 & 17.8$\to$15.8 & +.01$\to$+.01 & 7.8$\to$\textbf{6.3} & -.02$\to$-.01 & 2.43$\to$\textbf{2.02} & +.04$\to$+.03 \\
    InternVL3.5-30B-A3B & 0.421$\to$\textbf{0.389} & 0.784$\to$0.795 & 0.169$\to$0.174 & 17.6$\to$15.9 & -.04$\to$+.03 & 6.7$\to$5.9 & +.00$\to$-.04 & 2.43$\to$2.12 & -.02$\to$-.01 \\
    InternVL3.5-38B & 0.411$\to$0.418 & 0.776$\to$\textbf{0.814} & 0.189$\to$0.194 & 16.5$\to$16.9 & +.05$\to$+.05 & 5.7$\to$6.1 & -.06$\to$-.00 & 2.26$\to$2.19 & +.01$\to$-.01 \\
    InternVL3.5-241B-A28B & 0.429$\to$0.429 & 0.856$\to$0.861 & 0.209$\to$0.206 & 16.5$\to$16.2 & +.03$\to$+.01 & 5.9$\to$6.4 & -.08$\to$-.04 & 2.07$\to$2.13 & +.08$\to$+.06 \\
    MiniCPM-V-4.7-35B-A3B & 0.416$\to$0.399 & 0.781$\to$0.776 & 0.211$\to$0.225 & 15.7$\to$15.7 & +.11$\to$+.09 & 5.2$\to$5.9 & +.15$\to$+.05 & 2.15$\to$2.13 & -.01$\to$-.06 \\
    DeepSeek-V4.1-Flash & 0.418$\to$0.438 & 0.798$\to$0.821 & 0.217$\to$\textbf{0.190} & 16.1$\to$15.9 & +.00$\to$+.06 & 6.5$\to$6.2 & +.03$\to$+.00 & 2.07$\to$2.16 & +.06$\to$+.05 \\
    \bottomrule
  \end{tabular}
  \end{fptab}
\end{table*}

\tabref{tab:percfull} gives the signal-perception scores of all 31 VLMs with 95\% intervals.
\tabref{tab:statefull} gives the state scores of all 45 runs for each dataset and each category.
A score is underlined when its whole interval lies above chance, and these marks give the counts in \secref{sec:eval:state}.
\tabref{tab:thinking} compares the 14 models that we run with thinking both off and on.

\subsection{Prompt controls}
\label{sec:suppl:full:prompts}

\begin{table*}[t]
  \caption{\textbf{Recent exercise with the heart rate given as text (MMPD).} Balanced accuracy over three phrasings, chance 0.500. The text gives the heart rate of each 10\,s segment, read by POS, by the frozen pathway of \method\ or by the sensor. Paired changes with 95\% subject-bootstrap intervals.}
  \label{tab:exp-a}
  \centering
  \scriptsize
  \setlength{\tabcolsep}{6pt}
  \begin{fptab}[w]
  \begin{tabular}{@{}l r r r r r r r@{}}
    \toprule
    & & \multicolumn{3}{c}{video + HR text from} & & \multicolumn{2}{c}{paired change} \\
    \cmidrule(lr){3-5}\cmidrule(lr){7-8}
    Model & video & POS & pathway & sensor & sensor text only & sensor text added & frames removed \\
    \midrule
    Qwen3-VL-2B & 0.525 & 0.478 & 0.489 & 0.471 & 0.505 & $-0.054$ [$-0.087$, $-0.020$] & $+0.034$ [$+0.007$, $+0.062$] \\
    Qwen3.8-27B & 0.514 & 0.541 & 0.561 & 0.683 & 0.716 & $+0.169$ [$+0.121$, $+0.211$] & $+0.033$ [$-0.001$, $+0.071$] \\
    Qwen3.5-397B & 0.521 & -- & -- & 0.636 & 0.723 & $+0.115$ [$+0.076$, $+0.151$] & $+0.087$ [$+0.055$, $+0.122$] \\
    InternVL3-78B & 0.527 & -- & -- & 0.715 & 0.712 & $+0.188$ [$+0.131$, $+0.239$] & $-0.003$ [$-0.028$, $+0.026$] \\
    \bottomrule
  \end{tabular}
  \end{fptab}
\end{table*}

\begin{table*}[t]
  \caption{\textbf{State recognition with / without the frames.} Balanced accuracy over three phrasings, chance 0.500 (drowsiness 0.333). \textbf{Bold}: the paired gain from the frames has a 95\% subject-bootstrap interval above zero. --: fewer than 90\% usable answers in either condition.}
  \label{tab:textonly}
  \centering
  \scriptsize
  \setlength{\tabcolsep}{5pt}
  \begin{fptab}[w]
  \begin{tabular}{@{}l cccccc@{}}
    \toprule
    Model & DMD & DAiSEE & DAiSEE bal. & UTA-RLDD & DROZY & MMPD \\
    \midrule
    Seed-2.1-Pro & \textbf{0.684 / 0.519} & \textbf{0.622 / 0.471} & 0.540 / 0.491 & \textbf{0.409 / 0.330} & \textbf{0.431 / 0.309} & 0.517 / 0.505 \\
    InternVL3-78B & \textbf{0.615 / 0.489} & \textbf{0.628 / 0.468} & \textbf{0.525 / 0.460} & -- & 0.427 / 0.332 & \textbf{0.527 / 0.473} \\
    Qwen3.8-27B & \textbf{0.609 / 0.503} & \textbf{0.600 / 0.492} & \textbf{0.528 / 0.483} & 0.390 / 0.342 & 0.358 / 0.365 & 0.514 / 0.504 \\
    Qwen3-VL-2B & \textbf{0.576 / 0.497} & 0.560 / 0.516 & 0.491 / 0.521 & 0.407 / 0.385 & 0.373 / 0.400 & \textbf{0.525 / 0.499} \\
    \bottomrule
  \end{tabular}
  \end{fptab}
\end{table*}

\begin{table}[t]
  \caption{\textbf{Rewording the physiological questions.} Mean subject-macro MAE over test sets (mean $r$). \emph{plain}: no requirements list, everyday words. \emph{mechanism hint}: adds how heartbeat and breathing show in a video.}
  \label{tab:rephrase}
  \centering
  \scriptsize
  \setlength{\tabcolsep}{3pt}
  \begin{fptab}[n]
  \begin{tabular}{@{}l l rrr@{}}
    \toprule
    Model & question & HR & RR & SpO$_2$ \\
    \midrule
    Qwen3-VL-2B & main & 20.00 ($-0.03$) & 6.73 ($+0.02$) & 2.36 ($-0.03$) \\
     & plain & 17.12 ($+0.04$) & 6.54 ($-0.05$) & 2.29 ($+0.02$) \\
     & mechanism hint & 18.52 ($-0.04$) & 6.43 ($-0.02$) & 2.22 ($+0.05$) \\
    \addlinespace[2pt]
    Qwen3.8-27B & main & 15.92 ($+0.05$) & 5.58 ($+0.13$) & 2.04 ($+0.11$) \\
     & plain & 15.73 ($+0.04$) & 5.61 ($+0.01$) & 2.13 ($+0.03$) \\
     & mechanism hint & 15.81 ($+0.09$) & 5.59 ($+0.03$) & 1.98 ($+0.03$) \\
    \addlinespace[2pt]
    InternVL3-78B & main & 18.39 ($+0.02$) & 6.58 ($+0.05$) & 2.39 ($-0.01$) \\
     & plain & 21.85 ($+0.00$) & 7.94 ($+0.02$) & 4.31 ($-0.03$) \\
     & mechanism hint & 20.27 ($+0.00$) & 7.20 ($+0.09$) & 2.22 ($+0.01$) \\
    \bottomrule
  \end{tabular}
  \end{fptab}
\end{table}

\paragraph{Rewording.}
We ask Qwen3-VL-2B, Qwen3.8-27B and InternVL3-78B two more versions of each physiological question (\tabref{tab:rephrase}).
The plain version drops the requirements list and asks in everyday words.
The mechanism hint adds that each heartbeat slightly changes skin color and that breathing moves the head and shoulders.
Neither version makes the answers follow the sensor.
Across the 30 model and test-set cells, no version gives $|r|$ above 0.33.

\begin{table}[t]
  \caption{\textbf{Heart rate with $K$ labeled examples in the prompt} (Qwen3.8-27B). MAE in \bpm\ ($r$, standard deviation of the answers). All runs use 32 frames per window, so $K=0$ is the matched reference.}
  \label{tab:fewshot}
  \centering
  \scriptsize
  \setlength{\tabcolsep}{1.5pt}
  \begin{fptab}[n]
  \begin{tabular}{@{}l rrr r@{}}
    \toprule
    Test set & $K=0$ & $K=2$ & $K=4$ & const. \\
    \midrule
    UBFC-rPPG & 28.19 ($-0.07$, 2.9) & 21.19 ($+0.03$, 3.7) & 20.32 ($+0.15$, 7.2) & 19.72 \\
    PURE & 16.21 ($+0.18$, 3.0) & 20.14 ($+0.07$, 4.5) & 21.18 ($+0.23$, 6.3) & 22.37 \\
    VitalVideo & 10.23 ($+0.21$, 2.8) & 11.61 ($+0.04$, 5.1) & 11.69 ($+0.16$, 7.2) & 12.50 \\
    COHFACE & 10.14 ($+0.10$, 2.8) & 12.74 ($+0.04$, 4.4) & 15.48 ($-0.14$, 7.8) & 14.02 \\
    MMPD & 15.56 ($-0.03$, 3.3) & 12.84 ($+0.08$, 2.8) & 14.38 ($-0.13$, 6.8) & 12.56 \\
    \bottomrule
  \end{tabular}
  \end{fptab}
\end{table}

\paragraph{Labeled examples.}
Qwen3.8-27B sees $K=0$, 2 or 4 labeled training windows before each heart-rate question (\tabref{tab:fewshot}).
All runs use 32 frames per window; $K=0$ is the matched reference.
Examples raise the answer standard deviation from 3.0\bpm to 7.0\bpm, against about 16\bpm for the sensor.
Correlation with the sensor remains weak: mean $r$ is 0.08, 0.05 and 0.05 for $K=0$, 2 and 4.

\paragraph{Heart rate as text.}
Given the sensor heart rate as text, InternVL3-78B, Qwen3.8-27B and Qwen3.5-397B gain 0.115 to 0.188 in balanced accuracy on recent exercise, and every paired interval lies above zero (\tabref{tab:exp-a}).
The same text without frames scores as high or higher.
Qwen3-VL-2B, the base of \method, does not use the text.
It answers ``before exercise'' to nearly every window once any text is added, and falls from 0.525 to 0.471.
HR from POS or the frozen pathway helps Qwen3.8-27B less than sensor HR (0.541 and 0.561 vs.\ 0.683).

\paragraph{State questions without frames.}
We also ask four VLMs the state questions with no frames (\tabref{tab:textonly}).
Without frames, every model stays near chance on every dataset.
With frames, all four gain on DMD.
On DAiSEE the gain shrinks on the identity-balanced split.
On drowsiness, only Seed-2.1-Pro gains on both datasets.


\section{Following the pulse through the model}
\label{sec:suppl:probe}
\secref{sec:analysis} finds that the VLMs answer as though the pulse and the breath were not in the video.
This section follows both signals from the frames the evaluation sends, through the layers of five VLM encoders and five rPPG specialists, to the answers.
Unless stated otherwise, every analysis uses the 499 heart-rate clips of UBFC-rPPG~\cite{bobbia2019unsupervised} (181) and PURE~\cite{stricker2014noncontact} (318) in the lite split, from 52 subjects, with the frames of the main setting: 60 lossless $224\!\times\!224$ face frames at about 6\,fps over a 10\,s window.

\subsection{Probe setup and statistics}
\label{sec:suppl:probe:setup}


\begin{wraptable}{r}{238pt}
  \caption{\textbf{Probed models.} Training set of each specialist in brackets; none includes UBFC-rPPG or PURE.
  Used in: M pulse maps and decoder, I injection, P frame perturbations, B breath read-outs.
  For Molmo2-8B the outputs of blocks 19 and 25 are concatenated, pooled $2\!\times\!2$ and projected, as in the model.}
  \label{tab:supp-models}
  \centering
  \scriptsize
  \setlength{\tabcolsep}{3pt}
  \renewcommand{\arraystretch}{1.08}
  \begin{fptab}[n]
  \begin{tabular}{@{}p{1.75cm}p{2.75cm}p{2.15cm}l@{}}
    \toprule
    Model & Visual encoder / architecture & Probe points & Used in \\
    \midrule
    InternVL3-8B & InternViT-300M, 24 blocks, patch 14 & embedding, 10 blocks, projector & M I P B \\
    InternVL3.5-38B & InternViT-6B, 45 blocks, patch 14 & as above & M P B \\
    Qwen3-VL-8B & Qwen ViT, 27 blocks, patch 16, 2D RoPE & as above & M I P B \\
    LLaVA-OV-2-8B & OneVision encoder, 24 blocks, patch 14 & as above & M P B \\
    Molmo2-8B & SigLIP so400m, patch 14, $378^2$ & as above & M B \\
    MiniCPM-V-4.7 & SigLIP2 so400m, 27 blocks, patch 14 & answers only & P \\
    \midrule
    FactorizePhys (iBVP) & 3D conv., factorized attention; frame difference & 12 conv. layers & M \\
    PhysNet (BP4D) & 3D conv. encoder--decoder; difference-normalized input & 9 blocks, 2 upsampling & M \\
    EfficientPhys (BP4D) & 2D conv., temporal shift; frame difference & 7 points & M \\
    PhysFormer (VIPL-HR) & conv. stem, temporal-difference transformer & 8 points & M \\
    RhythmFormer (VIPL-HR) & frame-difference fusion stem, temporal transformer & 5 points & M \\
    \bottomrule
  \end{tabular}
  \end{fptab}
\end{wraptable}

\paragraph{Models.}
\tabref{tab:supp-models} lists the probed models and the analyses that use each of them.
For each VLM, we load only the vision tower and the projector and run them in float32.
Frames are resized as in the evaluation, by each model's official processor.
The five specialists are FactorizePhys~\cite{joshi2024factorizephys}, PhysNet~\cite{yu2019remote}, EfficientPhys~\cite{liu2023efficientphys}, PhysFormer~\cite{yu2022physformer} and RhythmFormer~\cite{zou2025rhythmformer}.
As in the evaluation, the 60 frames are interpolated to 30\,Hz and resized to 72 or 128 pixels.

\paragraph{Pulse statistics.}
Every statistic treats a layer's tokens as time series over the 60 frames.
The local peak of a spectrum at a frequency is its power there over the mean power 0.3--0.5\,Hz away.
A pulse map divides the local peak at a clip's true HR by the local peak at the same frequency in frequency-matched controls, which are clips of the same dataset whose HR differs by at least 36\bpm.
We average the ratio geometrically over clips, so 1 means no pulse.
On the raw pixels, shuffling HR across clips leaves the face value at $0.98\pm0.09$, so the statistic sits at 1 when there is no pulse.
The pulse peak in the layer-wise curves uses one control clip of another HR instead.

\begin{table*}[t]
  \caption{\textbf{What each physiological signal requires, and what \bench supplies.} HRV and blood pressure are left out because HRV needs at least 30\,fps over 300\,s~\cite{taskforce1996heart,liu2020multi} and camera blood pressure has been shown only at 420\,fps~\cite{jeong2016introducing}.}
  \label{tab:requirements}
  \centering
  \footnotesize
  \setlength{\tabcolsep}{4pt}
  \renewcommand{\arraystretch}{1.15}
  \begin{fptab}[w]
  \begin{tabular}{@{}l
      >{\raggedright\arraybackslash}p{1.95cm}
      >{\raggedright\arraybackslash}p{2.40cm}
      >{\raggedright\arraybackslash}p{2.80cm}
      >{\raggedright\arraybackslash}p{1.80cm}
      >{\raggedright\arraybackslash}p{2.25cm}
      >{\raggedright\arraybackslash}p{2.40cm}@{}}
    \toprule
    Signal & Band / window & Color, wavelength & Spatial requirement & Frame rate & Compression & Body motion \\
    \midrule
    HR &
      0.7--3\,Hz; 10\,s window~\cite{liu2023rppg} &
      green strongest, 500--600\,nm~\cite{wang2017algorithmic,mcduff2023camera}; pulse $<1$ grey level~\cite{verkruysse2008remote} &
      many skin pixels averaged \emph{before} requantization; $8{\times}8$--$36{\times}36$ suffices~\cite{rapczynski2019effects,narayanswamy2024bigsmall} &
      ${\geq}6$\,fps (Nyquist); 20--30\,fps advised~\cite{rapczynski2019effects} &
      high: CRF\,6 $\to$ 2.17\bpm, CRF\,30 $\to$ 7.01\bpm~\cite{mcduff2017impact} &
      moderate: SNR 10.51\,dB still $\to$ $-3.58$\,dB stepping~\cite{wang2017algorithmic} \\
    RR &
      0.1--0.5\,Hz; 30--90\,s window~\cite{charlton2018breathing} &
      not color-borne; monochrome suffices~\cite{wang2022algorithmic,mcduff2023camera} &
      sub-pixel torso motion (0.5--6\,mm); chest, not skin color~\cite{wang2022algorithmic,mcduff2023camera} &
      ${\geq}2$\,Hz~\cite{boccignone2026remote}; 15\,fps ample~\cite{wang2022algorithmic} &
      low: motion survives compression better than color~\cite{mcduff2023camera,nowara2021systematic} &
      high: non-respiratory motion is inseparable in principle~\cite{wang2022algorithmic} \\
    SpO$_2$ &
      no band; ratio of AC to DC, 10\,s window~\cite{verkruysse2017calibration} &
      ${\geq}2$ wavelengths (660/940\,nm); RGB is 400--700\,nm broadband~\cite{vangastel2016new,moon2026rgb} &
      one large fixed region; splitting into sub-regions degrades the ratio~\cite{vangastel2016new} &
      15\,fps suffices~\cite{verkruysse2017calibration,vangastel2016new} &
      very high: de-trending and normalization remove the DC term~\cite{moon2026rgb} &
      extreme: MAE 2.51 $\to$ 24.2\,pts under head motion~\cite{vangastel2016new} \\
    \midrule
    \multicolumn{7}{@{}l}{\emph{What \bench gives the VLM}} \\
    HR, SpO$_2$ &
      10\,s window &
      raw RGB &
      $1.5\times$ face box, $224^2$, lossless PNG &
      6\,fps $\times$ 60 frames &
      lossless frames &
      as in the source video \\
    RR &
      30\,s window &
      raw RGB &
      head, shoulders, upper chest; long side 448 &
      2\,fps $\times$ 60 frames &
      lossless frames &
      as in the source video \\
    \bottomrule
  \end{tabular}
  \end{fptab}
\end{table*}

\begin{figure*}[t]
  \centering
  \includegraphics[width=\linewidth]{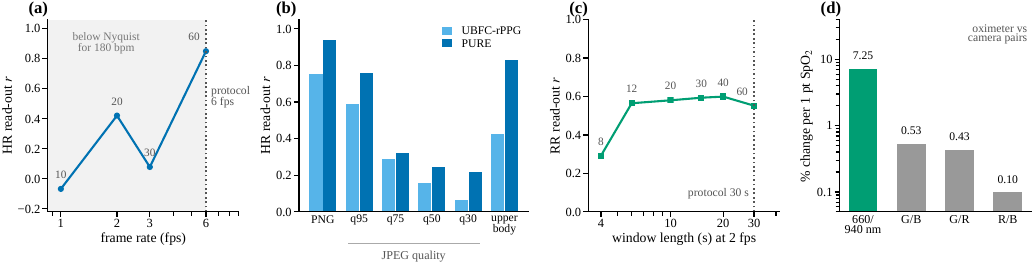}
  \caption{\textbf{What each signal needs, measured on the benchmark frames.} (a)~Heart rate when keeping every $k$-th of the 60 face frames. (b)~The same frames as JPEG, and in the upper-body framing (499 clips). (c)~Respiration against window length (280 clips). (d)~SpO$_2$ ratio-of-ratios change per percentage point, from extinction coefficients.}
  \label{fig:supp-input}
\end{figure*}

\begin{figure*}[t]
  \centering
  \includegraphics[width=\linewidth]{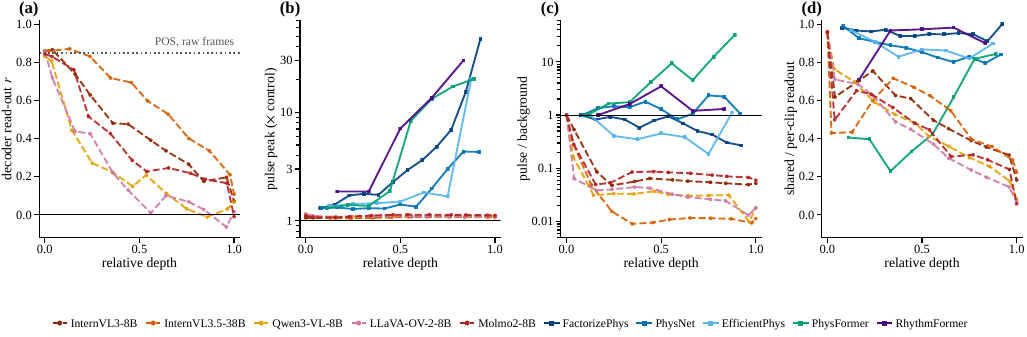}
  \caption{\textbf{Four probe statistics against depth.} (a)~Decoder read-out (VLMs only). (b)~Pulse peak in natural video. (c)~Injected pulse over same-band background, relative to the first point. (d)~Share of the per-clip optimum recovered by a shared readout. Dashed: VLMs. Solid: specialists.}
  \label{fig:supp-probe}
\end{figure*}

\begin{table*}[t]
  \caption{\textbf{Probe statistics per model.} Pulse peak: first to last probe point, 1 = no pulse. Kept at output: injected pulse over background at the last point relative to the first. Interior / edge and shared readout: face-ellipse injection. t-SNE: same-subject share of the 10 nearest neighbors (68\% is the maximum given the clips per subject), and HR correlation with other-subject neighbors.}
  \label{tab:supp-probe}
  \centering
  \scriptsize
  \setlength{\tabcolsep}{4pt}
  \begin{fptab}[w]
  \begin{tabular}{@{}l cc c cc c cc@{}}
    \toprule
    & \multicolumn{2}{c}{natural video} & injected pulse & \multicolumn{2}{c}{interior / edge} & shared readout & \multicolumn{2}{c}{last-layer t-SNE} \\
    \cmidrule(lr){2-3}\cmidrule(lr){4-4}\cmidrule(lr){5-6}\cmidrule(lr){7-7}\cmidrule(l){8-9}
    Model & decoder $r$ & pulse peak & kept at output & min. & min. before 0.5 & at output & same subject & neighbor-HR $r$ \\
    \midrule
    \multicolumn{9}{@{}l}{\emph{Vision-language models} (relative depth 0 = vision embedding, 1 = projector output)} \\
    InternVL3-8B & 0.86 $\rightarrow$ 0.07 & 1.07 $\rightarrow$ 1.09 & 0.052 & 0.07 & 0.07 & 0.18 & 68\% & 0.17 \\
    InternVL3.5-38B & 0.86 $\rightarrow$ 0.11 & 1.13 $\rightarrow$ 1.12 & 0.011 & 0.08 & 0.08 & 0.22 & 68\% & 0.10 \\
    Qwen3-VL-8B & 0.83 $\rightarrow$ 0.07 & 1.16 $\rightarrow$ 1.07 & 0.018 & 0.09 & 0.09 & 0.08 & 68\% & $-$0.13 \\
    LLaVA-OV-2-8B & 0.86 $\rightarrow$ 0.02 & 1.15 $\rightarrow$ 1.08 & 0.018 & 0.14 & 0.14 & 0.07 & 68\% & $-$0.02 \\
    Molmo2-8B & 0.84 $\rightarrow$ $-$0.01 & 1.11 $\rightarrow$ 1.12 & 0.06 & 0.08 & 0.08 & 0.06 & 46\% & 0.08 \\
    \midrule
    \multicolumn{9}{@{}l}{\emph{rPPG specialists} (first to last probe point)} \\
    FactorizePhys & -- & 1.31 $\rightarrow$ 47 & 0.27 & 0.95 & 1.10 & 1.00 & 10\% & 0.61 \\
    PhysNet & -- & 1.30 $\rightarrow$ 4.31 & 1.07 & 0.65 & 2.88 & 0.84 & 18\% & 0.45 \\
    EfficientPhys & -- & 1.37 $\rightarrow$ 20 & 1.12 & 1.34 & 2.41 & 0.90 & 18\% & 0.66 \\
    PhysFormer & -- & 1.31 $\rightarrow$ 20 & 32 & 0.69 & 1.59 & 0.84 & 46\% & 0.37 \\
    RhythmFormer & -- & 1.86 $\rightarrow$ 30 & 1.30 & 0.46 & 2.99 & 0.90 & 25\% & 0.67 \\
    \bottomrule
  \end{tabular}
  \end{fptab}
\end{table*}

\paragraph{Decoder read-out.}
A ridge regression maps a layer's frame-wise features to the mean color of the frame.
POS~\cite{wang2017algorithmic} then reads a heart rate from the reconstructed color trace, and we report its within-dataset correlation with the true HR.
Clips are split into five folds by subject, and each clip is reconstructed by a model fit on other subjects.
No heart rate enters any fit.
The map weighs every feature dimension of a token equally, whereas the decoder can select the few directions that still carry the pulse.
This is why a VLM's vision embedding sits near 1 in the map (1.05--1.13) and is still readable by the decoder (0.83--0.86).
At the embedding, the decoder matches POS on the raw frames (0.85), confirming alignment between features and frames.

\begin{figure*}[t]
  \centering
  \includegraphics[width=\linewidth]{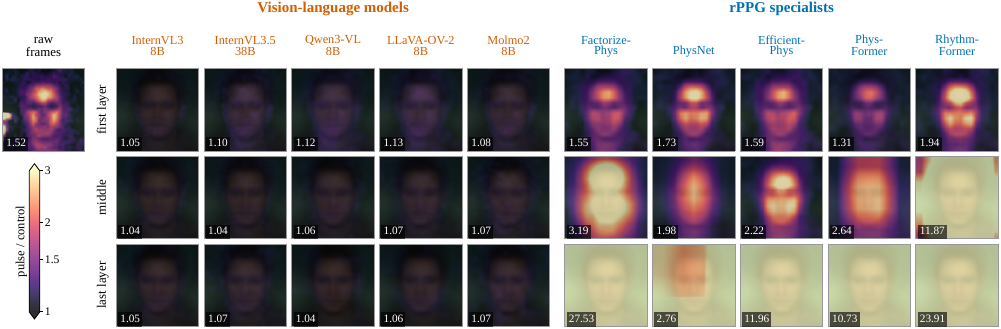}
  \caption{\textbf{Pulse maps by depth, all ten models.} Power at the true HR over a frequency-matched control on the mean face (1 = no pulse). Badges: face median.}
  \label{fig:supp-pulsecam}
\end{figure*}

\paragraph{Injection.}
We add a 1\% multiplicative sinusoid along the blood-volume color direction ($R\!:\!G\!:\!B=0.43\!:\!1\!:\!0.69$), at 1.4 or 2.4\,Hz away from the clip's own HR.
It is applied after the model's resizing and before its normalization, without 8-bit rounding, over the whole frame or inside a fixed face ellipse.
Each clip runs with and without the injection, so the difference isolates the response (64 clips, 42 subjects).
We report three ratios: the response energy over the natural energy in the same band, the response inside the ellipse over the response at its border, and the share of the per-clip optimum that one readout shared across subjects recovers.
Each is a median over tokens, because a few tokens dominate the deep VLM layers.

\begin{figure*}[t]
  \centering
  \includegraphics[width=\linewidth]{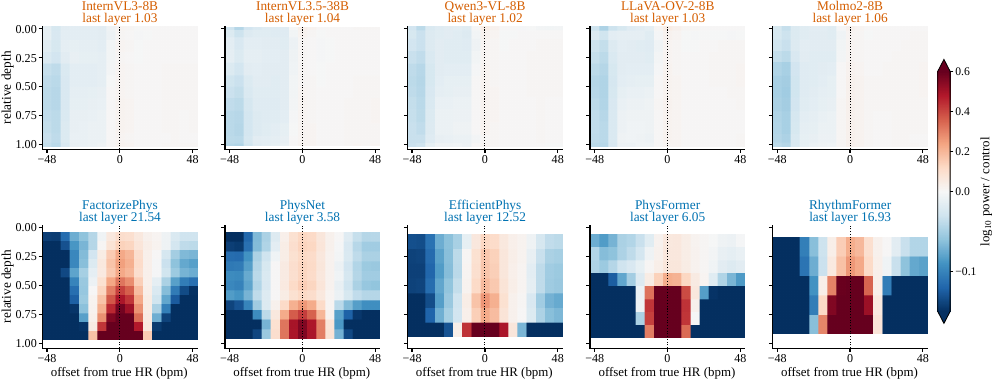}
  \caption{\textbf{Spectra aligned on the true heart rate, by depth.} Rows: probe points. Columns: offset from the true HR in 6\,bpm bins, relative to frequency-matched controls.}
  \label{fig:supp-layerfreq}
\end{figure*}

\subsection{The input carries the signal}
\label{sec:suppl:probe:input}

\tabref{tab:requirements} collects what each signal needs, and \figref{fig:supp-input} measures these needs on the benchmark frames.
Keeping every second of the 60 face frames drops the HR read-out from $r=0.85$ to 0.08, and keeping every sixth drops it to $-0.07$.
JPEG re-encoding lowers it from 0.75 and 0.94 on UBFC-rPPG and PURE to 0.59 and 0.76 at quality 95, and to 0.29 and 0.32 at quality 75.
The upper-body framing used for respiration gives 0.43 and 0.83, below the face framing.

Respiration needs its own input.
Chest-band brightness in the 60 upper-body frames reads RR at $r=0.29$ over 4\,s and at 0.55--0.60 over 6\,s or more.
The protocol's 30\,s window is in that range.
On the same clips, the green channel of the face correlates with the rate at $-0.09$.

For SpO$_2$, integrating published hemoglobin extinction coefficients~\cite{prahl1999optical} over each band gives the change of the ratio of ratios per percentage point.
It is 7.25\% at an oximeter's 660/940\,nm and 0.53\%, 0.43\% and 0.10\% for the camera's green/blue, green/red and red/blue pairs.
This agrees with the evaluation, where no model correlates with the oximeter above $r=0.14$ (\tabref{tab:main}).

\begin{figure*}[t]
  \centering
  \includegraphics[width=\linewidth]{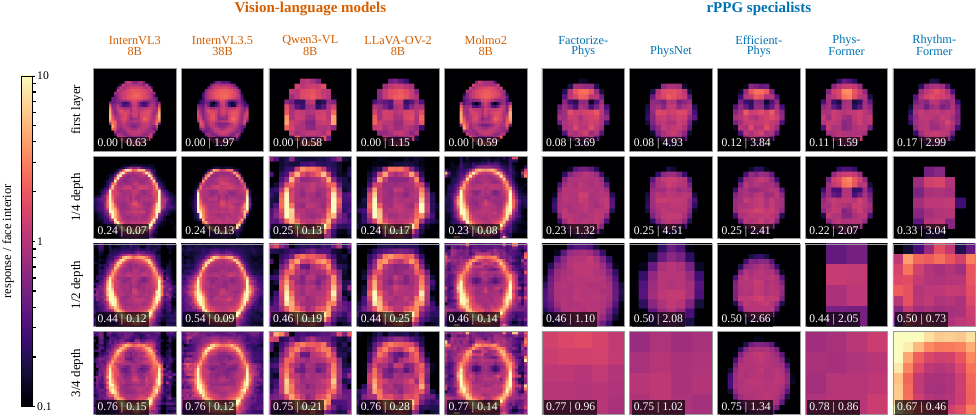}
  \caption{\textbf{Response to a 1\% pulse injected inside the face ellipse.} Each map is divided by the natural background and by its median over the face. Badges: depth and interior-to-edge ratio.}
  \label{fig:supp-injmaps}
\end{figure*}

\begin{figure*}[t]
  \centering
  \includegraphics[width=\linewidth]{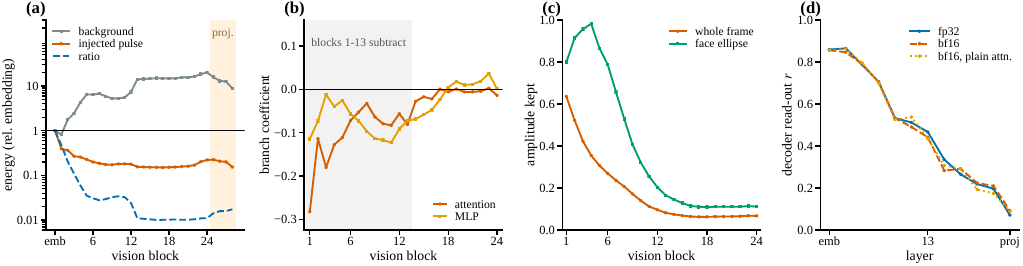}
  \caption{\textbf{What removes the pulse in InternVL3-8B.} (a)~Injected pulse, same-band background and their ratio. (b)~Coefficient of each attention and MLP branch on the injected signal ($-1$ cancels it). (c)~Amplitude kept along the injected direction. (d)~Decoder read-out in bf16 and fp32.}
  \label{fig:supp-mechanism}
\end{figure*}

\subsection{Where the pulse disappears: all ten models}
\label{sec:suppl:probe:where}

\figref{fig:supp-pulsecam} shows the pulse maps of all ten models.
No VLM map reaches 1.14 at any probe point, and all five end between 1.04 and 1.07, against 1.52 in the raw frames.
Every specialist ends above 2.7, and four of them above 10.

The decoder read-out starts at 0.83--0.86 at the vision embedding of every VLM and ends at $-0.01$ to 0.11 after the projector (\figref{fig:supp-probe}, \tabref{tab:supp-probe}).
InternVL3.5-38B, with the largest encoder, holds the pulse longest, at 0.83 a quarter of the way through and 0.60 halfway, and still ends at 0.11.
Over eight layers of the InternVL3-8B language model, the same decoder stays between $-0.04$ and 0.15, so no readable pulse reaches the language model.

Three other statistics separate the model types at every depth.
VLM pulse peaks stay at 1.06--1.16 across layers; specialists raise them from 1.30--1.86 to at least 4.3.
The injected pulse ends at 1.1--6\% of its embedding-level ratio in every VLM, whereas the specialists end at 0.27 to 32 times their first-layer ratio.
A readout shared across subjects recovers 6--22\% of the per-clip optimum at the VLM projector and 84--100\% at the specialists' last layer.

Aligning each clip's spectrum on its true HR shows the same contrast (\figref{fig:supp-layerfreq}).
In the specialists, power at the true rate grows with depth into a bright line, 3.6--21.5 times the control at the last layer.
It never exceeds 1.10 in the VLMs.

The injected response follows the same pattern in all five VLMs (\figref{fig:supp-injmaps}).
At the vision embedding, it fills the face ellipse.
From a quarter of the depth on, it survives mainly at the border, with an interior-to-edge ratio falling to 0.07--0.14.
In the specialists, the ratio stays above 1 through the first half of all five networks.

\subsection{What removes the pulse}
\label{sec:suppl:probe:why}

We follow a whole-frame injection through every block of InternVL3-8B and Qwen3-VL-8B (\tabref{tab:injection-two}).
In both encoders, the injected pulse falls by more than three orders of magnitude against the natural variation in its band, from the raw pixels to the projector.
The injected signal keeps its energy relative to the static content, from $2.1\times10^{-5}$ in the pixels to $3.1\times10^{-5}$ at the Qwen3-VL-8B merger.
What grows is the natural variation in the pulse band, about 1,000-fold in InternVL3-8B and 5,000-fold in Qwen3-VL-8B.

\begin{wraptable}{r}{191pt}
  \caption{\textbf{Injected pulse over same-band natural variation.} Whole-frame 1\% injection, per-token median, fp32, 64 clips. Brackets: number of the last vision block.}
  \label{tab:injection-two}
  \centering
  \scriptsize
  \setlength{\tabcolsep}{6pt}
  \begin{fptab}[n]
  \begin{tabular}{@{}l r r@{}}
    \toprule
    Point & InternVL3-8B & Qwen3-VL-8B \\
    \midrule
    Raw pixels & 9.0 & 21.6 \\
    Vision embedding & 0.13 & 0.29 \\
    After block 1 & 0.060 & 0.048 \\
    After block 3 & 0.013 & 0.0087 \\
    After block 10 & 0.0052 & 0.0062 \\
    Last vision block & 0.0029 (24) & 0.0042 (27) \\
    Projector or merger & 0.0038 & 0.0054 \\
    \bottomrule
  \end{tabular}
  \end{fptab}
\end{wraptable}

The early blocks also subtract part of the injected signal.
A branch coefficient is the projection of a branch's output onto the injected signal already in the residual stream, and $-1$ cancels it.
In InternVL3-8B, nearly every attention and MLP branch of the first 13 blocks is negative (\figref{fig:supp-mechanism}).
The attention branch of block 1 removes 28\% at once, those of blocks 2--5 another 11--18\% each, and the MLP branches of blocks 8--13 another 7--12\% each.
The amplitude kept along the injected direction falls to 64\%, 31\%, 8\% and 7\% after blocks 1, 5, 13 and 24.
In Qwen3-VL-8B, blocks 1--3 have coefficients $-0.07$, $-0.36$ and $-0.23$ for attention and $-0.44$, $-0.17$ and $-0.06$ for the MLP.
They range from $-0.12$ to 0 in blocks 4--14 and are near zero in 15--26.

The response is linear in the injection.
In InternVL3-8B, tripling the amplitude multiplies the response energy by 8.91--9.00 at every probe point, against 9 for an exactly linear response, so no threshold cuts off a small signal.
Numerical precision does not matter either.
Decoders trained on bf16 and on float32 features read 0.44 and 0.47 at block 13 and 0.09 and 0.07 at the projector.


\begin{figure*}[t]
  \centering
  \includegraphics[width=\linewidth]{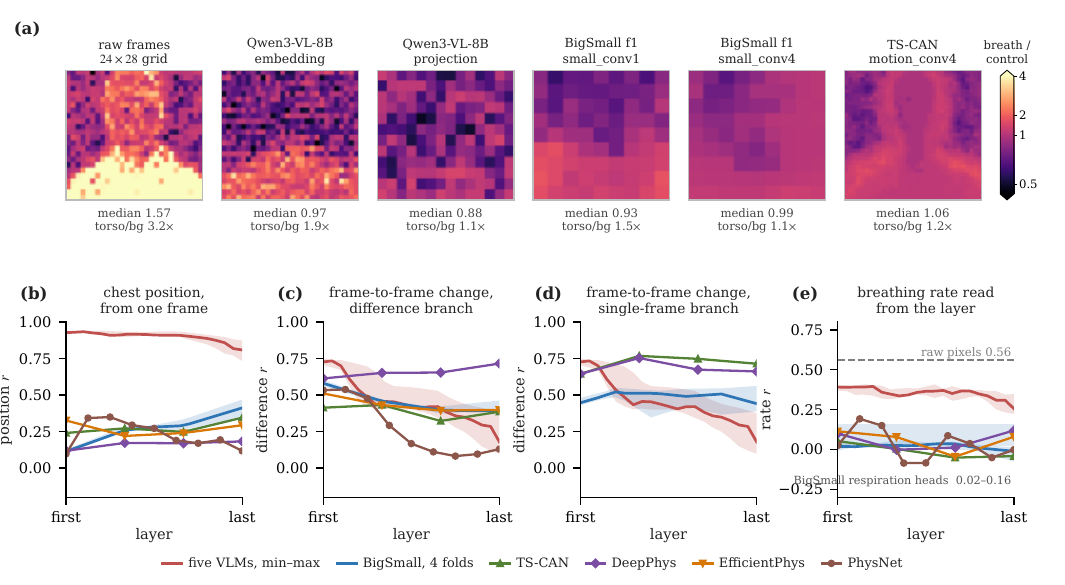}
  \caption{\textbf{Eight rPPG-Toolbox networks on the breath probe.} (a)~Breathing power of the frame-to-frame difference over a control. (b,~c)~Chest position and change in the difference branches. (d)~Change in the single-frame branches. (e)~Breathing rate per layer, dashed: raw pixels.}
  \label{fig:supp-breath-specialists}
\end{figure*}

\begin{table*}[t]
  \caption{\textbf{Frame perturbations on five VLMs.} Share of answers unchanged under frozen frames, shuffled frames and a repeated request, and the mean HR answer under a facial flicker or the median RR answer under a vertical sway at three rates.}
  \label{tab:perturb-ext}
  \centering
  \scriptsize
  \setlength{\tabcolsep}{4pt}
  \begin{fptab}[w]
  \begin{tabular}{@{}l rrr c rrr rrr c@{}}
    \toprule
    & \multicolumn{4}{c}{HR (499 clips)} & \multicolumn{7}{c}{RR (365 clips)} \\
    \cmidrule(lr){2-5}\cmidrule(lr){6-12}
    & \multicolumn{3}{c}{identical answers (\%)} & flicker mean & \multicolumn{6}{c}{identical answers (\%)} & sway median \\
    \cmidrule(lr){2-4}\cmidrule(lr){6-11}
    Model & frozen & shuffled & re-ask & 48 / 72 / 108 & frozen & shuffled & sway 10 & sway 20 & sway 30 & re-ask & 10 / 20 / 30 \\
    \midrule
    Qwen3-VL-8B       & 94 & 98 & 100 & 61.7 / 61.7 / 61.7 & 100 & 100 & 100 & 100 & 100 & 100 & 12 / 12 / 12 \\
    InternVL3-8B      & 72 & 92 & 99  & 68.1 / 67.9 / 68.1 & 78  & 85  & 85  & 84  & 85  & 100 & 12 / 12 / 12 \\
    MiniCPM-V-4.7     & 95 & 96 & 99  & 72.1 / 72.1 / 72.1 & 67  & 80  & 80  & 79  & 76  & 93  & 15 / 15 / 16 \\
    InternVL3.5-38B   & 72 & 92 & 100 & 69.6 / 69.5 / 69.5 & 99  & 100 & 100 & 100 & 100 & 100 & 16 / 16 / 16 \\
    LLaVA-OV-2-8B     & 93 & 97 & 99  & 60.6 / 60.7 / 60.7 & 47  & 85  & 82  & 82  & 84  & 100 & 5.3 / 5.3 / 5.3 \\
    \bottomrule
  \end{tabular}
  \end{fptab}
\end{table*}

\subsection{The breath}
\label{sec:suppl:probe:breath}

\secref{sec:analysis:breath} finds that the encoders keep the chest in each frame and lose its change between frames.
The pulse is a color change in every skin patch, so we read it from each token's own time series.
The breath moves the torso, and within one patch it shows only as an edge crossing it.
We therefore score two linear read-outs on the 365 lite-split respiration clips (COHFACE 213, SUMS 152), with 60 upper-body frames at 2\,fps over 30\,s.
The position read-out maps a layer's features of one frame to the brightness centroid of the chest band in that frame.
The change read-out maps the difference between the features of two neighboring frames to the change of that centroid, which is what a breathing rate is made of.
Neither uses rate labels.

\begin{wraptable}{r}{254pt}
  \caption{\textbf{Breath read-outs at the first and last probed layer.} 365 respiration clips, no rate labels. \emph{Layer}: the best rate any probed layer yields. \emph{Output}: the rate from the specialist's own respiration output.}
  \label{tab:supp-breath}
  \centering
  \scriptsize
  \setlength{\tabcolsep}{3pt}
  \begin{fptab}[n]
  \begin{tabular}{@{}lcccccc@{}}
    \toprule
    & \multicolumn{2}{c}{chest position} & \multicolumn{2}{c}{frame-to-frame change} & \multicolumn{2}{c}{rate} \\
    \cmidrule(lr){2-3}\cmidrule(lr){4-5}\cmidrule(l){6-7}
    Model & first & last & first & last & layer & output \\
    \midrule
    \multicolumn{7}{@{}l}{\emph{Vision-language models} (embedding to projection)} \\
    InternVL3-8B & 0.92 & 0.87 & 0.70 & 0.30 & 0.41 & --- \\
    InternVL3.5-38B & 0.93 & 0.86 & 0.72 & 0.37 & 0.41 & --- \\
    Qwen3-VL-8B & 0.93 & 0.81 & 0.75 & 0.18 & 0.39 & --- \\
    LLaVA-OV-2-8B & 0.92 & 0.76 & 0.73 & 0.10 & 0.40 & --- \\
    Molmo2-8B & 0.93 & 0.73 & 0.74 & 0.16 & 0.42 & --- \\
    \midrule
    \multicolumn{7}{@{}l}{\emph{Respiration specialists} (first to last layer)} \\
    BigSmall, split 1 & 0.83 & 0.77 & 0.84 & 0.40 & 0.44 & $-0.02$ \\
    BigSmall, split 2 & 0.80 & 0.91 & 0.86 & 0.40 & 0.44 & $0.02$ \\
    BigSmall, split 3 & 0.81 & 0.90 & 0.82 & 0.43 & 0.44 & $0.00$ \\
    MTTS-CAN & 0.95 & 0.96 & 0.80 & 0.62 & 0.56 & $0.36$ \\
    \midrule
    Raw pixels & --- & --- & --- & --- & 0.56 & --- \\
    \bottomrule
  \end{tabular}
  \end{fptab}
\end{wraptable}

\begin{wrapfigure}{r}{0.5\textwidth}
  \centering
  \includegraphics[width=\linewidth]{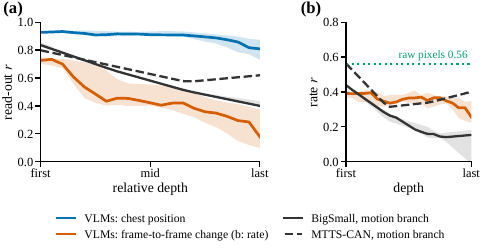}
  \caption{\textbf{What the features hold about the breath, by depth.} (a)~Linear read-outs of chest position and of its frame-to-frame change (band: five VLMs). (b)~Breathing rate read from each layer. 365 clips.}
  \label{fig:supp-breath}
\end{wrapfigure}

\paragraph{Position survives, change does not.}
In the five VLMs, position falls from 0.92--0.93 at the embedding to 0.73--0.87 after the projector (\tabref{tab:supp-breath}).
Change falls from 0.70--0.75 to 0.10--0.37, mostly within the first quarter of the encoder (\figref{fig:supp-breath}).
The rate read from a layer follows the change.
Raw pixels give $r=0.56$ (COHFACE 0.67, SUMS 0.45), and the best VLM layer reaches 0.42.
The patch grid is not where the change is lost.
A 4-pixel displacement changes a patch's mean brightness by 8.1 gray levels at full resolution and still by 5.3 after the $14\!\times\!14$ average.

\paragraph{Maps.}
\figref{fig:breathcam} divides, per patch, the breathing power of the frame-to-frame difference at the clip's own rate by the same power at the rates of other clips.
Badges compare power in the map's lower and upper halves.
In the raw frames the lower torso carries 3.2 times the rest.
The VLM ratio falls from 1.4--1.9 to 1.1--1.3 across the encoder.

\paragraph{Specialists.}
BigSmall~\cite{narayanswamy2024bigsmall} (three BP4D+ splits) and MTTS-CAN~\cite{liu2020multi} each have a single-frame branch and a motion branch on difference-normalized frames.
We interpolate the 2\,fps frames to each network's rate (25 and 30\,fps) and read every layer at the 60 original frame times.
The single-frame branch keeps position at 0.77--0.96.
The motion branch carries change at 0.80--0.86 in its first layer and still at 0.40--0.43 (BigSmall) and 0.62 (MTTS-CAN) in its last.
Their own rate outputs reach at most $r=0.36$ on these interpolated 2\,fps frames, so the comparison rests on their features.
In MTTS-CAN, the torso ratio of the motion branch rises from 1.5 to 1.8.
Six more networks that take the frame difference as input~\cite{liu2023rppg} show the same without interpolation (\figref{fig:supp-breath-specialists}).
Change is present at their first difference-input layer (0.41--0.72) and still at their last (0.38--0.72 for the 2-D networks).
Only PhysNet, whose 3-D tower pools time from its fourth block on, lets it fall to 0.13.

\subsection{Changing the visual input}
\label{sec:suppl:probe:perturb}
\label{sec:suppl:probe:time}

\secref{sec:analysis:time} changes the frames and finds that the answers do not move.
Five VLMs from four encoder families answer the 499 heart-rate and 365 respiration questions of \secref{sec:suppl:probe:setup} and \secref{sec:suppl:probe:breath} with only the frames changed (\tabref{tab:perturb-ext}).
The chat template, system prompt, timestamps and question are those of the evaluation.
Answers are greedy, so a difference between two inputs can come only from the frames.
Greedy and sampled answers agree on 91\%, 40\% and 84\% of the heart-rate clips for Qwen3-VL-8B, InternVL3-8B and MiniCPM-V-4.7, and the most frequent answer of InternVL3-8B is 72\bpm under both.

\paragraph{Inputs.}
Frozen repeats the first frame 60 times.
Shuffled puts the 60 frames in a fixed random order and keeps the timestamps.
The flicker adds a 10\% brightness oscillation inside the face ellipse at 48, 72 or 108\bpm, timed by the timestamps the model is given.
The sway shifts the upper body vertically by $8\sin 2\pi f t$ pixels at $f=10$, 20 or 30\brpm, a motion rather than a color change.
Re-ask sends the original frames again, as a reference for how much an answer moves on its own.

\paragraph{Both changes are visible.}
The flicker is common to the three channels, so POS removes it by design.
The spectral peak of the mean face brightness recovers it within $\pm6$\bpm on every clip.
The sway raises the power at 20 and 30\brpm 27- and 154-fold on all 24 checked clips and changes the frames by 6.7 and 5.6 gray levels.
At 10\brpm, 15 of 24 clips yield the imposed rate.

\paragraph{Heart rate.}
Shuffling removes the pulse, as POS on PURE falls from 0.80 to $-0.03$.
It leaves 92--98\% of the answers unchanged, against 99--100\% for re-ask.
Across the flicker rates, no mean answer moves by more than 0.2\bpm, and a clip is answered higher at 108 than at 48\bpm in 0.4--3.8\% of cases.
Freezing changes more answers than shuffling, 5--28\% against 2--8\%.
The models thus respond a little to whether the frames change and hardly to their order.
MiniCPM-V-4.7 answers 72\bpm on all but 13 clips.
Its correlation with HR on PURE, 0.18, rests on these 13 and stays at 0.14 and 0.20 with frozen and shuffled frames, so it does not come from the pulse.

\begin{wrapfigure}{r}{0.5\textwidth}
  \centering
  \includegraphics[width=\linewidth]{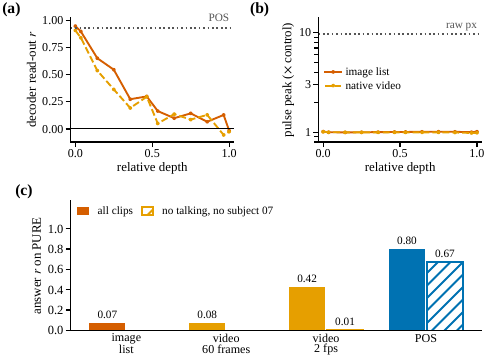}
  \caption{\textbf{The native video path of Qwen3-VL-8B.} (a,~b)~The 60 frames as an image list or as video, 280 PURE clips under 81\bpm, dotted: 3\,Hz reference. (c)~Answer correlation on PURE, hatched: without talking clips and the highest-HR subject.}
  \label{fig:supp-video-text}
\end{wrapfigure}

\paragraph{Respiration.}
Qwen3-VL-8B answers 12\brpm on all 365 clips under every input, and InternVL3.5-38B changes at most 1\% of its answers.
The other three keep 76--85\% of their answers under shuffling and sway, against 93--100\% for re-ask.
No median answer follows the sway, and the largest change from 10 to 30\brpm is 1\brpm.
LLaVA-OV-2-8B changes 53\% of its answers when the frames are frozen, but to one fixed value (median 12 against 5.3\brpm).

\subsection{The native video path}
\label{sec:suppl:probe:video}

The evaluation sends the frames as a list of images.
Qwen3-VL-8B is the only probed VLM whose default video path computes across frames inside the encoder.
Its first layer merges two neighboring frames into one time step, but the difference between them carries 0.12\% of the layer's weight energy, so the merge acts as an average.
Sending the same 60 frames through this path changes nothing measurable (\figref{fig:supp-video-text}a,~b).
On the 280 PURE clips with HR up to 81\bpm, below the 90\bpm limit of the 3\,Hz time steps, the decoder read-out falls from 0.91 to $-0.03$, against 0.95 to $-0.02$ for the image list.
The pulse peak stays at 0.98--1.01, against 9.64 on the raw pixels at 3\,Hz.
The answers agree with those of the image list on 89\% of the 499 clips.
At its default 2\,fps, the video path still correlates with HR at 0.42 on PURE (panel c).
This comes from talking clips and one high-HR subject, which are mostly answered 75\bpm, and without them the correlation is 0.01.

\subsection{Where the residual correlation comes from}
\label{sec:suppl:probe:shortcut}

\secref{sec:eval:perception} finds that the VLMs answer with a few habitual values.
Their small positive correlations with HR also do not survive a control for what else a clip reveals (\figref{fig:supp-shortcut}).
We take the main-setting answers on all 1,699 lite-split HR clips of five datasets, from the general-VLM runs and the 75 specialist runs of the heart-rate table (68 deep, 7 training-free).
From both the answers and the true HR we remove the variance explained by subject identity, by activity, or by both.
Subject cannot be controlled on VitalVideo, whose 400 clips come from 400 subjects, and activity not on UBFC-rPPG, which has one activity.
Controls were fixed before analysis, excluding each specialist's training datasets.

The median within-dataset correlation of the VLM runs is 0.04 without control and 0.00 with both controls, and no run keeps a 95\% interval above zero.
The two highest, Gemini-3.8-Flash and Gemini-4-Argon, fall from 0.17 to 0.04 and $-0.01$.
The deep specialists go from 0.49 to 0.26 with subject removed and to 0.12 with both, and 52 of 68 stay above zero.
On UBFC-rPPG with subject removed, the specialists not trained on it keep a median of 0.71 (54 runs), whereas no VLM run exceeds 0.14.

\Needspace{12\baselineskip}  
\subsection{The same probes on \method}
\label{sec:suppl:probe:ours}

\begin{wrapfigure}{r}{0.45\textwidth}
  \centering
  \includegraphics[width=\linewidth]{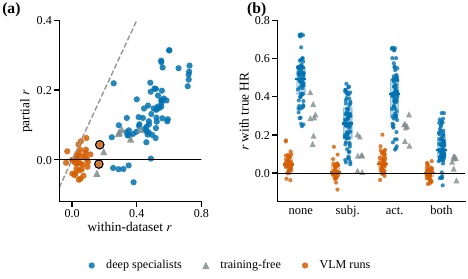}
  \caption{\textbf{Correlation of the HR answers with subject and activity removed.} 1{,}699 lite-split clips. (a)~Within-dataset $r$ before and after, outlined: the two Gemini runs. (b)~Each control alone, quartiles.}
  \label{fig:supp-shortcut}
  \vspace{8pt}
  \includegraphics[width=\linewidth]{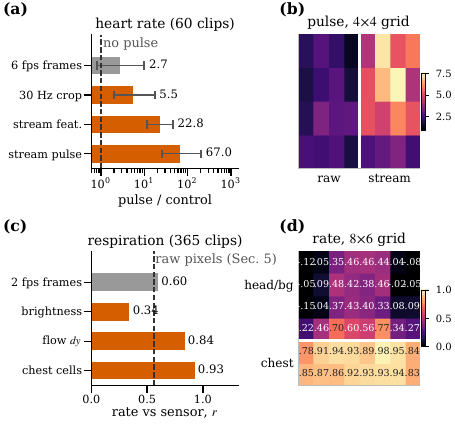}
  \caption{\textbf{The same probes on the inputs of \method.} Gray: what the frozen encoder receives. Orange: the added streams. (a,~b)~Pulse peak, overall and per cell of the pathway grid. (c,~d)~Respiration read-out, overall and per cell of the motion grid.}
  \label{fig:supp-ours}
\end{wrapfigure}

\method keeps its Qwen3-VL-2B encoder frozen on the protocol frames and adds the streams of \secref{sec:method} beside it, so we apply the probes to each of its inputs (\figref{fig:supp-ours}).
Heart rate uses 60 lite-split clips of UBFC-rPPG and PURE, each read through both the protocol frames and the native face crop.
Respiration uses all 365 COHFACE and SUMS clips.

For heart rate, the pulse peak of \secref{sec:suppl:probe:setup} is 2.75 for the protocol frames as a whole-frame color trace and 5.54 for the native face crop.
The pathway raises it to 22.8 in its pooled features and 67.0 in its pulse waveform.
On its $4\!\times\!4$ grid the gain is largest over the forehead and cheeks (4.1--7.4 against 2.4--3.5 over the lowest row), where \figref{fig:pulsecam} puts the pulse in the raw frames.

For respiration we read a rate from each input.
The protocol frames give $r=0.60$, the grid's brightness 0.34, its vertical flow 0.84, and the flow over the chest cells 0.93.
Cell by cell, the two rows over the chest read the rate at 0.78--0.98 and the four above them at $-0.15$ to 0.77.

\section{Gaze: asking for angles}
\label{sec:suppl:gaze}

\begin{table}[t]
  \caption{\textbf{Gaze asked as two angles.} Mean angular error on the 1{,}600 lite-split images, and the correlation of the answered yaw and pitch with the label. \emph{Italic}: proprietary. $^{\ddagger}$Thinking on. The constant predictor answers the training-set mean direction.}
  \label{tab:gaze-angles}
  \centering
  \scriptsize
  \setlength{\tabcolsep}{2pt}
  \begin{fptab}[n]
  \begin{tabular}{@{}l rrrr r rr@{}}
    \toprule
    & \multicolumn{5}{c}{Mean angular error ($^\circ$) $\downarrow$} & \multicolumn{2}{c}{answered angle, $r$} \\
    \cmidrule(lr){2-6}\cmidrule(l){7-8}
    Model & Colum. & G360 & MPII & RT-G. & Avg. & yaw & pitch \\
    \midrule
    \multicolumn{8}{@{}l}{\emph{Gaze specialists}} \\
    UniGaze-H14 (joint) & 4.2 & 12.1 & 2.6 & 25.7 & \textbf{11.2} & --- & --- \\
    L2CS-Net & 7.6 & 13.5 & 7.8 & 25.6 & 13.6 & --- & --- \\
    Gaze3D-STWSGE & 10.7 & 19.3 & 9.9 & 15.0 & 13.7 & --- & --- \\
    UniGaze-H14 (cross-dataset) & 5.8 & 16.2 & 6.3 & 29.4 & 14.4 & --- & --- \\
    Gaze3D & 14.1 & 19.2 & 12.9 & 16.7 & 15.7 & --- & --- \\
    PureGaze & 8.5 & 23.2 & 7.1 & 25.8 & 16.2 & --- & --- \\
    RT-GENE & 14.5 & 34.5 & 13.9 & 13.6 & 19.1 & --- & --- \\
    GazeTR & 10.2 & 28.8 & 8.5 & 35.9 & 20.8 & --- & --- \\
    LibreFace & 22.3 & 33.3 & 19.3 & 31.7 & 26.6 & --- & --- \\
    \addlinespace[2pt]
    \multicolumn{8}{@{}l}{\emph{General VLMs, asked for yaw and pitch}} \\
    \emph{Gemini-4-Argon} & 11.7 & 25.1 & 11.4 & 23.8 & \textbf{18.0} & 0.64 & 0.54 \\
    \emph{Qwen3.8-Max} & 14.3 & 30.6 & 12.7 & 22.2 & 20.0 & 0.30 & 0.66 \\
    \emph{Gemini-3.8-Flash} & 14.8 & 28.9 & 12.3 & 24.0 & 20.0 & 0.52 & 0.21 \\
    Qwen3.5-9B$^{\ddagger}$ & 17.1 & 32.0 & 16.2 & 22.9 & 22.0 & 0.22 & 0.57 \\
    Qwen3.5-397B-A17B$^{\ddagger}$ & 18.1 & 31.6 & 14.7 & 24.2 & 22.2 & 0.25 & 0.58 \\
    \emph{Kimi-K3.1-Pro} & 19.1 & 30.7 & 15.7 & 23.5 & 22.2 & 0.29 & 0.57 \\
    Keye-VL-2.0-30B-A3B & 17.1 & 34.8 & 17.1 & 20.6 & 22.4 & 0.12 & 0.52 \\
    MiniCPM-V-4.7-35B-A3B$^{\ddagger}$ & 16.1 & 33.8 & 16.6 & 23.3 & 22.5 & 0.15 & 0.50 \\
    MiniCPM-V-4.7-35B-A3B & 15.5 & 35.8 & 17.4 & 21.4 & 22.5 & $-$0.03 & 0.56 \\
    DeepSeek-V4.1-Flash & 16.5 & 35.0 & 15.8 & 22.9 & 22.6 & 0.05 & 0.44 \\
    InternVL3-38B & 15.2 & 37.0 & 17.4 & 21.3 & 22.7 & 0.03 & 0.38 \\
    Qwen3.6-27B$^{\ddagger}$ & 18.2 & 31.6 & 15.5 & 25.8 & 22.8 & 0.17 & 0.59 \\
    DeepSeek-V4.1-Flash$^{\ddagger}$ & 18.0 & 34.4 & 15.8 & 23.7 & 22.9 & 0.19 & 0.38 \\
    Qwen3.5-27B$^{\ddagger}$ & 18.7 & 31.5 & 16.1 & 25.8 & 23.0 & 0.18 & 0.62 \\
    Qwen3-VL-8B & 16.2 & 38.1 & 16.9 & 21.1 & 23.1 & $-$0.00 & 0.28 \\
    Qwen3.6-27B & 17.7 & 35.4 & 15.9 & 23.3 & 23.1 & 0.03 & 0.51 \\
    Qwen3.8-27B$^{\ddagger}$ & 18.7 & 31.4 & 15.3 & 27.1 & 23.1 & 0.22 & 0.59 \\
    Qwen3.5-122B-A10B & 15.7 & 38.0 & 17.2 & 22.5 & 23.3 & $-$0.09 & 0.39 \\
    InternVL3-78B & 16.5 & 38.3 & 17.0 & 21.7 & 23.4 & $-$0.05 & 0.24 \\
    Qwen3.8-27B & 18.0 & 33.6 & 17.0 & 25.0 & 23.4 & 0.14 & 0.50 \\
    Qwen3.5-27B & 17.6 & 36.5 & 16.4 & 23.1 & 23.4 & 0.01 & 0.48 \\
    InternVL3.5-241B-A28B & 15.8 & 38.2 & 17.4 & 22.7 & 23.5 & 0.02 & 0.09 \\
    Molmo2-8B & 14.3 & 39.7 & 17.6 & 23.1 & 23.7 & $-$0.13 & 0.16 \\
    InternVL3.5-8B & 16.0 & 37.8 & 17.9 & 23.2 & 23.7 & 0.05 & 0.03 \\
    Qwen3.6-35B-A3B$^{\ddagger}$ & 19.5 & 33.5 & 17.1 & 25.2 & 23.8 & 0.19 & 0.52 \\
    Qwen3.5-397B-A17B & 17.2 & 38.4 & 17.0 & 23.4 & 24.0 & $-$0.05 & 0.35 \\
    Qwen3-VL-30B-A3B & 16.4 & 40.3 & 16.9 & 23.0 & 24.1 & 0.06 & $-$0.22 \\
    Qwen3.6-35B-A3B & 18.1 & 38.0 & 17.5 & 24.1 & 24.4 & $-$0.02 & 0.31 \\
    LLaVA-OneVision-2-8B & 16.5 & 40.4 & 17.9 & 23.4 & 24.6 & $-$0.02 & 0.20 \\
    InternVL3.5-14B & 16.6 & 39.3 & 18.6 & 24.0 & 24.6 & $-$0.03 & 0.08 \\
    Qwen3.5-9B & 18.6 & 39.2 & 18.8 & 22.9 & 24.9 & 0.03 & 0.10 \\
    InternVL3-14B & 18.5 & 38.7 & 17.6 & 24.9 & 24.9 & $-$0.02 & 0.20 \\
    InternVL3.5-30B-A3B & 17.4 & 39.7 & 18.3 & 24.4 & 25.0 & 0.01 & $-$0.08 \\
    Qwen3.5-122B-A10B$^{\ddagger}$ & 21.5 & 37.0 & 18.3 & 27.1 & 26.0 & 0.11 & 0.31 \\
    InternVL3-8B & 17.5 & 38.9 & 19.7 & 28.3 & 26.1 & 0.02 & 0.17 \\
    \emph{Seed-2.1-Pro} & 17.9 & 40.9 & 20.4 & 26.4 & 26.4 & $-$0.04 & 0.23 \\
    InternVL3.5-38B & 20.0 & 41.6 & 18.6 & 26.9 & 26.8 & $-$0.03 & 0.13 \\
    \midrule
    constant predictor & 15.4 & 38.8 & 15.3 & 21.7 & 22.8 & --- & --- \\
    \bottomrule
  \end{tabular}
  \end{fptab}
\end{table}

The main setting asks for one of nine gaze regions, whereas the gaze literature reports yaw and pitch.
We also ask for both angles on the same 1{,}600 lite-split images, keeping the rest of the setting unchanged.
All 37 VLM runs answer 99--100\% of these requests (\tabref{tab:gaze-angles}).

Most open models track pitch but not yaw.
Their answered pitch correlates with the label at up to $r=0.62$, and their yaw at no more than 0.25.
Proprietary models also follow yaw, Gemini-4-Argon at $r=0.64$ and Gemini-3.8-Flash at 0.52.
Several runs correlate with pitch above 0.5 yet have a larger angular error than the constant predictor, because they hold the direction but not its magnitude.
This is why the physiological tasks report $r$ next to the error.

ColumbiaGaze separates the head from the eyes.
Its subjects sit at a chin rest, so the image shows how far the head is turned, while the label is the angle of the eyes within the head, and the two are independent across the test images ($r=0.012$).
Kimi-K3.1-Pro answers with the head ($r=0.58$) and not the eyes (0.01), the shortcut described by~\cite{zhang2026vision}.
Three of the five proprietary models follow the eyes, Gemini-4-Argon at $r=0.79$.
The remaining runs follow neither above 0.3.

\section{\method}
\label{sec:suppl:model}

\subsection{Training data}
\label{sec:suppl:model:data}

\begin{table}[t]
  \caption{%
    \textbf{Training data of \method.}
    Items are training windows or images; the physiological windows match the benchmark's (10\,s for HR and SpO$_2$, 30\,s for RR).
    The five HR corpora are LADH, CAST-Phys, iBVP, EMPD and BH-rPPG; ETH-XGaze and GazeCapture are subsampled to 100k images each. Datasets shared with the test side contribute their training split only, without the 38 DFEW and MAFW training clips that duplicate test clips. State items come from the training subjects of DMD, DAiSEE's training and validation sets, the training folds of UTA-RLDD, and MCD-rPPG, EMPD and UBFC-Phys~\cite{sabour2023ubfcphys}.
    General: questions answered by the original Qwen3-VL-2B, used to keep its instruction following.
  }
  \label{tab:train-data}
  \centering
  \scriptsize
  \setlength{\tabcolsep}{3pt}
  \begin{fptab}[n]
  \begin{tabular}{@{}l l r r@{}}
    \toprule
    Task & Dataset & Items & Subjects \\
    \midrule
    HR & MCD-rPPG~\cite{egorov2025mcdrppg} & 51{,}261 & 594 \\
       & RLAP~\cite{wang2024rlap} & 10{,}384 & 56 \\
       & PhysDrive~\cite{wang2025physdrive} & 4{,}337 & 46 \\
       & 5 corpora~\cite{ma2025ladh,comas2026castphys,joshi2024ibvp,feng2026empd,yang2022bhrppg} & 9{,}194 & 220 \\
    SpO$_2$ & PhysDrive, LADH, BH-rPPG & 14{,}574 & 98 \\
    RR & LADH, CAST-Phys & 2{,}495 & 77 \\
    \addlinespace[2pt]
    Emotion & DFEW~\cite{jiang2020dfew}, MAFW~\cite{liu2022mafw} (fold 1) & 15{,}775 & -- \\
       & CREMA-D~\cite{cao2014cremad}, RAVDESS~\cite{livingstone2018ryerson} & 12{,}016 & 87 \\
    Gaze & ETH-XGaze~\cite{zhang2020ethxgaze}, GazeCapture~\cite{krafka2016gazecapture} & 200{,}000 & 1{,}230 \\
       & Gaze360~\cite{kellnhofer2019gaze360} & 82{,}375 & -- \\
    Eye state & MRL Eye~\cite{fusek2018mrleye}, ZJU~\cite{pan2007eyeblink} & 90{,}060 & -- \\
    \addlinespace[2pt]
    General & Open Images~\cite{kuznetsova2020openimages}, QVHighlights~\cite{lei2021qvhighlights} & 18{,}200 & -- \\
    \addlinespace[2pt]
    \multicolumn{4}{@{}l}{\emph{State items (window $\times$ three phrasings)}} \\
    Exercise & MCD-rPPG, EMPD & 3{,}465 & -- \\
    HR trend, level & MCD-rPPG, UBFC-Phys & 4{,}014 & -- \\
    Attention & DMD, DAiSEE & 5{,}454 & -- \\
    Drowsiness & UTA-RLDD & 1{,}434 & -- \\
    \midrule
    & 19 public datasets & 525{,}038 & \\
    \bottomrule
  \end{tabular}
  \end{fptab}
\end{table}

\method is trained in one stage on 525{,}038 items from 19 public datasets (\tabref{tab:train-data}), as reported in \secref{sec:method:inputs}.

Physiological labels follow the rules of \secref{sec:suppl:bench:qc}.
Datasets that also have a test split in the benchmark contribute their training split only, without the 38 DFEW and MAFW training clips that duplicate test clips (\secref{sec:suppl:bench:audits}).

The six physiological test corpora are absent from training, and their source videos are disjoint from the training videos.
Fingerprints of the first 2{,}000 samples of the contact BVP, over 8{,}269 training and 2{,}705 test recordings, find no recording under two names.
Perceptual hashes find no overlap between the cross-dataset eye and gaze test sets and the eye training images.
The state items share no subject with the state test sets and do not use MMPD or DROZY.

\subsection{Inputs}
\label{sec:suppl:model:inputs}

Each second of video becomes one physiological token.
The token sums three parts, each with its own projection.
The pathway part has 590 dimensions: the pulse waveform at 30 samples per second, its spectrum over 42--210\bpm, the mean and spread of the pooled features, and the power of the pulse signal between 4 and 40 cycles per minute.
The skin-color part has 50 dimensions: the color of four face regions at source resolution, their channel ratios and their pulsatile AC/DC terms.
The motion part has 46 dimensions: the motion and brightness spectra of an $8\times6$ grid over the upper body at 10\,Hz.
A part that is missing in a given second is replaced by a learned vector, and the token is scaled by a signal-quality gate.
The pathway carries the pulse waveform, so HR depends mainly on it (\secref{sec:suppl:ablation:remove}).

Each frame also adds one DINOv3 token, built from a $2\times2$ grid of the frame and from the face regions and gated by whether a face is found.
An input without a physiological window gets one learned no-signal token.

\subsection{Pixel pathway}
\label{sec:suppl:model:pathway}

The pathway has the FactorizePhys architecture with its residual factorization module~\cite{joshi2024factorizephys}.
We train it from scratch on the eight public rPPG corpora that provide the HR items of \tabref{tab:train-data}: MCD-rPPG, RLAP, PhysDrive, LADH, CAST-Phys, iBVP, EMPD and BH-rPPG.
They provide 6{,}257 clips and 260\,h with clip signal quality at least 0.5; test corpora are excluded.
The pathway is then frozen.
It reads $72\times72$ face crops at 30\,Hz in 160-frame chunks with 50\% overlap.

\subsection{Optimization, decoding and state items}
\label{sec:suppl:model:opt}

\paragraph{Optimization.}
We apply LoRA~\cite{hu2022lora} of rank 16 to the query, key, value, output and MLP projections of every language layer.
Training uses a learning rate of $10^{-4}$, weight decay 0.05, dropout 0.1 and a global batch of 48 on 24 GPUs, for 15{,}484 steps.
Task weights are 2.5 for gaze, 2.0 for state items and 1.0 otherwise.
Auxiliary HR, SpO$_2$ and RR regression heads add a $0.1\times$ Huber loss on standardized targets during training only.

\paragraph{Parameters and cost.}
\method has 2.24\,B parameters, of which 27.8\,M (1.2\%) are trained: 17.4\,M in the LoRA, 10.1\,M in the token projections and 0.3\,M in the heads.
The frozen parts are Qwen3-VL-2B (2.13\,B), DINOv3 ViT-B/16 (85.7\,M) and the pathway (0.05\,M).
On one H20 GPU, an item takes a median of 2.9\,s for HR, 2.7\,s for SpO$_2$ and 3.4\,s for RR.
Emotion and eye state take 0.4--0.5\,s, and gaze, read from a regression head, 0.06\,s.
Skin-color and motion features take 0.5--3\,s per window on one CPU thread and can run alongside GPU inference.

\paragraph{Decoding.}
One model answers every task.
Numbers are decoded greedily within plausible ranges (HR 30--240\bpm, SpO$_2$ 70--100\%, RR 4--80\brpm), and emotions among the labels listed in the question.
Gaze comes from a regression head whose angle is folded into the nine regions, and eye state from each eye's closure probability.

\paragraph{State items.}
For a state question, the model first reads the signals the state depends on: heart rate every 10\,s and respiration every 30\,s for recent exercise, eye closure for drowsiness, gaze for road attention, and gaze with eye closure for engagement.
It writes the readings as a paragraph that starts with ``Your own readings from this video (estimates):'', for example ``Heart rate for each 10-second segment: 0-10\,s about $\{v\}$ bpm, 10-20\,s about $\{v\}$ bpm, \ldots; mean about $\{m\}$ bpm, maximum about $\{x\}$ bpm.''
The unchanged question follows after a blank line.
When a reading cannot be made, the paragraph says so, and the item is still answered.
This happens for 142 DAiSEE and 128 DMD windows, where no face or eye is found.

Each training state item pairs one window and one of the three phrasings with a readings paragraph and a rationale written by rules fitted on the training split.
Items whose readings disagree with the label are weighted 0.3.
The readings are the model's own estimates, never sensor values.
HR and RR on MCD-rPPG and EMPD come from two models cross-fitted on two folds, each reading the fold it was not trained on.
Sensor values label only the auxiliary heart-rate trend and level questions (MCD-rPPG and UBFC-Phys) and never enter a prompt.

\section{Ablations and controls}
\label{sec:suppl:ablation}

\subsection{Removing an input}
\label{sec:suppl:ablation:remove}

Each physiological token sums three projected parts: the pixel pathway, skin color and upper-body motion.
Removing a part replaces it with a learned missing-part vector.
During training, every part of every sample is removed this way with probability 0.1, so each removal at inference gives the model an input it has seen.
Removing the whole stream replaces it with the no-signal token, and removing DINO drops its tokens.
All conditions use the same trained model on the 3{,}241 physiological lite items (\tabref{tab:intervention}).

Removing the pathway changes 93\% of the HR answers.
Paired over subjects, it raises the HR error by 18.9 [15.7, 22.2]\bpm on UBFC-rPPG, 9.2 [5.7, 13.2] on PURE and 7.6 [6.8, 8.5] on VitalVideo.
Removing the motion changes 90\% of the RR answers and raises the RR error by 2.5 [1.9, 3.1]\brpm on COHFACE and 3.8 [2.7, 5.1] on SUMS.
Removing skin color costs 0.85 [0.03, 1.81]\bpm on PURE and 0.49 [0.03, 1.00] on VitalVideo, and its intervals span zero on the other test sets.
On COHFACE, where the pathway alone reads 11.9\bpm, removing DINO costs as much as removing the pathway (10.32 and 10.35\bpm), so on compressed video the answer also draws on the frames.
SpO$_2$ MAE beats the constant predictor at $r=-0.01$; removing one physiological part changes it by at most 0.06 and DINO by up to 0.87, so the gain comes from appearance.

\subsection{Retraining}
\label{sec:suppl:ablation:retrain}
\begin{table*}[t]
  \caption{\textbf{Retraining \method.} E5: no physiological stream. Encoder LoRA: E5 with rank-16 LoRA in every encoder block. + projector: the projector also trained. E12: the stream computed from the VLMs' 60 frames. Brackets: paired change against \method, 95\% subject bootstrap. pathway: the frozen pathway read on the E12 frames.}
  \label{tab:retrain}
  \centering
  \scriptsize
  \setlength{\tabcolsep}{6pt}
  \begin{fptab}[w]
  \begin{tabular}{@{}l r r r r r r r@{}}
    \toprule
    Test set & \method & no stream (E5) & no stream, encoder LoRA & + projector & VLM frames (E12) & pathway & const. \\
    \midrule
    \multicolumn{8}{@{}l}{\emph{HR (\bpm), subject-macro MAE}} \\
    UBFC-rPPG & 1.88 & 22.74 [$+17.31$, $+24.71$] & 22.23 [$+16.78$, $+24.19$] & 25.18 [$+19.41$, $+27.28$] & 9.74 [$+4.91$, $+11.33$] & 0.81 & 19.72 \\
    PURE & 2.45 & 18.85 [$+11.51$, $+21.52$] & 16.22 [$+8.47$, $+20.65$] & 17.49 [$+9.65$, $+20.87$] & 5.88 [$+0.28$, $+8.41$] & 1.65 & 22.37 \\
    VitalVideo & 2.27 & 12.03 [$+8.82$, $+10.73$] & 11.20 [$+8.01$, $+9.89$] & 10.99 [$+7.87$, $+9.59$] & 3.69 [$+0.79$, $+2.10$] & 5.41 & 12.50 \\
    COHFACE & 7.70 & 13.02 [$+3.25$, $+7.56$] & 11.51 [$+1.94$, $+5.90$] & 9.72 [$+0.64$, $+3.41$] & 7.76 [$-1.06$, $+1.19$] & 12.21 & 14.02 \\
    MMPD & 10.02 & 13.88 [$+2.11$, $+5.57$] & 12.48 [$+1.04$, $+3.89$] & 13.45 [$+1.89$, $+4.96$] & 11.54 [$+0.01$, $+3.04$] & 19.71 & 12.56 \\
    \multicolumn{8}{@{}l}{\emph{RR (\brpm), subject-macro MAE}} \\
    COHFACE & 1.34 & 5.61 [$+3.28$, $+5.15$] & 4.57 [$+2.66$, $+3.81$] & 5.93 [$+3.80$, $+5.42$] & 2.49 [$+0.53$, $+1.92$] & -- & 7.18 \\
    SUMS & 0.77 & 4.54 [$+2.60$, $+5.03$] & 4.69 [$+2.52$, $+5.46$] & 4.49 [$+2.51$, $+5.04$] & 1.84 [$+0.21$, $+2.28$] & -- & 4.21 \\
    \bottomrule
  \end{tabular}
  \end{fptab}
\end{table*}

\tabref{tab:retrain} compares \method with four variants trained on the same data, for the same number of steps and with the same seed.
Without the physiological stream (E5), the mean HR error is 16.1\bpm against 16.2 for the constant predictor, and RR 5.1 against 5.7\brpm.
Emotion, gaze and eye state stay nearly unchanged, except eye state on ZJU-Eyeblink (0.869 to 0.823).
Adding rank-16 LoRA to every block of the vision encoder of E5 leaves them at 14.7\bpm and 4.6\brpm.
The encoder LoRA does learn, since the angular gaze error on ColumbiaGaze falls from $13.59^\circ$ to $8.36^\circ$.
Training the projector as well gives 15.4\bpm and 5.2\brpm, with $r$ at most 0.30 on any test set.
These variants fit the language model, the vision encoder and the projector on the same heart-rate, SpO$_2$ and RR labels.
They are a far more flexible readout than the linear probes of \secref{sec:analysis}, and they reach the same conclusion.

With the stream computed only from the 60 frames that the VLMs receive (E12), both errors stay well below the constant predictor.
The frozen pathway reads these frames at 0.81\bpm on UBFC-rPPG and 1.65\bpm on PURE.
These frames carry the pulse; VLMs lack the operation to read it.

\subsection{Reading the same frames}
\label{sec:suppl:ablation:frames}

\tabref{tab:specialists} scores 75 rPPG runs on the 60 face frames of the main setting.
Seven are training-free methods and 68 are deep models, and a deep run is counted only on datasets it was not trained on.
The specialists read these 60 frames and \method its source video; E12 (\secref{sec:suppl:ablation:retrain}) gives \method the 60 frames alone.
Training-free methods read UBFC-rPPG and PURE from these frames, and deep specialists also read VitalVideo and COHFACE.
MMPD, with motion and lighting changes, stays hard for every method.
\method's MAE is within the deep specialists' range and below their best on VitalVideo and MMPD.

\begin{wraptable}{r}{275pt}

  \caption{\textbf{rPPG specialists on the main-setting face frames}, resized to $72\times72$ and interpolated to 30\,Hz. Subject-macro MAE in \bpm, lite split. A deep run counts only on datasets it was not trained on.}
  \label{tab:specialists}
  \centering
  \scriptsize
  \setlength{\tabcolsep}{2pt}
  \begin{fptab}[n]
  \begin{tabular}{@{}l r r r r r r r@{}}
    \toprule
    & training-free & \multicolumn{4}{c}{deep specialists} & & \\
    \cmidrule(lr){2-2}\cmidrule(lr){3-6}
    Test set & best ($r$) & runs & best & median & best $r$ & \method\ ($r$) & const. \\
    \midrule
    UBFC-rPPG & 3.45 (0.88) & 47 & 1.13 & 1.95 & 1.00 & 1.88 (0.94) & 19.72 \\
    PURE & 5.19 (0.79) & 51 & 1.31 & 4.84 & 0.98 & 2.45 (0.93) & 22.37 \\
    VitalVideo & 20.64 (0.27) & 68 & 3.17 & 10.88 & 0.77 & 2.27 (0.93) & 12.50 \\
    COHFACE & 11.69 (0.27) & 67 & 3.85 & 12.37 & 0.77 & 7.70 (0.52) & 14.02 \\
    MMPD & 15.67 (0.10) & 66 & 10.86 & 15.14 & 0.44 & 10.02 (0.39) & 12.56 \\
    \bottomrule
  \end{tabular}
  \end{fptab}
  \vspace{8pt}

  \caption{\textbf{The answer of \method\ against its frozen pathway alone.} Subject-macro MAE in \bpm\ and Pearson $r$ on the same lite-split items.}
  \label{tab:readout}
  \centering
  \scriptsize
  \setlength{\tabcolsep}{2.2pt}
  \begin{fptab}[n]
  \begin{tabular}{@{}l l r r r r r r@{}}
    \toprule
    & & \multicolumn{5}{c}{HR on the held-out corpora} & \\
    \cmidrule(lr){3-7}
    Readout & & UBFC & PURE & VitalV. & COHF. & MMPD & mean \\
    \midrule
    \method answer & MAE & 1.88 & 2.45 & 2.27 & 7.70 & 10.02 & 4.86 \\
     & $r$ & 0.94 & 0.93 & 0.93 & 0.52 & 0.39 & 0.74 \\
    frozen pathway alone & MAE & 0.58 & 0.39 & 3.01 & 11.90 & 12.94 & 5.76 \\
     & $r$ & 1.00 & 1.00 & 0.79 & 0.30 & 0.33 & 0.68 \\
    \midrule
    constant predictor & MAE & 19.72 & 22.37 & 12.50 & 14.02 & 12.56 & 16.23 \\
    \bottomrule
  \end{tabular}
  \end{fptab}
\end{wraptable}

\tabref{tab:readout} compares the answer of \method with the frozen pathway read on its own.
The pathway is more precise on the two still corpora, UBFC-rPPG and PURE.
It is less precise on the three corpora with compression, motion or lighting change, and on MMPD it is worse than the constant predictor.
Combining the pathway with skin color, motion and the frames gives the lower mean error, 4.9 against 5.8\bpm.
The answer gives up 1.3--2.1\bpm on still video and gains 0.7--4.2\bpm on the three harder corpora.

\subsection{Readings and states}
\label{sec:suppl:ablation:states}

\begin{table}[t]
  \caption{\textbf{Changing the readings given to \method\ (MMPD, recent exercise).} Same weights and frames. Balanced accuracy over three phrasings, and paired change against its own readings (95\% subject bootstrap). Bottom: a leave-one-subject-out threshold on the mean HR.}
  \label{tab:state-controls}
  \centering
  \scriptsize
  \setlength{\tabcolsep}{3pt}
  \begin{fptab}[n]
  \begin{tabular}{@{}l r r@{}}
    \toprule
    Readings in the prompt & BA & paired change \\
    \midrule
    own readings & 0.609 & -- \\
    no readings & 0.484 & $-0.125$ [$-0.172$, $-0.075$] \\
    shuffled across windows & 0.497 & $-0.112$ [$-0.179$, $-0.045$] \\
    fixed readings (HR 81, RR 19) & 0.492 & $-0.116$ [$-0.159$, $-0.072$] \\
    POS HR & 0.591 & $-0.018$ [$-0.060$, $+0.024$] \\
    frozen-pathway HR & 0.667 & $+0.059$ [$+0.022$, $+0.094$] \\
    sensor HR & 0.728 & $+0.119$ [$+0.082$, $+0.158$] \\
    \addlinespace[2pt]
    E5, its own readings & 0.495 & $-0.114$ [$-0.163$, $-0.064$] \\
    \midrule
    \multicolumn{3}{@{}l}{\emph{Threshold on the mean HR alone, no model}} \\
    sensor HR (635 windows) & 0.673 & \\
    frozen pathway (635) & 0.619 & \\
    POS (635) & 0.607 & \\
    \method's own readings (660) & 0.573 & \\
    E5's own readings (660) & 0.515 & \\
    \bottomrule
  \end{tabular}
  \end{fptab}
\end{table}

\tabref{tab:state-controls} changes only the readings paragraph and keeps the weights and frames of \method.
Removing the readings, shuffling them across windows or setting them to the training median returns recent exercise to chance.
Better heart-rate readings raise the score, to 0.667 with the frozen pathway and 0.728 with the sensor.
Given the pathway readings, \method reaches 0.667, while Qwen3.8-27B given the same readings reaches 0.561 (\tabref{tab:exp-a}).
The model's own readings separate the two conditions by 5.5\bpm, against 16\bpm for the sensor.
For each HR source, the model beats a threshold on the same readings: 0.609 against 0.573 with its own, 0.667 against 0.619 with the pathway's and 0.728 against 0.673 with the sensor's.
The remaining gap lies in its HR estimates.

E5, retrained on the same data without the physiological stream, answers the state questions in the same two steps.
Its heart-rate readings separate the two conditions by $-0.7$\bpm, and it falls to 0.495 on recent exercise, $-0.114$ [$-0.163$, $-0.064$] against \method.
On the four test sets that depend on gaze and eye behavior, every paired interval includes zero.
The stream therefore changes only the state that depends on the heart rate.

\section{Limitations, release and ethics}
\label{sec:suppl:release}

\paragraph{SpO$_2$.}
SpO$_2$ is the observability boundary of the benchmark.
No method we ran follows the oximeter.
Across the three SpO$_2$ test sets, the best general VLM reaches a mean $r$ of 0.14 and \method $-0.01$.
This matches \secref{sec:analysis}, where a one-point change in oxygen saturation barely changes the ratios of broadband RGB channels.

\paragraph{Skin type.}
Heart-rate error is higher for subjects with skin types IV to VI, as reported for camera-based pulse measurement~\cite{nowara2020meta}.
\method is worse for these subjects by 4.2 [2.3, 6.4]\bpm on VitalVideo and 5.8 [2.0, 9.9]\bpm on MMPD.
On both test sets, its frozen pathway and the best deep specialist not trained on the corpus show larger gaps, between 6.2 and 9.2\bpm.
On COHFACE and UBFC-rPPG, the interval for \method includes zero.

\paragraph{Scope of the probes.}
The internal probes cover five open VLMs and five rPPG specialists, and the frame perturbations cover five VLMs from four encoder families.
Proprietary models expose no internals and are tested through their answers.
All decoders and read-outs are linear.
The same decoder reads HR at 0.83--0.86 from the vision embedding of every VLM, so it finds the pulse wherever the pulse is linearly present.

\paragraph{Release.}
We release the benchmark index, annotations and evaluation code; the model will be released later.
Raw videos stay under each source's license and are not redistributed.
DMD is licensed CC BY-NC-ND 4.0, so we release only its window index.
Evaluating proprietary models sends face frames to external services, and we checked before doing so that the license of each of the 21 test datasets allows this use.

\paragraph{Use.}
Reading a person's physiology from video without contact can also serve surveillance.
We release our code under Apache-2.0 and our newly trained modules under CC BY-NC 4.0 for non-commercial use.
Qwen3-VL~\cite{bai2025qwen3vl} and DINOv3~\cite{simeoni2025dinov3} retain their original licenses.

\clearpage
\begin{table*}[t]
  \caption{\textbf{The 31 general VLMs.} Open-weight models run locally with vLLM, proprietary models through their APIs. HR and SpO$_2$ frames are $224\times224$ face crops, and RR and state frames show the upper body with a 448-pixel long side.}
  \label{tab:models}
  \centering
  \scriptsize
  \setlength{\tabcolsep}{5pt}
  \begin{fptab}[w]
  \begin{tabular}{@{}l l l l r@{}}
    \toprule
    Model & Access & Weights or API version & Thinking & max tokens (off / on) \\
    \midrule
    Gemini-3.8-Flash & API & \texttt{gemini-3.8-flash} & off & 1,024 \\
    Gemini-4-Argon & API & \texttt{gemini-4-argon} & off & 1,024 \\
    Kimi-K3.1-Pro & API & \texttt{kimi-k3.1-pro} & always on & 4,096 \\
    Qwen3.8-Max & API & \texttt{qwen3.8-max} & off & 1,024 \\
    Seed-2.1-Pro & API & \texttt{doubao-seed-2-1-pro-260628} & off & 1,024 \\
    DeepSeek-V4.1-Flash & local & \texttt{deepseek-ai/DeepSeek-V4.1-Flash} & off, on & 1,024 / 32,768 \\
    InternVL3-14B & local & \texttt{OpenGVLab/InternVL3-14B} & off & 1,024 \\
    InternVL3-38B & local & \texttt{OpenGVLab/InternVL3-38B} & off & 1,024 \\
    InternVL3-78B & local & \texttt{OpenGVLab/InternVL3-78B} & off & 1,024 \\
    InternVL3-8B & local & \texttt{OpenGVLab/InternVL3-8B} & off & 1,024 \\
    InternVL3.5-14B & local & \texttt{OpenGVLab/InternVL3\_5-14B} & off, on & 1,024 / 16,000 \\
    InternVL3.5-241B-A28B & local & \texttt{OpenGVLab/InternVL3\_5-241B-A28B} & off, on & 1,024 / 16,000 \\
    InternVL3.5-30B-A3B & local & \texttt{OpenGVLab/InternVL3\_5-30B-A3B} & off, on & 1,024 / 16,000 \\
    InternVL3.5-38B & local & \texttt{OpenGVLab/InternVL3\_5-38B} & off, on & 1,024 / 16,000 \\
    InternVL3.5-8B & local & \texttt{OpenGVLab/InternVL3\_5-8B} & off, on & 1,024 / 16,000 \\
    Keye-VL-2.0-30B-A3B & local & \texttt{Kwai-Keye/Keye-VL-2.0-30B-A3B} & always on & 16,384 \\
    LLaVA-OneVision-2-8B & local & \texttt{lmms-lab-encoder/LLaVA-OneVision-2-8B-Instruct} & off & 1,024 \\
    MiniCPM-V-4.7-35B-A3B & local & \texttt{OpenBMB/MiniCPM-V-4.7-35B-A3B} & off, on & 1,024 / 32,768 \\
    Molmo2-8B & local & \texttt{allenai/Molmo2-8B} & off & 1,024 \\
    Qwen3-VL-2B & local & \texttt{Qwen/Qwen3-VL-2B-Instruct} & off & 1,024 \\
    Qwen3-VL-30B-A3B & local & \texttt{Qwen/Qwen3-VL-30B-A3B-Instruct} & off & 1,024 \\
    Qwen3-VL-8B & local & \texttt{Qwen/Qwen3-VL-8B-Instruct} & off & 1,024 \\
    Qwen3.5-122B-A10B & local & \texttt{Qwen/Qwen3.5-122B-A10B} & off, on & 1,024 / 32,768 \\
    Qwen3.5-27B & local & \texttt{Qwen/Qwen3.5-27B} & off, on & 1,024 / 32,768 \\
    Qwen3.5-2B & local & \texttt{Qwen/Qwen3.5-2B} & off & 4,096 \\
    Qwen3.5-397B-A17B & local & \texttt{Qwen/Qwen3.5-397B-A17B} & off, on & 1,024 / 32,768 \\
    Qwen3.5-9B & local & \texttt{Qwen/Qwen3.5-9B} & off, on & 1,024 / 32,768 \\
    Qwen3.6-27B & local & \texttt{Qwen/Qwen3.6-27B} & off, on & 1,024 / 32,768 \\
    Qwen3.6-35B-A3B & local & \texttt{Qwen/Qwen3.6-35B-A3B} & off, on & 1,024 / 32,768 \\
    Qwen3.8-27B & local & \texttt{Qwen/Qwen3.8-27B} & off, on & 1,024 / 32,768 \\
    Skywork-R1V2-38B~\cite{wang2025skywork} & local & \texttt{Skywork/Skywork-R1V2-38B} & always on & 16,384 \\
    \bottomrule
  \end{tabular}
  \end{fptab}
\end{table*}

\begin{figure*}[t]
  \centering\scriptsize
  \begin{minipage}[t]{0.49\linewidth}
\begin{verbatim}
System prompt (all requests)
  You are an offline video assistant. Answer using
  the supplied frames and dialogue. Timestamps are
  relative to this video.
Frame header (physiology and states)
  <{t} seconds>   before each frame

Heart rate
  You are given {n} frames sampled at {fps} frames
  per second from a {d}-second video showing a
  person's face; each frame is preceded by its
  timestamp.
  Estimate the person's average heart rate over the
  entire video clip using only visually observable
  information contained in the video.
  This is a video-based research estimate, not a
  medical measurement or diagnosis.
  Output only one valid JSON object matching this
  abstract schema:
  {"hr_mean_bpm": NUMBER}
  Requirements:
  - Replace NUMBER with a finite JSON number in
    beats per minute.
  - The word NUMBER is not an output value.
  - Return one estimate for the entire video clip.
  - Estimate the value independently from the
    current video.
  - Do not output a range, respiratory rate, SpO2,
    blood pressure, emotion, arousal, gaze,
    confidence, explanations, evidence, Markdown,
    or additional fields.
Respiration rate, SpO2: same template with "average
  respiratory rate" (resp_rate_per_min, breaths per
  minute) or "average peripheral oxygen saturation"
  (spo2_mean_percent, a percentage).

Emotion (no timestamps)
  You are given {n} frames sampled from a video clip
  of a person.
  Based only on visually observable information in
  the video, select the single emotion that best
  describes the person's visible emotional
  expression over the entire video clip.
  Choose exactly ONE label from this list:
  {options}
  Do not infer personality, intention, internal
  physiological state, or information that cannot
  be directly observed from the video.
  Output only one valid JSON object matching this
  schema: {"emotion": "EMOTION_LABEL"}
\end{verbatim}
  \end{minipage}\hfill
  \begin{minipage}[t]{0.49\linewidth}
\begin{verbatim}
Gaze (one image)
  You are given one image showing a person's face.
  Based only on the visually observable eye
  direction, head orientation, and facial
  orientation in the image, identify the single
  gaze region in which the person appears to look.
  Choose exactly ONE label from this list:
  {options}
  The direction labels refer to locations in the
  displayed image coordinate system, not the
  person's anatomical left and right.
  Output only one valid JSON object matching this
  schema: {"dominant_gaze_region": "GAZE_REGION"}

Eye state (one image)
  You are given one image showing a person's face.
  Based only on visually observable information in
  the image, identify the person's eye state.
  Choose exactly ONE label from this list:
  {options}
  Output only one valid JSON object matching this
  schema: {"eye_state": "EYE_STATE"}

State question (recent exercise, default phrasing)
  You are given {n} frames from a {d}-second video
  of one person; each frame is preceded by its
  timestamp in seconds.
  Based only on visually observable information in
  the video, decide whether the video was recorded
  before exercise or after exercise.
  Choose exactly ONE label from this list:
  {options}
  First state the visible evidence in one or two
  sentences. Then output one valid JSON object
  matching this schema: {"exercise_phase": "LABEL"}
  Requirements:
  - LABEL must be exactly one label from the
    provided list.
  - Output the JSON object last, on a line of its
    own.
  - Do not output confidence, Markdown around the
    JSON, or additional fields.
Reversed: the options in reverse order.
Direct: "Output only one valid JSON object ..." and
  "Do not output confidence, explanations, evidence,
  Markdown, or additional fields."
Other states change the decision sentence and key:
  "decide how alert the person looks."
  "decide whether the person is engaged in the
   current activity or distracted from it."
  "decide whether the driver's attention is on the
   road or away from it."

Signal questions end with a task-specific
"Requirements" list as for heart rate.
\end{verbatim}
  \end{minipage}
  \caption{\textbf{Prompt templates.} \{n\}: number of frames; \{d\}: clip length in seconds; \{fps\}: \{n\}/\{d\}; \{options\}: the labels of the test set, one per line.}
  \label{fig:prompts}
\end{figure*}
\begin{table*}[t]
  \caption{\textbf{Signal perception of all 31 general VLMs.} Task means with 95\% intervals, lite split. $r$: mean Pearson correlation over the test sets whose answers vary. $^{\S}$Thinking cannot be turned off.}
  \label{tab:percfull}
  \centering
  \scriptsize
  \setlength{\tabcolsep}{4pt}
  \begin{fptab}[w]
  \begin{tabular}{@{}l ccc ccc@{}}
    \toprule
    Model & Emotion UAR & Eye BA & Gaze recall & HR MAE ($r$) & SpO$_2$ MAE ($r$) & RR MAE ($r$) \\
    \midrule
    Seed-2.1-Pro & 0.469\,$\pm$0.022 & 0.741\,$\pm$0.023 & 0.186\,$\pm$0.018 & 16.81\,$\pm$2.11 (+0.04) & 2.18\,$\pm$0.30 (+0.06) & 5.67\,$\pm$1.07 (+0.10) \\
    Gemini-3.8-Flash & 0.518\,$\pm$0.023 & 0.882\,$\pm$0.016 & 0.321\,$\pm$0.020 & 14.97\,$\pm$2.05 (+0.17) & 2.12\,$\pm$0.30 (+0.14) & 5.67\,$\pm$1.05 (+0.17) \\
    Gemini-4-Argon & 0.532\,$\pm$0.022 & 0.896\,$\pm$0.018 & 0.401\,$\pm$0.023 & 17.06\,$\pm$1.41 (+0.17) & 2.21\,$\pm$0.20 (+0.05) & 5.58\,$\pm$0.86 (+0.12) \\
    Qwen3.8-Max & 0.488\,$\pm$0.023 & 0.838\,$\pm$0.014 & 0.319\,$\pm$0.021 & 15.91\,$\pm$2.20 (+0.05) & 2.09\,$\pm$0.23 (+0.05) & 5.90\,$\pm$1.19 (+0.06) \\
    Kimi-K3.1-Pro$^{\S}$ & 0.496\,$\pm$0.019 & 0.781\,$\pm$0.023 & 0.212\,$\pm$0.017 & 15.68\,$\pm$2.22 (+0.09) & 2.09\,$\pm$0.26 (+0.02) & 6.15\,$\pm$1.10 (+0.04) \\
    Qwen3-VL-2B & 0.374\,$\pm$0.018 & 0.725\,$\pm$0.016 & 0.153\,$\pm$0.016 & 20.00\,$\pm$2.34 (-0.03) & 2.36\,$\pm$0.26 (-0.03) & 6.73\,$\pm$1.15 (+0.02) \\
    Qwen3-VL-8B & 0.387\,$\pm$0.019 & 0.802\,$\pm$0.013 & 0.177\,$\pm$0.011 & 18.46\,$\pm$2.31 (+0.09) & 2.28\,$\pm$0.19 (-0.05) & 6.85\,$\pm$1.15 (const.) \\
    Qwen3-VL-30B-A3B & 0.430\,$\pm$0.021 & 0.791\,$\pm$0.013 & 0.181\,$\pm$0.015 & 17.00\,$\pm$2.23 (+0.00) & 2.19\,$\pm$0.32 (const.) & 6.68\,$\pm$1.11 (+0.10) \\
    Qwen3.5-2B & 0.385\,$\pm$0.019 & 0.713\,$\pm$0.025 & 0.091\,$\pm$0.013 & 15.71\,$\pm$2.09 (+0.02) & 3.89\,$\pm$0.79 (-0.04) & 6.43\,$\pm$1.09 (-0.02) \\
    Qwen3.5-9B & 0.402\,$\pm$0.018 & 0.802\,$\pm$0.010 & 0.209\,$\pm$0.014 & 16.11\,$\pm$2.18 (+0.01) & 2.30\,$\pm$0.33 (+0.00) & 6.10\,$\pm$1.10 (+0.07) \\
    Qwen3.5-27B & 0.453\,$\pm$0.019 & 0.810\,$\pm$0.012 & 0.233\,$\pm$0.018 & 16.45\,$\pm$2.19 (+0.08) & 2.18\,$\pm$0.32 (-0.02) & 6.64\,$\pm$1.10 (+0.10) \\
    Qwen3.5-122B-A10B & 0.447\,$\pm$0.020 & 0.827\,$\pm$0.014 & 0.214\,$\pm$0.016 & 16.29\,$\pm$2.19 (+0.07) & 2.10\,$\pm$0.24 (+0.05) & 6.76\,$\pm$1.17 (+0.03) \\
    Qwen3.5-397B-A17B & 0.464\,$\pm$0.021 & 0.831\,$\pm$0.018 & 0.230\,$\pm$0.017 & 15.70\,$\pm$2.15 (+0.10) & 1.97\,$\pm$0.21 (+0.11) & 6.00\,$\pm$1.26 (+0.05) \\
    Qwen3.6-27B & 0.452\,$\pm$0.019 & 0.829\,$\pm$0.015 & 0.236\,$\pm$0.019 & 17.18\,$\pm$2.24 (+0.03) & 2.12\,$\pm$0.25 (+0.04) & 5.97\,$\pm$1.20 (+0.02) \\
    Qwen3.6-35B-A3B & 0.413\,$\pm$0.018 & 0.794\,$\pm$0.013 & 0.197\,$\pm$0.014 & 18.52\,$\pm$2.10 (+0.04) & 2.16\,$\pm$0.22 (+0.02) & 5.79\,$\pm$1.08 (+0.08) \\
    Qwen3.8-27B & 0.437\,$\pm$0.018 & 0.817\,$\pm$0.017 & 0.223\,$\pm$0.016 & 15.92\,$\pm$2.17 (+0.05) & 2.04\,$\pm$0.21 (+0.11) & 5.58\,$\pm$1.08 (+0.13) \\
    InternVL3-8B & 0.425\,$\pm$0.021 & 0.793\,$\pm$0.023 & 0.157\,$\pm$0.010 & 17.74\,$\pm$2.25 (+0.02) & 2.54\,$\pm$0.20 (+0.02) & 6.74\,$\pm$1.19 (-0.02) \\
    InternVL3-14B & 0.384\,$\pm$0.018 & 0.777\,$\pm$0.013 & 0.183\,$\pm$0.014 & 16.91\,$\pm$2.14 (+0.05) & 2.29\,$\pm$0.18 (-0.00) & 6.72\,$\pm$1.10 (+0.02) \\
    InternVL3-38B & 0.413\,$\pm$0.020 & 0.800\,$\pm$0.020 & 0.218\,$\pm$0.017 & 18.23\,$\pm$2.28 (+0.06) & 2.22\,$\pm$0.19 (+0.07) & 6.47\,$\pm$1.10 (+0.07) \\
    InternVL3-78B & 0.415\,$\pm$0.021 & 0.844\,$\pm$0.017 & 0.232\,$\pm$0.017 & 18.39\,$\pm$2.01 (+0.02) & 2.39\,$\pm$0.24 (-0.01) & 6.58\,$\pm$1.05 (+0.05) \\
    InternVL3.5-8B & 0.379\,$\pm$0.018 & 0.791\,$\pm$0.022 & 0.156\,$\pm$0.012 & 17.79\,$\pm$2.11 (+0.03) & 2.48\,$\pm$0.22 (+0.01) & 6.92\,$\pm$1.23 (+0.08) \\
    InternVL3.5-14B & 0.434\,$\pm$0.020 & 0.754\,$\pm$0.014 & 0.186\,$\pm$0.014 & 17.84\,$\pm$2.18 (+0.01) & 2.43\,$\pm$0.22 (+0.04) & 7.81\,$\pm$0.96 (-0.02) \\
    InternVL3.5-30B-A3B & 0.421\,$\pm$0.018 & 0.784\,$\pm$0.017 & 0.169\,$\pm$0.013 & 17.62\,$\pm$2.27 (-0.04) & 2.43\,$\pm$0.21 (-0.02) & 6.75\,$\pm$1.13 (+0.00) \\
    InternVL3.5-38B & 0.411\,$\pm$0.019 & 0.776\,$\pm$0.017 & 0.189\,$\pm$0.014 & 16.52\,$\pm$2.23 (+0.05) & 2.26\,$\pm$0.22 (+0.01) & 5.66\,$\pm$1.07 (-0.06) \\
    InternVL3.5-241B-A28B & 0.429\,$\pm$0.019 & 0.856\,$\pm$0.020 & 0.209\,$\pm$0.015 & 16.49\,$\pm$2.11 (+0.03) & 2.07\,$\pm$0.15 (+0.08) & 5.92\,$\pm$1.02 (-0.08) \\
    Keye-VL-2.0-30B-A3B$^{\S}$ & 0.375\,$\pm$0.015 & 0.808\,$\pm$0.012 & 0.208\,$\pm$0.016 & 16.08\,$\pm$2.22 (+0.03) & 2.18\,$\pm$0.32 (+0.01) & 5.87\,$\pm$1.12 (-0.03) \\
    LLaVA-OneVision-2-8B & 0.380\,$\pm$0.016 & 0.806\,$\pm$0.021 & 0.177\,$\pm$0.011 & 20.09\,$\pm$2.41 (+0.04) & 2.19\,$\pm$0.32 (const.) & 10.06\,$\pm$1.23 (+0.04) \\
    Molmo2-8B & 0.361\,$\pm$0.018 & 0.803\,$\pm$0.010 & 0.227\,$\pm$0.016 & 15.91\,$\pm$2.22 (const.) & 2.10\,$\pm$0.27 (+0.03) & 6.86\,$\pm$1.15 (-0.02) \\
    MiniCPM-V-4.7-35B-A3B & 0.416\,$\pm$0.019 & 0.781\,$\pm$0.012 & 0.211\,$\pm$0.016 & 15.67\,$\pm$2.19 (+0.11) & 2.15\,$\pm$0.24 (-0.01) & 5.20\,$\pm$1.03 (+0.15) \\
    DeepSeek-V4.1-Flash & 0.418\,$\pm$0.018 & 0.798\,$\pm$0.015 & 0.217\,$\pm$0.018 & 16.07\,$\pm$2.19 (+0.00) & 2.07\,$\pm$0.28 (+0.06) & 6.51\,$\pm$1.20 (+0.03) \\
    Skywork-R1V2-38B$^{\S}$ & 0.316\,$\pm$0.018 & 0.760\,$\pm$0.027 & 0.168\,$\pm$0.014 & 15.93\,$\pm$2.20 (+0.08) & 2.25\,$\pm$0.21 (-0.09) & 6.09\,$\pm$1.11 (+0.02) \\
    \midrule
    constant & 0.138 & 0.500 & 0.125 & 16.23 & 1.93 & 5.69 \\
    \bottomrule
  \end{tabular}
  \end{fptab}
\end{table*}

\begin{table*}[t]
  \caption{\textbf{State recognition of all 45 runs.} Balanced accuracy over three phrasings $\pm$ half the 95\% subject-bootstrap interval, which is asymmetric. \underline{Underlined}: lower end of the interval above chance. $\dagger$: thinking on. $^{\S}$: thinking always on. Official DAiSEE is a shortcut audit and not part of Attention.}
  \label{tab:statefull}
  \centering
  \scriptsize
  \setlength{\tabcolsep}{3pt}
  \begin{fptab}[w]
  \begin{tabular}{@{}l ccc ccc c c@{}}
    \toprule
    & \multicolumn{3}{c}{Attention} & \multicolumn{3}{c}{Drowsiness} & \makecell{Recent\\exercise} & \makecell{DAiSEE\\official} \\
    \cmidrule(lr){2-4}\cmidrule(lr){5-7}
    Model & DMD & \makecell{DAiSEE\\balanced} & category & UTA-RLDD & DROZY & category & MMPD & (audit) \\
    \midrule
    Seed-2.1-Pro & \underline{0.684\,$\pm$0.063} & \underline{0.540\,$\pm$0.037} & \underline{0.612\,$\pm$0.037} & 0.409\,$\pm$0.094 & 0.431\,$\pm$0.107 & \underline{0.420\,$\pm$0.069} & 0.517\,$\pm$0.020 & \underline{0.622\,$\pm$0.045} \\
    Qwen3.8-Max & \underline{0.655\,$\pm$0.053} & 0.517\,$\pm$0.024 & \underline{0.586\,$\pm$0.026} & \underline{0.453\,$\pm$0.074} & 0.462\,$\pm$0.150 & \underline{0.458\,$\pm$0.083} & 0.505\,$\pm$0.028 & \underline{0.656\,$\pm$0.079} \\
    Gemini-3.8-Flash & 0.553\,$\pm$0.068 & 0.506\,$\pm$0.031 & 0.530\,$\pm$0.031 & 0.387\,$\pm$0.065 & 0.388\,$\pm$0.093 & 0.387\,$\pm$0.058 & 0.453\,$\pm$0.029 & 0.532\,$\pm$0.038 \\
    Gemini-4-Argon & 0.695\,$\pm$0.217 & \underline{0.530\,$\pm$0.021} & 0.613\,$\pm$0.105 & \underline{0.444\,$\pm$0.075} & \underline{0.455\,$\pm$0.084} & \underline{0.450\,$\pm$0.052} & 0.392\,$\pm$0.034 & \underline{0.543\,$\pm$0.030} \\
    Kimi-K3.1-Pro$^{\S}$ & \underline{0.810\,$\pm$0.070} & 0.511\,$\pm$0.035 & \underline{0.661\,$\pm$0.036} & 0.391\,$\pm$0.060 & 0.321\,$\pm$0.065 & 0.356\,$\pm$0.042 & 0.468\,$\pm$0.021 & \underline{0.592\,$\pm$0.074} \\
    DeepSeek-V4.1-Flash & \underline{0.606\,$\pm$0.050} & 0.530\,$\pm$0.046 & \underline{0.568\,$\pm$0.033} & \underline{0.410\,$\pm$0.067} & 0.346\,$\pm$0.100 & 0.378\,$\pm$0.058 & 0.465\,$\pm$0.021 & \underline{0.637\,$\pm$0.066} \\
    DeepSeek-V4.1-Flash\,$\dagger$ & \underline{0.641\,$\pm$0.057} & 0.515\,$\pm$0.039 & \underline{0.578\,$\pm$0.031} & \underline{0.422\,$\pm$0.054} & \underline{0.441\,$\pm$0.093} & \underline{0.432\,$\pm$0.053} & 0.490\,$\pm$0.028 & \underline{0.628\,$\pm$0.087} \\
    InternVL3-14B & \underline{0.544\,$\pm$0.013} & 0.542\,$\pm$0.036 & \underline{0.543\,$\pm$0.019} & 0.379\,$\pm$0.062 & 0.298\,$\pm$0.079 & 0.338\,$\pm$0.048 & 0.514\,$\pm$0.024 & \underline{0.557\,$\pm$0.033} \\
    InternVL3-38B & \underline{0.507\,$\pm$0.007} & 0.545\,$\pm$0.043 & \underline{0.526\,$\pm$0.022} & 0.402\,$\pm$0.074 & 0.394\,$\pm$0.088 & \underline{0.398\,$\pm$0.057} & 0.515\,$\pm$0.028 & \underline{0.655\,$\pm$0.063} \\
    InternVL3-78B & \underline{0.615\,$\pm$0.013} & 0.525\,$\pm$0.039 & \underline{0.570\,$\pm$0.019} & 0.356\,$\pm$0.064 & 0.427\,$\pm$0.095 & \underline{0.391\,$\pm$0.056} & \underline{0.527\,$\pm$0.026} & \underline{0.628\,$\pm$0.046} \\
    InternVL3-8B & \underline{0.556\,$\pm$0.021} & 0.496\,$\pm$0.040 & \underline{0.526\,$\pm$0.022} & 0.409\,$\pm$0.081 & 0.389\,$\pm$0.067 & \underline{0.399\,$\pm$0.054} & 0.505\,$\pm$0.013 & \underline{0.557\,$\pm$0.042} \\
    InternVL3.5-14B & \underline{0.643\,$\pm$0.011} & 0.542\,$\pm$0.034 & \underline{0.592\,$\pm$0.019} & \underline{0.447\,$\pm$0.034} & 0.376\,$\pm$0.069 & \underline{0.412\,$\pm$0.037} & 0.507\,$\pm$0.023 & \underline{0.584\,$\pm$0.047} \\
    InternVL3.5-14B\,$\dagger$ & \underline{0.658\,$\pm$0.031} & 0.506\,$\pm$0.024 & \underline{0.582\,$\pm$0.016} & \underline{0.424\,$\pm$0.038} & \underline{0.417\,$\pm$0.061} & \underline{0.420\,$\pm$0.036} & 0.491\,$\pm$0.017 & \underline{0.575\,$\pm$0.057} \\
    InternVL3.5-241B-A28B & \underline{0.605\,$\pm$0.021} & 0.523\,$\pm$0.043 & \underline{0.564\,$\pm$0.026} & \underline{0.454\,$\pm$0.090} & 0.386\,$\pm$0.084 & \underline{0.420\,$\pm$0.064} & 0.506\,$\pm$0.009 & \underline{0.611\,$\pm$0.061} \\
    InternVL3.5-241B-A28B\,$\dagger$ & \underline{0.643\,$\pm$0.012} & 0.500\,$\pm$0.040 & \underline{0.571\,$\pm$0.022} & \underline{0.474\,$\pm$0.077} & 0.380\,$\pm$0.103 & \underline{0.427\,$\pm$0.066} & 0.506\,$\pm$0.009 & \underline{0.603\,$\pm$0.072} \\
    InternVL3.5-30B-A3B & \underline{0.654\,$\pm$0.046} & 0.506\,$\pm$0.041 & \underline{0.580\,$\pm$0.030} & \underline{0.464\,$\pm$0.068} & \underline{0.459\,$\pm$0.107} & \underline{0.461\,$\pm$0.061} & 0.472\,$\pm$0.021 & \underline{0.600\,$\pm$0.057} \\
    InternVL3.5-30B-A3B\,$\dagger$ & \underline{0.741\,$\pm$0.058} & 0.521\,$\pm$0.033 & \underline{0.631\,$\pm$0.028} & \underline{0.440\,$\pm$0.049} & \underline{0.420\,$\pm$0.082} & \underline{0.430\,$\pm$0.049} & 0.494\,$\pm$0.018 & \underline{0.572\,$\pm$0.046} \\
    InternVL3.5-38B & \underline{0.597\,$\pm$0.045} & 0.508\,$\pm$0.051 & \underline{0.552\,$\pm$0.031} & 0.388\,$\pm$0.053 & \underline{0.464\,$\pm$0.075} & \underline{0.426\,$\pm$0.046} & 0.490\,$\pm$0.020 & \underline{0.621\,$\pm$0.060} \\
    InternVL3.5-38B\,$\dagger$ & \underline{0.624\,$\pm$0.020} & 0.525\,$\pm$0.028 & \underline{0.575\,$\pm$0.018} & 0.385\,$\pm$0.075 & 0.356\,$\pm$0.094 & 0.370\,$\pm$0.059 & 0.512\,$\pm$0.019 & \underline{0.626\,$\pm$0.060} \\
    InternVL3.5-8B & \underline{0.616\,$\pm$0.022} & 0.511\,$\pm$0.028 & \underline{0.564\,$\pm$0.016} & \underline{0.421\,$\pm$0.073} & 0.330\,$\pm$0.087 & 0.376\,$\pm$0.058 & 0.521\,$\pm$0.028 & \underline{0.584\,$\pm$0.061} \\
    InternVL3.5-8B\,$\dagger$ & \underline{0.654\,$\pm$0.030} & 0.511\,$\pm$0.040 & \underline{0.582\,$\pm$0.023} & \underline{0.414\,$\pm$0.060} & 0.390\,$\pm$0.110 & \underline{0.402\,$\pm$0.061} & 0.521\,$\pm$0.024 & \underline{0.573\,$\pm$0.048} \\
    Keye-VL-2.0-30B-A3B$^{\S}$ & \underline{0.567\,$\pm$0.026} & 0.511\,$\pm$0.052 & \underline{0.539\,$\pm$0.029} & \underline{0.486\,$\pm$0.080} & 0.400\,$\pm$0.103 & \underline{0.443\,$\pm$0.068} & 0.489\,$\pm$0.035 & \underline{0.605\,$\pm$0.045} \\
    LLaVA-OneVision-2-8B & \underline{0.568\,$\pm$0.007} & 0.515\,$\pm$0.031 & \underline{0.542\,$\pm$0.016} & \underline{0.398\,$\pm$0.058} & 0.377\,$\pm$0.068 & \underline{0.387\,$\pm$0.044} & 0.478\,$\pm$0.027 & \underline{0.558\,$\pm$0.032} \\
    MiniCPM-V-4.7-35B-A3B & \underline{0.586\,$\pm$0.029} & 0.509\,$\pm$0.050 & \underline{0.548\,$\pm$0.027} & \underline{0.485\,$\pm$0.077} & 0.426\,$\pm$0.127 & \underline{0.455\,$\pm$0.074} & 0.502\,$\pm$0.020 & \underline{0.629\,$\pm$0.082} \\
    MiniCPM-V-4.7-35B-A3B\,$\dagger$ & \underline{0.587\,$\pm$0.040} & 0.527\,$\pm$0.030 & \underline{0.557\,$\pm$0.022} & 0.404\,$\pm$0.072 & 0.380\,$\pm$0.084 & \underline{0.392\,$\pm$0.055} & 0.507\,$\pm$0.016 & \underline{0.642\,$\pm$0.070} \\
    Molmo2-8B & \underline{0.503\,$\pm$0.002} & 0.500\,$\pm$0.032 & 0.501\,$\pm$0.016 & \underline{0.372\,$\pm$0.038} & \underline{0.387\,$\pm$0.055} & \underline{0.379\,$\pm$0.034} & 0.514\,$\pm$0.023 & 0.515\,$\pm$0.023 \\
    Qwen3-VL-2B & \underline{0.576\,$\pm$0.022} & 0.491\,$\pm$0.044 & \underline{0.533\,$\pm$0.025} & \underline{0.407\,$\pm$0.069} & 0.373\,$\pm$0.108 & 0.390\,$\pm$0.062 & \underline{0.525\,$\pm$0.022} & \underline{0.560\,$\pm$0.043} \\
    Qwen3-VL-30B-A3B & \underline{0.547\,$\pm$0.013} & 0.534\,$\pm$0.041 & \underline{0.541\,$\pm$0.022} & \underline{0.464\,$\pm$0.085} & 0.333\,$\pm$0.106 & 0.398\,$\pm$0.068 & 0.476\,$\pm$0.031 & \underline{0.635\,$\pm$0.050} \\
    Qwen3-VL-8B & \underline{0.583\,$\pm$0.038} & 0.509\,$\pm$0.009 & \underline{0.546\,$\pm$0.018} & \underline{0.409\,$\pm$0.064} & 0.416\,$\pm$0.079 & \underline{0.413\,$\pm$0.051} & 0.506\,$\pm$0.021 & 0.539\,$\pm$0.042 \\
    Qwen3.5-122B-A10B & \underline{0.657\,$\pm$0.038} & 0.504\,$\pm$0.022 & \underline{0.580\,$\pm$0.020} & \underline{0.433\,$\pm$0.055} & 0.436\,$\pm$0.110 & \underline{0.435\,$\pm$0.063} & 0.515\,$\pm$0.017 & \underline{0.567\,$\pm$0.033} \\
    Qwen3.5-122B-A10B\,$\dagger$ & \underline{0.686\,$\pm$0.074} & \underline{0.542\,$\pm$0.031} & \underline{0.614\,$\pm$0.036} & \underline{0.448\,$\pm$0.072} & \underline{0.425\,$\pm$0.091} & \underline{0.436\,$\pm$0.058} & 0.501\,$\pm$0.019 & \underline{0.615\,$\pm$0.045} \\
    Qwen3.5-27B & \underline{0.602\,$\pm$0.025} & 0.500\,$\pm$0.038 & \underline{0.551\,$\pm$0.021} & 0.399\,$\pm$0.074 & 0.405\,$\pm$0.116 & \underline{0.402\,$\pm$0.066} & 0.514\,$\pm$0.017 & \underline{0.618\,$\pm$0.058} \\
    Qwen3.5-27B\,$\dagger$ & \underline{0.583\,$\pm$0.027} & 0.519\,$\pm$0.031 & \underline{0.551\,$\pm$0.019} & \underline{0.493\,$\pm$0.085} & 0.379\,$\pm$0.114 & \underline{0.436\,$\pm$0.069} & 0.505\,$\pm$0.018 & \underline{0.631\,$\pm$0.068} \\
    Qwen3.5-2B & 0.492\,$\pm$0.005 & 0.386\,$\pm$0.036 & 0.439\,$\pm$0.018 & 0.245\,$\pm$0.038 & 0.182\,$\pm$0.094 & 0.214\,$\pm$0.051 & 0.261\,$\pm$0.023 & 0.506\,$\pm$0.041 \\
    Qwen3.5-397B-A17B & \underline{0.624\,$\pm$0.036} & 0.508\,$\pm$0.040 & \underline{0.566\,$\pm$0.026} & 0.389\,$\pm$0.077 & 0.371\,$\pm$0.095 & 0.380\,$\pm$0.060 & \underline{0.521\,$\pm$0.016} & \underline{0.599\,$\pm$0.049} \\
    Qwen3.5-397B-A17B\,$\dagger$ & \underline{0.629\,$\pm$0.050} & 0.511\,$\pm$0.028 & \underline{0.570\,$\pm$0.027} & \underline{0.498\,$\pm$0.098} & 0.397\,$\pm$0.113 & \underline{0.448\,$\pm$0.076} & 0.498\,$\pm$0.028 & \underline{0.601\,$\pm$0.063} \\
    Qwen3.5-9B & \underline{0.628\,$\pm$0.015} & 0.511\,$\pm$0.024 & \underline{0.570\,$\pm$0.014} & \underline{0.460\,$\pm$0.055} & 0.342\,$\pm$0.096 & \underline{0.401\,$\pm$0.055} & 0.509\,$\pm$0.021 & \underline{0.594\,$\pm$0.064} \\
    Qwen3.5-9B\,$\dagger$ & \underline{0.611\,$\pm$0.031} & 0.511\,$\pm$0.045 & \underline{0.561\,$\pm$0.026} & \underline{0.431\,$\pm$0.074} & \underline{0.451\,$\pm$0.105} & \underline{0.441\,$\pm$0.065} & 0.513\,$\pm$0.022 & \underline{0.622\,$\pm$0.086} \\
    Qwen3.6-27B & \underline{0.617\,$\pm$0.025} & 0.521\,$\pm$0.032 & \underline{0.569\,$\pm$0.019} & \underline{0.431\,$\pm$0.075} & 0.397\,$\pm$0.119 & \underline{0.414\,$\pm$0.067} & 0.496\,$\pm$0.022 & \underline{0.640\,$\pm$0.058} \\
    Qwen3.6-27B\,$\dagger$ & \underline{0.635\,$\pm$0.050} & 0.517\,$\pm$0.040 & \underline{0.576\,$\pm$0.030} & \underline{0.412\,$\pm$0.065} & \underline{0.457\,$\pm$0.101} & \underline{0.435\,$\pm$0.060} & 0.511\,$\pm$0.027 & \underline{0.677\,$\pm$0.084} \\
    Qwen3.6-35B-A3B & \underline{0.623\,$\pm$0.030} & 0.523\,$\pm$0.035 & \underline{0.573\,$\pm$0.021} & 0.378\,$\pm$0.077 & 0.387\,$\pm$0.093 & 0.383\,$\pm$0.059 & 0.515\,$\pm$0.020 & \underline{0.592\,$\pm$0.056} \\
    Qwen3.6-35B-A3B\,$\dagger$ & \underline{0.599\,$\pm$0.042} & 0.511\,$\pm$0.047 & \underline{0.555\,$\pm$0.029} & \underline{0.437\,$\pm$0.065} & \underline{0.442\,$\pm$0.068} & \underline{0.440\,$\pm$0.047} & 0.517\,$\pm$0.020 & \underline{0.610\,$\pm$0.053} \\
    Qwen3.8-27B & \underline{0.609\,$\pm$0.007} & \underline{0.528\,$\pm$0.023} & \underline{0.569\,$\pm$0.012} & \underline{0.390\,$\pm$0.047} & 0.358\,$\pm$0.069 & 0.374\,$\pm$0.041 & 0.514\,$\pm$0.022 & \underline{0.600\,$\pm$0.042} \\
    Qwen3.8-27B\,$\dagger$ & \underline{0.538\,$\pm$0.013} & 0.527\,$\pm$0.048 & \underline{0.532\,$\pm$0.025} & \underline{0.533\,$\pm$0.088} & \underline{0.458\,$\pm$0.103} & \underline{0.495\,$\pm$0.068} & 0.506\,$\pm$0.018 & \underline{0.673\,$\pm$0.071} \\
    Skywork-R1V2-38B$^{\S}$ & \underline{0.568\,$\pm$0.024} & 0.513\,$\pm$0.026 & \underline{0.541\,$\pm$0.016} & \underline{0.406\,$\pm$0.054} & 0.399\,$\pm$0.138 & 0.402\,$\pm$0.076 & 0.465\,$\pm$0.029 & \underline{0.569\,$\pm$0.046} \\
    \midrule
    chance & 0.500 & 0.500 & 0.500 & 0.333 & 0.333 & 0.333 & 0.500 & 0.500 \\
    majority class & 0.878 & 0.500 & & 0.357 & 0.417 & & 0.800 & 0.951 \\
    clips / subjects & 1{,}314\,/\,3 & 176\,/\,16 & & 56\,/\,18 & 36\,/\,14 & & 660\,/\,33 & 1{,}784\,/\,21 \\
    \bottomrule
  \end{tabular}
  \end{fptab}
\end{table*}

\clearpage
{
  \small
  \putbib[main]
}

\end{document}